\newif\ifdraft\drafttrue
\draftfalse

\documentclass[a4paper]{article}
\usepackage{natbib}
\usepackage[a4paper, margin=2cm]{geometry} %
\usepackage{cmap}             %
\usepackage[T1]{fontenc}      %
\usepackage{soul}
\usepackage{url}
\usepackage[dvipsnames,svgnames,table]{xcolor}
\usepackage[hidelinks]{hyperref}
\usepackage[utf8]{inputenc}
\usepackage[small,hypcap=false]{caption}
\usepackage{graphicx}
\usepackage{amsmath}
\usepackage{amsthm}
\usepackage{amssymb}
\usepackage{booktabs}
\usepackage{algorithm}
\usepackage{siunitx}
\usepackage{multirow}
\usepackage[export]{adjustbox}
\usepackage{subcaption}
\usepackage{wrapfig}

\usepackage[scaled=0.85]{newtxtt}

\usepackage{ifthen}
\usepackage{amsthm} %
\usepackage{stmaryrd} %

\usepackage[inline]{enumitem} %

\usepackage{algorithm}
\usepackage{listings} %

\usepackage{letltxmacro}
\newcommand*{\SavedLstInline}{}
\LetLtxMacro\SavedLstInline\lstinline
\DeclareRobustCommand*{\lstinline}{%
  \ifmmode
    \let\SavedBGroup\bgroup
    \def\bgroup{%
      \let\bgroup\SavedBGroup
      \hbox\bgroup
    }%
  \fi
  \SavedLstInline
}
\newcommand{\code}[1]{\texttt{\lstinline[mathescape,classoffset=1,keywordstyle=\color{black},basicstyle=\color{black},classoffset=0,keywordstyle=\color{black}]{#1}}} %
\newcommand{\lstcommentcolor}[1]{\textcolor{darkorange}{#1}}
\newcommand{\lcc}[1]{\lstcommentcolor{#1}} %

\usepackage{aliascnt}  %
\usepackage[capitalize]{cleveref} %
\crefname{listing}{Algorithm}{Algorithms}
\Crefname{listing}{Algorithm}{Algorithms}
\crefname{lstnumber}{Line}{Lines}
\Crefname{lstnumber}{Line}{Lines}

\usepackage{graphicx}

\definecolor{darkred}{rgb}{.5,0,0}
\definecolor{darkgreen}{rgb}{0,.5,0}
\definecolor{darkblue}{rgb}{0,0,.5}
\definecolor{darkorange}{rgb}{.8,.4,0}
\definecolor{violet}{rgb}{.5,0,1.}
\definecolor{darkcyan}{rgb}{0,.6,.7}
\ifdraft
\newcommand{\todo}[1]{\textcolor{darkorange}{(\emph{TODO: #1})}}
\newcommand{\comment}[1]{\textcolor{gray}{(\emph{#1})}}
\newcommand{\warning}[1]{\textcolor{red}{(\emph{WARNING: #1})}}
\newcommand{\quest}[1]{\textcolor{darkgreen}{(\emph{Q: #1})}}

\newcommand{\mh}[1]{\textcolor{gray}{(\textbf{MH:} \emph{#1})}}
\newcommand{\levi}[1]{\textcolor{gray}{(\textbf{LL:} \emph{#1})}}
\newcommand{\eser}[1]{\textcolor{gray}{(\textbf{EA:} \emph{#1})}}
\else
\newcommand{\todo}[1]{}
\newcommand{\comment}[1]{}
\newcommand{\warning}[1]{}
\newcommand{\quest}[1]{}

\newcommand{\mh}[1]{}
\newcommand{\levi}[1]{}
\newcommand{\eser}[1]{}
\fi

\newtheorem{theorem}{Theorem}
\crefname{theorem}{Theorem}{Theorems}

\newaliascnt{lemma}{theorem}
\newtheorem{lemma}[lemma]{Lemma}
\aliascntresetthe{lemma}
\crefname{lemma}{Lemma}{Lemmas}

\newaliascnt{corollary}{theorem}
\newtheorem{corollary}[corollary]{Corollary}
\aliascntresetthe{corollary}
\crefname{corollary}{Corollary}{Corollaries}

\newaliascnt{definition}{theorem}
\newtheorem{definition}[definition]{Definition}
\aliascntresetthe{definition}
\crefname{definition}{Definition}{Definitions}

\newaliascnt{example}{theorem}
\newtheorem{example}[example]{Example}
\aliascntresetthe{example}
\crefname{example}{Example}{Examples}

\newaliascnt{remark}{theorem}
\newtheorem{remark}[remark]{Remark}
\aliascntresetthe{remark}
\crefname{remark}{Remark}{Remarks}

\newenvironment{eqitems}{%
\begin{enumerate}[label=(\alph*),nosep]%
}{%
\end{enumerate}%
}
\newenvironment{eqitems*}{%
\begin{enumerate*}[label=(\alph*),nosep]%
}{%
\end{enumerate*}%
}

\newcommand{\makenamedref}[2]{
\expandafter\newcommand\csname#1name\endcsname{#2}
\expandafter\newcommand\csname#1label\endcsname{\label{#1_label}}
\expandafter\newcommand\csname#1ref\endcsname{\Cref{#1_label} (#2)}
}

\newcommand{\ie}{\emph{i.e.}, }
\newcommand{\eg}{\emph{e.g.}, }

\DeclareMathOperator*{\expect}{\mathbb{E}}
\DeclareMathOperator*{\argmin}{argmin}

\DeclareMathOperator*{\argmax}{argmax}

\newcommand{\Naturals}{{\mathbb N}_1} %

\newcommand{\indicator}[1]{\left\llbracket{#1}\right\rrbracket} %

\newcommand{\floor}[1]{\left\lfloor#1\right\rfloor}
\newcommand{\ceil}[1]{\left\lceil#1\right\rceil}

\newcommand{\eps}{\varepsilon}

\newcommand{\prodmix}{p_{\times}}

\newcommand{\epsmix}{\eps_{\mathrm{mix}}}

\newcommand{\Loss}{L} %
\newcommand{\loss}{\ell} %

\newcommand{\rltssub}{{}_{\smash{\hspace{-0.6ex}\rootlts}}}  %

\newcommand{\nactions}{A}

\newcommand{\betadepth}{\beta^w_{\mathrm{depth}}}
\newcommand{\betamax}{\beta_{\mathrm{max}}}

\newcommand{\nodeset}{\mathcal{N}}

\newcommand{\children}{\mathcal{C}}

\newcommand{\parent}{\mathrm{par}}
\newcommand{\anc}{\mathrm{anc}}

\newcommand{\pol}{\pi}

\newcommand{\costargs}[2]{(#2 \prec #1)}

\newcommand{\slend}{\lambda}
\newcommand{\dop}{\tfrac{d}{\pol}} %
\newcommand{\dopa}[2]{\dop\costargs{#1}{#2}} %

\newcommand{\sop}{\tfrac{\lambda}{\pol}}

\newcommand{\crlts}{c_{\rltssub}}
\newcommand{\crltsa}[2]{c_{\rltssub}\costargs{#1}{#2}}

\newcommand{\queue}{\mathsf{Q}} %

\DeclareMathOperator*{\LSE}{\mathrm{LSE}}
\DeclareMathOperator*{\LSEa}{\ensuremath{\mathrm{LSE}_{\alpha}}}

\newcommand{\ctxset}{\mathcal{Q}} %

\newcommand{\rootlts}{\ensuremath{\sqrt{\mathrm{\textnormal{\textsc{lts}}}}}}

\newcommand{\rob}{\mathrm{rob}}

\newcommand{\slack}{\sigma} %

\newcommand{\tm}{{\times}} %

\newcommand{\mbfseries}[1]{\fontseries{b}\selectfont #1} %

\newtheorem{innercustomthm}{Theorem}

\newenvironment{restate}[1]
  {\renewcommand\theinnercustomthm{#1}\innercustomthm}
  {\endinnercustomthm}

\title{Search-and-Learn Faster \\ by Rerooting Levin Tree Search}

\author{
Laurent Orseau$^1$
\and
Marcus Hutter$^1$\and
Levi H. S. Lelis$^{2}$\\
}
\date{
$^1$Google DeepMind\\
$^2$Department of Computing Science, University of Alberta, Canada\\
and Alberta Machine Intelligence Institute (Amii), Canada\\[1ex]
\{lorseau,mhutter\}@google.com,
levi.lelis@ualberta.ca
}

\begin{document}

\maketitle

\begin{abstract}
In the bootstrap search-and-learn setting, an algorithm must learn to solve a set of \emph{unsolved} problems using a search procedure guided by learnt policies or heuristics.
In this setting, Levin Tree Search (LTS) has proved effective on challenging combinatorial domains such as Rubik's Cube, Sokoban, and the Sliding Tile Puzzle (STP).
We propose \rootlts{} (``root LTS''), a best-first tree search algorithm that performs time sharing over virtual LTS instances rooted at every visited node.
\rootlts{} comes with the first formal guarantee of exponential speedup over LTS via implicit decomposition into `soft' subtasks, enabled by a new learnable component, the \emph{rerooter}. %
A simple robustness normalization ensures \rootlts{} remains competitive with LTS in the worst case, and we also show that \rootlts{} can be made to emulate any best-first search order within a logarithmic factor.
We derive a convex surrogate loss for found solutions, to jointly learn the policy and the rerooter, parameterized with lightweight context models that run on a single CPU server without GPUs. 
Empirically, \rootlts{} is the first algorithm to bootstrap from scratch on Rubik's Revenge (the $4\tm4\tm4$ Rubik's Cube), solving all random test cubes; it learns in one minute to solve 100\% of random Rubik's Cubes from only 3\,000 unsolved problems; it uses 6 times fewer expansions than any prior bootstrap method on Boxoban Hard; and it learns to solve STP $7\tm7$ in under one hour. 
We further show that \rootlts{} generalizes to deep solutions from shallow training walks, and that pruning softly by dampening rerooting weights on duplicate observations enables solving all test instances of a \emph{partially observable} version of Lights Out $19\tm19$. 
\end{abstract}

\section{Introduction}\label{sec:introduction}

Machine-learning-guided tree-search algorithms for deterministic environments have wide-ranging applications, from theorem proving~\citep{lample2022hypertree} and program synthesis~\citep{1969:PROW,2012:NumberTransformation,ellis2021dreamcoder} to chemical synthesis~\citep{segler2018planning} and two-player games~\citep{samuel1959checkers,silver2018general}.
Recent advances in large language models (LLMs) also rely on tree-search variants (\eg Tree of Thoughts) to solve %
reasoning tasks~\citep{yao2023tree,pendurkar2025policyguided}. %
Such systems typically build on tree search algorithms such as A*~\citep{hart1968formal} and MCTS~\citep{kocsis2006uct}.
Indeed, while LLMs are increasingly capable at high-level planning and intuition, much like humans they struggle with systematic, ordered combinatorial search over large state spaces~\citep{kambhampati24a}.
Principled search algorithms may thus become essential tools in LLM toolboxes, alongside code interpreters and calculators.

We consider the \emph{bootstrap} search-and-learn setting~\citep{rendell1983basis,ArfaeeZH11}, where algorithms are provided with a set of \emph{unsolved} problems from some domain
(for which we assume minimal prior knowledge is given),
and must eventually learn to solve as many problems of the set as possible: 
after a first search iteration guided by some model (\eg a neural-network policy), the easiest of the problems may be solved, giving training data to improve the model,
which can be used in a second search iteration to solve more problems, and so on.
We assume the worst case where problems are of the `needle-in-a-haystack' type, where the bootstrap algorithm is only given a forward black-box simulator and an \code{is_soln} predicate to test 
whether a solution has been reached.
This \emph{discovery} setting is significantly harder than supervised imitation learning, where solutions of the training set are provided to the learner, \eg \citet{takano2023self,Chervov2025NeurIPSRubiks}.
Indeed, in many domains of interest (such as chemical synthesis, physical or biological systems), dynamics cannot be easily inverted, and solution trajectories cannot be generated at will.
Instead, to obtain the solution to a hard problem and train on it, the learner must start with the easy problems, and gradually improve its solving capacity to reach the harder ones, \ie it has to bootstrap.
The resulting search-and-learn process is inherently \emph{non-stationary}, since the solving strategy evolves as training progresses, potentially destabilizing the learning process.
We also do not assume that the learner has access to a backward simulator to generate a continuous stream of training states,
by contrast to \citet{agostinelli2019rubik,hadar2026beyond}; instead, we only assume that the learner has access to a fixed, unordered dataset of problems (initial states). We do assume, however, that the problems are of sufficiently varied difficulty for the learner to climb the ladder.

In this setting, what matters primarily is to learn \emph{fast} how to solve \emph{fast} as many problems as possible.
Shorter solutions are preferred only to the extent that they help the primary objective.
We are particularly interested in tree search algorithms that come with formal guarantees on the search effort, related to the quality of their models.
While A* and Weighted-A*~\citep{ebendt2009weighted} are usually used for finding short solutions, the more recent Levin Tree Search (LevinTS, LTS) family of policy-based algorithms
comes with guarantees on the number of nodes visited during the search~\citep{orseau2018single,orseau2023ltscm,orseau2021policy,tuero2025subgoal}.

In this paper, we propose a new tree search algorithm called \rootlts{} (``root LTS'') for the bootstrap setting.%
\footnote{Source code is available at \url{https://github.com/google/root_lts_cm}.}
To the best of our knowledge, \rootlts{} provides the first formal guarantee of exponential speedup over LTS,
achieved via implicit subtask decomposition through a new learnable component called the \emph{rerooter}.
Empirically, \rootlts{} is the first algorithm to successfully bootstrap on Rubik's Revenge (Rubik's Cube $4\tm4\tm4$) from scratch.
Intuitively, \rootlts{} starts an LTS instance at every node of the search tree, and balances the time devoted to each instance 
proportionally to a rerooting weight assigned by the rerooter.
All these (virtual) LTS instances are efficiently folded into a single cost function for best-first search (BFS)~\citep{pearl1984heuristics}.
As a result, \rootlts{} \emph{implicitly} decomposes the search space into `soft' subtasks,
thus avoiding explicit subgoals (\eg HIPS-$\eps$, \citealp{kujanpaa2023hybrid}) or macro-actions (\eg \citealp{allen2021focused_macros,korf1985macro}).
We prove a bound on the number of visited nodes that competes with the best subtask decomposition in hindsight (\cref{thm:rootlts_subtask_bound}).
While \rootlts{} is mathematically model-agnostic, we parameterize both the rerooter and the policy 
with context models~\citep{orseau2023ltscm},
which have proven competitive in the bootstrap setting even without GPUs.

After some notation and background context (\cref{sec:notation}), we introduce \rootlts{} and its general guarantee (\cref{sec:rootlts}),
as well as a simple robustness transformation and guarantee.
We also show that any best-first search order can be emulated by \rootlts.
Next, we propose a way to learn the rerooter along with the policy, deriving from the guarantee a convex loss function for optimization (\cref{sec:learning_rerooter}).
The experiments in \cref{sec:experiments} on varied domains show that \rootlts{} can quickly learn to search deep, even when trained on shallow data,
and can even generalize to long solutions from orders of magnitude less data than LTS.
For example, \rootlts{} is able to learn to solve random instances of the Rubik's Cube even when bootstrapping on problems at a distance of at most 10 steps from the goal,
while LTS solves less than 4\% when trained with the same number of iterations.
It is also competitive with previous approaches on Sokoban when trained only on 3\,000 problems (vs 50\,000 or more in previous works),
without any additional domain-specific knowledge.
We also demonstrate how the rerooter can be made to perform \emph{soft pruning}, in cases where pruning may lead to incompleteness, such as in Partially Observable Lights Out $19\tm19$ (POLO-19).
Related work is considered in \cref{sec:related_work}.

\section{Notation and Background}\label{sec:notation}

A node $n\in\nodeset$ has at most one parent $\parent(n)$ (root nodes have none),
children $\children(n)$, 
depth $d(n)$, and
ancestors $\anc(n)$.
We also write $n' \prec n$ to mean $n' \in\anc(n)$
and $n'\preceq n$ to mean $n'\in\anc(n)\cup\{n\}$.
The set of solution nodes is $\nodeset^*$.
\emph{Best-first search}~\citep{pearl1984heuristics} with cost function $c$
maintains a priority queue $\queue_t$ ($\queue_1=\{n_1\}$).
At step $t$, the node $n_t \in \argmin_{n\in \queue_t} c(n)$ 
is \emph{visited}.
Then either it is pruned, or it is \emph{expanded} and its children are added to the queue: $\queue_{t+1} = \queue_t\setminus\{n_t\}\cup \children(n_t)$.
Search terminates when a solution is found or the queue is empty.

\paragraph{Bootstrap Setting.}
In the \emph{bootstrap} search-and-learn setting~\citep{rendell1983basis,ArfaeeZH11,samuel1959checkers},
an algorithm is given a deterministic forward simulator over a state space $\mathcal{S}$ with $A$ actions,
a binary predicate \code{is_soln} indicating whether a state is solved,
and a set of unsolved initial states (training problems).
At each \emph{bootstrap iteration}, the search algorithm attempts to solve the training problems within a search budget using a parameterized model to guide the search, and uses found solutions to optimize the model.
The goal is to learn to solve as many problems as possible within as few expansions as possible, starting with little prior domain knowledge;
in our experiments, we also evaluate generalization on a held-out (and often harder) test set of initial states.

One possible parameterized model to guide the search is a \emph{policy} $\pol$, which assigns a conditional probability distribution $\pol(\cdot|n)$ over the children of a node $n$.
We also allow $\sum_{n'\in\children(n)} \pol(n'|n)< 1$ 
in which case we say that the policy is \emph{improper} (and \emph{proper} if equality).
Note that a proper policy means that every node has at least one child.
The \emph{path probability} $\pol(n)$ of a node $n$ is the product of the conditional probabilities from the root to that node:
recursively, $\pol(n)= \pol(n|\parent(n))\pol(\parent(n))$, and 
$\pol(n)=1$ if $n$ is a root node.
Edges from a node $n$ to its children have distinct labels called \emph{actions} from 1 to $|\children(n)|$.

\paragraph{LTS}
\citep{orseau2018single,orseau2023ltscm}
is a best-first search algorithm with the cost function $\dop(n) = d(n)/\pol(n)$.
It comes with the formal guarantee that if a solution node $n^*$ is visited at step $T$, then
we have $T \leq 1+d(n^*)/\pol(n^*)$.
For a set of $k$ problems each with a solution node $n^*_1, n^*_2, \dots,  n^*_k$,
the cumulative bound is $k+ \sum_{i\leq k} d(n^*_i)/\pol(n^*_i)$.
This bound can be turned into a loss function for a set of problems $\{n^*_1,\dots, n^*_k\}$ and a policy $\pol(\cdot; \beta)$ parameterized by $\beta$:
\begin{align}\label{eq:lts_loss}
    L_{\text{LTS}}(\beta, \{n^*_1,\dots, n^*_k\}) = \sum_{i\leq k} \frac{d(n^*_i)}{\pol(n^*_i; \beta)}\,.
\end{align}
Minimizing $L_{\text{LTS}}$ w.r.t.\ $\beta$ implies minimizing (the upper bound on) the total search steps. %

\paragraph{LTS with Context Models.}
At node $n$, LTS+CM~\citep[Eq. (4)]{orseau2023ltscm} extracts a set of \emph{contexts} $\ctxset(n)$  and uses the `product mixing rule' to calculate a distribution over the actions. For example, in a grid maze, a context could be the configuration of the $3\tm3$ cells around the agent,
while another context could be the location of the agent on the grid.
For a node $n$ and an action $a\leq |\children(n)|$ leading to the child $n'$,
\begin{align}\label{eq:prodmix}
    \prodmix(n, a;\beta) = \frac{\exp(\sum_{c\in\ctxset(n)} \beta_{c, a})}{\sum_{a'\leq |\children(n)|} \exp(\sum_{c\in\ctxset(n)} \beta_{c, a'})}\,,
\end{align}
where $\beta_{c,a}$ is the learnable parameter for context $c$ and action $a$.
The policy $\pol$ is defined as:
\begin{align}\label{eq:policy}
    \pol(n'|n) = (1-\epsmix) \prodmix(n, a; \beta) + \frac{\epsmix}{|\children(n)|}
\end{align}
where $\epsmix >0$ reduces the risk of overconfidence.
For optimization, setting $\epsmix=0$ ensures that the loss \cref{eq:lts_loss} is convex in $\beta$ for a given set of solution nodes~--- a property neural networks generally do not possess.

\paragraph{Time Sharing Between Programs\texorpdfstring{~\citep{levin1973search}}{}.}
Suppose we have $K$ programs $p_1, \dots, p_K$ that all try to solve the same problem.
They are given time-sharing weights $w_1, \dots, w_K$ with $\sum_{k\leq K} w_k =1$.
For a total of $T$ computation steps, we give $\floor{w_k T}$ steps to program $k$, so $\sum_{k\leq K} \floor{w_k T} \leq T$.
If program $k$ solves the problem after $\tau_k$ steps,
then after $T = \ceil{\tau_k/ w_k}$ steps
the program $p_k$ has run for $\floor{w_k T} \geq \tau_k$ steps and has solved the problem.
Since we only need \emph{one} of the $K$ programs to solve the problem, under this time-sharing scheme,
we need only $T = \min_{k\leq K} \ceil{\tau_k / w_k}$ total steps.

\section{The \texorpdfstring{\rootlts}{RootLTS} Tree Search Algorithm}\label{sec:rootlts}

The main issue with LTS is its inability to take advantage of search spaces that can be decomposed into a series of subtasks.
Consider the following example:
\begin{example}[$N$ digicodes]\label{ex:digicodes_simple}
    A door can be opened after solving a series of $N$ digicodes of 3 digits each (base 10). Each time a digicode is solved, a beep can be heard.
\end{example}
The straightforward strategy here is to try all combinations of a digicode and continue to the next digicode once a beep is heard, without ever
coming back to the previous digicode.
The door is opened after $O(N)$ search steps.
But for LTS, the path probability $\pol(n^*)$ of the solution node $n^*$
must decrease exponentially with $N$ in general:
assuming the policy is proper %
and must assign probabilities to actions before observing the resulting state,%
\footnote{A similar argument holds for a next-state conditioned policy.}
an agnostic policy assigns uniform probability among the 10 digits.
Hence, $\pol(n^*) = 10^{-3N}$ and $\dop(n^*) = 3N\cdot 10^{3N}$,
and since there are more than $10^{3N}$ nodes with cost  at most $3N\cdot 10^{3N}$, LTS
must visit at least $10^{3N}/2$ nodes on average before opening the door.%

How can we make LTS make efficient use of the beeps, then?
The idea behind \rootlts{} is to restart (or \emph{reroot}) LTS after each beep,
and balance the search time between all these LTS instances.
Each LTS instance would then only need to deal with one digicode,
effectively decomposing the problem into $N$ easy subtasks, each with individual `rerooted' LTS cost of at most $3\cdot 10^3$.
While \cref{ex:digicodes_simple} is simple and clear, in general we need to handle \emph{uncertainty} about whether to start a new LTS instance.
For example, there could be false positive or false negative beeps (see \cref{apdx:noise}).
To this end, a \emph{rerooter} assigns for each node $n_t$ visited at step $t$ a \emph{rerooting weight} $w_t\geq 0$ to the LTS instance rooted in $n_t$.
Then \rootlts{} balances the search time between all the started LTS instances proportionally to their rerooting weights.
Consider a node $n$, and the LTS instance started in one of its ancestors, $n_k$.
Considered individually, the maximum number of node visits this LTS instance takes to reach $n$ from $n_k$ is $\dop(n)$, but rooted in $n_k \prec n$, which we write, using $\prec$ as a syntactic separator:
\begin{align}\label{eq:dop_root}
\dopa{n}{n_k} =
    \frac{d(n) - d(n_k)}{\pol(n | n_k)}\,.
\end{align}

Now we translate the \emph{time sharing between programs} idea (\cref{sec:notation}) into the tree-search world,
by equating `solve the problem' with `reaching the node $n$' (for some chosen node $n$),
`program $k$' with `LTS instance $k$ rooted in an ancestor $n_k$ of $n$',
$\tau_k$ with the upper bound $\dopa{n}{n_k}$ on the LTS search time,
and the `total time $T$' becomes the cost function of $n$, called $\crlts(n)$.
We can now define \rootlts.
\begin{definition}[\rootlts]
    Given policy $\pol$ and rerooting weights $w_1, w_2,\dots$,
    \rootlts{}$(\pol, w)$ is a best-first search with cost function
\begin{align}\label{eq:cost_rootlts}
    \crlts(n)\ = \ \min_{n_k\prec n}\ \frac1{w_k}\ \dopa{n}{n_k}\,.
\end{align}
\end{definition}

\begin{figure}[tb]
\centering
\includegraphics[width=0.95\linewidth]{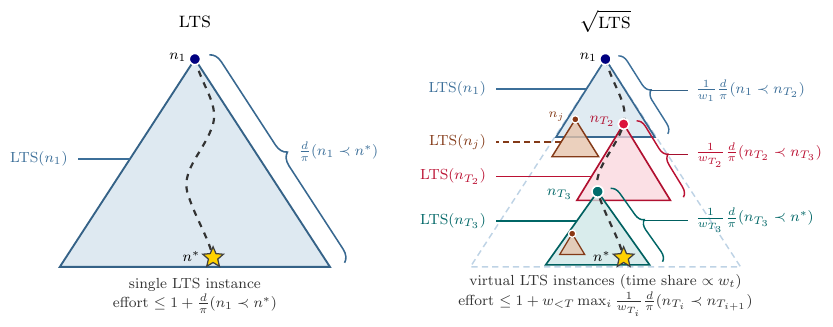}
\caption{Conceptual comparison of LTS (left) and \rootlts{} (right) searching for a solution $n^*$ from the root $n_1$.
\textbf{Left:} LTS runs a single search tree $\mathrm{LTS}(n_1)$ rooted at $n_1$, visiting at most $1 + \dopa{n^*}{n_1} = 1 + d(n^*)/\pol(n^*)$ nodes, where $\pol(n^*)$ multiplies conditional probabilities along the entire path.
\textbf{Right:} \rootlts{} shares the search effort across virtual LTS instances $\mathrm{LTS}(n_t)$ rooted at every visited node $n_t$, each receiving a time share proportional to its rerooting weight $w_t$.
Assigning large weights to intermediate nodes along the path ($n_1{=}n_{T_1} \prec n_{T_2} \prec n_{T_3} \prec n_{T_4}{=}n^*$) chains shorter local searches of weighted cost $\frac{1}{w_{T_i}}\dopa{n_{T_{i+1}}}{n_{T_i}}$: by \cref{thm:rootlts_subtask_bound}, \rootlts{} pays only for the \emph{maximum} of these weighted costs (times the cumulative weight $w_{<T}$), rather than multiplying inverse probabilities across the full path.
Search time is also shared with off-path LTS instances (brown triangles, e.g., $\mathrm{LTS}(n_j)$), whose weights $w_j$ accumulate linearly into $w_{<T}$.}
\label{fig:lts_vs_rootlts_schematic}
\end{figure}

A schematic comparison between LTS and \rootlts{} is given in \cref{fig:lts_vs_rootlts_schematic} and involves the concepts formalized below.

Similarly to LTS, we prove a formal guarantee on the number of node visits that \rootlts{} makes
before visiting a given node $n^*$,
depending on the quality of the policy and of the rerooter.
This guarantee competes with the best \emph{subtask decomposition} chosen in hindsight,
within a factor that depends on the quality of the rerooter.
We first formalize this notion before giving the main theorem of this paper.

\begin{definition}[Subtask decomposition]
A subtask decomposition of a node $n_T$ is a subset $S$ of the ancestors of $n_T$ (included) such that
the root $n_1\in S$ and $n_T\in S$.
We often write $n_1 = n_{T_1} \prec n_{T_2}\prec \dots\prec  n_{T_m} = n_T$, with $m=|S|$.
\end{definition}
Also define the \emph{cumulative rerooting weight} $w_{<T}$ during the search up to step $T$ (excluded):
\begin{align*}
    w_{<T} = \sum_{t < T} w_t
\end{align*}
Then,
for $t < T$, the ratio $\frac{w_t}{w_{<T}}$ is the (normalized) time share of the (virtual) LTS instance rooted in $n_t$.

\begin{theorem}[\rootlts{} subtask bound]\label{thm:rootlts_subtask_bound}
The number $T$ of nodes visited by \rootlts$(\pol, w)$ upon visiting the node $n_T$ is such that,
for any subtask decomposition $n_1=n_{T_1}\prec \dots \prec n_{T_m} = n_T$,
\begin{align*}
    T &\leq \ 1+ \max_{i< m }\ \frac{w_{<T}}{w_{T_i}}\ \dopa{n_{T_{i+1}}}{ n_{T_i}}\,.
\end{align*}
\end{theorem}
This result holds also for the decomposition with the smallest bound.
The proof is in \cref{apdx:rootlts}.
\looseness=-1

\begin{example}[\cref{ex:digicodes_simple}, continued]
Define the rerooter such that $w_1=1$ (at the global root),
and $w_t=1$ if the node $n_t$ corresponds to having solved one more digicode, and $w_t=0$ otherwise.
Suppose the solution node $n^*$ (door opens) is visited at step $T$.
Consider the subtask decomposition $n_1 = n_{T_1}\prec \dots \prec n_{T_{N+1}} = n^*$ 
where $w_{T_i} = 1$.
The virtual LTS instance rooted in $n_{T_i}$
needs at most $\dopa{n_{T_{i+1}}}{n_{T_i}} = 3\cdot10^3$ node visits
to reach $n_{T_{i+1}}$, \ie to solve the $i$th digicode.
Since $w_{<T} = N$, 
\cref{thm:rootlts_subtask_bound} gives $T \leq 1+ N \tm 3\cdot10^3 = O(N)$.
By sacrificing a \emph{linear} factor $w_{<T}$ (the number of beeps), \rootlts{} reduces the exponential complexity of the global path ($10^{3N}$) to the linear complexity of the local subtasks ($10^3\cdot N$).

Note that this speedup does not require a noise-free rerooter: \cref{apdx:noise} shows that an exponential speedup still holds even when half of all codes per digicode trigger \emph{false-positive} beeps ($\Omega(2^N)$ speedup), or when all but a \emph{single} true beep out of $N$ are missed (\emph{false negatives}).
\end{example}

In this paper, instead of manually designing the rerooter as above, we learn it from data.
But the non-stationarity of the bootstrap process can introduce large variations in the learnt rerooting weights,
and even when constrained to $[0, 1]$, their sum $w_{<T}$ might grow linearly with $T$.
In such cases, the guarantee of \cref{thm:rootlts_subtask_bound} can become uninformative
(\eg giving $T \leq O(T)$), and \rootlts{} may behave poorly.
To limit this effect and always have an informative guarantee, the rerooter can be made \emph{robust} via a simple transformation.

\subsection{Robustness}
Assume $w_1 = 1$ and $w_t \in[0,1]$ for all $t > 1$.
Then, if $w$ is otherwise unconstrained, \cref{thm:rootlts_subtask_bound} for \rootlts$(\pol, w)$ features a possibly problematic factor $w_{<T}$.
Indeed, in the worst case we may have $w_{<T} = T-1$, and the bound becomes vacuous since it reads $T \leq 1+ (T-1)\max\dots$

To avoid these vacuous bounds, we propose a transformation of the rerooting weights which we call \emph{robustness}.
If the model outputs the rerooting weights $v$, then we define the \emph{robust} rerooting weights $w$ used
by \rootlts{}$(\pol, w)$ as:
\begin{align}\label{eq:rob}
    w = \rob(v)\quad \Longleftrightarrow\quad \forall t:\ w_t = \frac{v_t}{v_{\leq t}}\,.
\end{align}

This ensures the following robust guarantee. The proof is in \cref{apdx:rootlts:robust_subtask_bound}.

\begin{corollary}[Robust Subtask Bound]\label{cor:robust_bound}
Taking $w = \rob(v)$,
for any node $n_T$ visited at some step $T$
by  \rootlts$(\pol, w)$,
for any subtask decomposition $n_1=n_{T_1}\prec \dots \prec n_{T_m} = n_T$,
\begin{align*}
    T ~\leq~ 1 + \left(1+\ln \frac{v_{<T}}{v_1}\right) \max_{i < m} \frac{v_{\leq T_i}}{v_{T_i}} \dopa{n_{T_{i+1}}}{n_{T_i}}\,,
\end{align*}
and, if we ensure $v_1 = \Omega(1/T)$, and $v_t \in [0,1], \forall t \geq 1$, then 
\begin{align*}
    T\ =\ \tilde O\left(\max_{i < m} \frac{v_{\leq T_i}}{v_{T_i}} \dopa{n_{T_{i+1}}}{n_{T_i}}\right).
\end{align*}
In particular, in the worst case \rootlts{} with robustness is always at most a log factor away from LTS:
\begin{align}\label{eq:rob_to_lts}
    T\ =\ \tilde O\left(\dopa{n_T}{n_1}\right)\,.
\end{align}
\end{corollary}

By comparison, \cref{thm:rootlts_subtask_bound} with \rootlts$(\pol, v)$ without robustness features a factor $\frac{v_{<T}}{v_{T_i}}$.
The replacement of the factor $v_{<T}$ with $v_{\leq T_i}$ is important:
$w_{<T}$ is the cumulative weight \emph{after} all the subtasks, while $v_{\leq T_i}$ is the cumulative weight
at the \emph{beginning} of subtask $i$ and thus cannot grow \emph{during} subtask $i$.
This is precisely what enables the worst-case safeguard \cref{eq:rob_to_lts},
while still being able to take advantage of other subtask decompositions.

\subsection{Expressivity of \texorpdfstring{\rootlts}{RootLTS}}
Since \rootlts{} improves exponentially over LTS for some problems (\eg \cref{ex:digicodes_simple}), does there exist yet another exponential improvement over \rootlts?
We answer negatively, by showing that \rootlts{} can express any best-first-search order, within a log factor.

\newcommand{\thmbfsemul}{
Let $\mathcal{A}$ be an arbitrary Best-First Search algorithm with a maximum branching factor $b$. For each node $n$, let $t_{\text{BFS}}(n)$ denote the step at which $n$ is visited by $\mathcal{A}$. 
Then there exist a proper policy $\pi$ and rerooting weights $w$ such that, for all $T\in\Naturals$,
the number of nodes $T$ visited by $\rootlts(\pol, w)$ upon visiting the node $n_T$ satisfies:
\begin{align*}
    T ~\leq~ 1+ \left(1 + \ln(b T)\right) t_{\text{BFS}}(n_T) ~=~ \tilde{O}\left(t_{\text{BFS}}(n_T)\right)\,.
\end{align*}
}

\begin{theorem}[BFS Emulation]\label{thm:bfs_emul}
\thmbfsemul
\end{theorem}
The proof is in \cref{apdx:bfs_expressivity}.

This is an expressiveness/existential result, and it does not say how to learn the rerooter and the policy to obtain the optimal BFS ordering from data.

\section{Learning the Rerooter and the Policy}\label{sec:learning_rerooter}

The benefits of \rootlts{} compared to LTS highly depend on the quality of the rerooter.
We propose to learn the rerooter from data, without manual design.
To this end, we parameterize the rerooter using the same context model as for the policy, but with only one output in $[0,1]$.
At a node $n_t$, the rerooter and the policy use the same contexts $\ctxset(n_t)$ to make their predictions
$\pol(\cdot|n_t)$  and $w_t$, but using different parameters $\beta^\pol$  and $\beta^w$.
Each context $c$ is associated with a single scalar parameter $\beta^w_c \in [-\betamax, \betamax]$ (with $\betamax=\ln 10^4$) initialized to 0.
For $t >1$, the rerooting weight $v_t\in[0,1]$ for node $n_t$ is a sigmoid:
\begin{align}\label{eq:rerooter}
    v_t&= \frac{u_t}{1+u_t}\,,&
    u_t &= \exp\left(\sum_{c\in\ctxset(n_t)} \beta^w_c\ -\ \ln B \ -\ \betadepth \ln d(n_t)\right)\,, &
    w &= \rob(v)\,,
\end{align}
with $v_1 = u_1 = 1$, and
where $\betadepth \in [-\betamax, \betamax]$ is also a scalar parameter initialized to 2 (see ablation in \cref{apdx:betadepth_ablation}),
and $B$ is the given training budget (20k in almost all experiments) and serves as an initial bias.
This bias ensures that at initialization, $v_{<B} = \sum_{t<B} v_t \leq v_1 +B\tm 1/B = 2$.

We use \rootlts$(\pol, w)$ during search, but we base the optimization on $\rootlts(\pol, v)$, which forces the learner to be robust (as if robustness was not applied during search), and enables deriving a convex loss function.

Intuitively (but not entirely accurately), the rerooter should assign higher weights to nodes that are on the solution path.
Thus, learning the rerooter can be thought of as follows:
Given a search tree and a solution path, parameters are updated such that every rerooting weight on the solution path is pushed up toward 1, while every rerooting weight elsewhere in the search tree is pushed down toward 0 (see also the notion of local penetrance search~\citep{rendell1983basis}).

More precisely, we derive the loss function for both the rerooter and the policy from the guarantee of \cref{thm:rootlts_subtask_bound} for $\rootlts(\pol, v)$.
We choose the `all-ancestors' subtask decomposition, that is, every ancestor of the solution node $n_T$ belongs to the chosen subtask decomposition.
While choosing the `all-ancestors' decomposition is somewhat crude, it aligns well with the intuitive idea of pushing up every rerooting weight on the solution path, and pushing down elsewhere.
Moreover, it allows for deriving a convex loss function from the theoretical guarantee of \cref{thm:rootlts_subtask_bound}:
\begin{align*}
    T-1 \ \leq\  \max_{0\leq i<d(n_T)} \frac{v_{<T}}{v_{T_i}}\frac1{\pol(n_{T_{i+1}}|n_{T_i})} 
    \ =\  \max_{n_1 \preceq n_t \prec n_T} \frac{v_{<T}}{v_t}\frac1{\pol'_t}\\
\end{align*}
where $n_{T_i}$ is the parent of $n_{T_{i+1}}$, and $\pol'_t = \pol(n_{t'}|n_t)$ is the action probability from $n_t$ to its child $n_{t'}$ on the solution path toward $n_T$.
Let $\LSE$ be the standard log-sum-exp operator, \ie $\LSE_{x\in\mathcal{X}}(x) = \ln \sum_{x\in\mathcal{X}} \exp(x)$, and also define $\LSEa(\cdot) = \LSE(\alpha\,\cdot\,)/\alpha$.
Then,
\begin{align*}
    \ln (T-1) &\leq \ln v_{<T} + \max_{n_t\prec n_T} -\ln(v_t \pol'_t) \\
    &\leq \ln v_{<T} + \LSEa_{n_t\prec n_T} (-\ln(v_t \pol'_t)) \\
    &= \LSE_{t<T}(\ln v_t)+ \LSEa_{n_t\prec n_T} (-\ln(v_t \pol'_t))
\end{align*}
where we take $\alpha = 1/\ln A$ ($A$ being the number of actions) so that the term $\alpha \ln \pol'_t = \ln_A \pol'_t$ scales independently of the branching factor.%
\footnote{More precisely, the \emph{softmax weights} in \cref{eq:lse_grad} are invariant to the branching factor.}

We can now define our loss function $\loss(n_T)$ for a given solution node $n_T$ and underlying parameters $\beta$, using a final approximation $\ln v_t \leq \ln u_t$ on the first LSE to ensure convexity:
\begin{align}\label{eq:log_loss}
    \ln \loss(n_T) = \underbrace{\LSE_{t<T}(\ln u_t)\phantom{\Big(}}_{\substack{\text{do not reroot}\\\text{(whole tree)}}}\ +\ \LSEa_{n_t \prec n_T} (\underbrace{-\ln v_t\phantom{\Big(}}_{\substack{\text{do reroot}\\\text{(sol. path)}}} - \ln \pol'_t)\,.
\end{align}

To help intuition, this formulation has a simple gradient interpretation, since the gradient of an LSE is a softmax-weighted sum of the gradients of its elements:
\begin{align}\label{eq:lse_grad}
    \nabla \LSEa_i(x_i) &\ =\  \sum_i \frac{e^{\alpha x_i}}{\sum_j e^{\alpha x_j}} \nabla x_i\,.
\end{align}

Let $E(n_t)$ be the number of expansions performed by \cref{alg:bfs_slack} upon returning the solution node $n_t$.%
\footnote{In our framework, visited = expanded + pruned. The number of visits is the number of calls to the transition function (+1).}
Our loss function accumulates the search effort over a set $S$ of solution nodes (and corresponding search trees):
\begin{align*}
    \tilde L(S) = \sum_{n\in S} \loss(n)\quad \overset{(a)}{\equiv}\ \sum_{n\in S}\text{sg}\left[\loss(n)\right]\ln \loss(n)\quad \overset{(b)}{\approx}\ \sum_{n\in S} E(n) \ln \loss(n)\,,
\end{align*}
where sg is the stop-gradient operator and $\equiv$ means equality of the gradients, and
where $(a)$ follows from $\nabla \loss(n) = \loss(n)\nabla \ln \loss(n)$ and $(b)$ we approximate the loss $\loss(n)$ (which is a valid upper bound on the number of search steps) with the actual number of expansions $E(n)$ performed during the search.
Finally, for learning stability we normalize by the average number of expansions within the set $S$ (=mini-batch):
\begin{align}\label{eq:batch_loss}
    \Loss(S) \ &=\  \sum_{n \in S}\frac{E(n)}{\bar E }\ln \loss(n)\,,& 
    \bar E &\ =\  \frac1{|S|}\sum_{n'\in S}E(n')\,.
\end{align}

\begin{remark}[Convexity]\label{rmk:convexity}
With context models, the LTS+CM loss function $\dop$ was shown to be convex for a given solution node~\citep{orseau2023ltscm}.
Our loss function \cref{eq:batch_loss} (and thus also \cref{eq:log_loss}) is also jointly convex in its parameters $\beta^{\pol}$ and $\beta^w$ for context models,
for a given set of solution trajectories and a given search tree---the latter are required for the ``do not reroot'' losses:
LSE preserves convexity, $\ln u_t$ is linear in the parameters, and both $-\ln v_t$ and $-\ln \pol'_t$ are convex in $\beta$.
\end{remark}

\begin{wrapfigure}[21]{R}{0.5\textwidth}
    \input{arxiv/bfs-alg}
\end{wrapfigure}%
\paragraph{Best-First Search with Visit Slack.}
\rootlts{}' ability to search deep quickly induces a tendency to lengthen the found solutions unnecessarily, which can hinder learning.
To mitigate this issue, after a first solution has been found at step $t_1$ within budget $B$,
instead of returning immediately,
we continue the search until $\slack\tm t_1$ nodes have been visited,%
\footnote{With a visit slack factor $\slack > 1$, the number of node visits may occasionally exceed the initial budget $B$ for individual problems.
However, in our experiments with $\slack=2$ the total node visits per batch of $N$ problems rarely exceeds $B\tm N$ node visits (and always within a factor of 1.1), and is typically much smaller.}
and we then return the shortest found solution.
We call $\slack \geq 1$ the \emph{visit slack factor}.
For the experiments, we set $\slack=2$ during training (and $\slack=1$ at test time), which provides a good balance between additional computation time (at most a factor of 2 on solved problems, and a factor of 1 on unsolved ones) and improvement of learning stability and generalization.
See \cref{alg:bfs_slack}, and \cref{apdx:slack,apdx:slack_betadepth_test} for experimental ablations.

\section{Experiments}\label{sec:experiments}
\newcommand{\LTSa}{LTS+CM$_{\text{ol}}$}

\newcommand{\NA}{{\small n/a}} %
\newcommand{\NAp}{{\hfill --}}

\newcommand{\algline}[7]{#1\protect & #2\protect & #4\protect & \protect & #6\protect & \protect & #5\protect & \protect & #7\protect & \protect & #3}

\newcommand{\ltscmboxoban}{\algline{LTS+CM}{\textbf{Yes}}{1h05m}{100.0}{41.7}{2132.3}{124}}
\newcommand{\phsboxoban}{\algline{PHS*}{\textbf{Yes}}{\emph{days}}{100.0}{37.6}{1522.1}{11300}}
\newcommand{\waboxoban}{\algline{WA*,w=1.5}{\textbf{Yes}}{\emph{days}}{100.0}{\mbfseries 34.5}{3729.1}{25500}}

\newcommand{\tueroLTSboxoban}{\algline{LevinTS$(\pi^{\textsc{sg}})$}{Yes}{13h40m}{100.0}{35.9}{2204.2}{2540}}
\newcommand{\tueroPHSboxoban}{\algline{PHS$^*(\pi^{\textsc{sg}})$}{Yes}{8h00m}{100.0}{34.9}{1448.1}{1880}}
\newcommand{\tueroLTSboxobanhard}{\algline{LevinTS$(\pi^{\textsc{sg}})$}{Yes}{5d00h00m}{99.7}{\mbfseries 67.2}{36885.6}{23160}}
\newcommand{\tueroPHSboxobanhard}{\algline{PHS$^*(\pi^{\textsc{sg}})$}{Yes}{4d13h00m}{99.3}{67.5}{41065.9}{56020}}

\newcommand{\ltscmboxobanhard}{\algline{LTS+CM}{\textbf{Yes}}{11h00m}{\mbfseries 100.0}{72.5}{12166.0}{761}}

\newcommand{\exposeboxobanhard}{\algline{ExPoSe}{?}{\NA}{97.3}{\NA}{\NA}{\NA}}

\newcommand{\phswitness}{\algline{PHS*}{\textbf{Yes}}{\emph{days}}{\mbfseries 100.0}{15.5}{408.1}{3000}}
\newcommand{\wawitness}{\algline{WA*,w=1.5}{\textbf{Yes}}{\emph{days}}{99.9}{\mbfseries 14.6}{18345.2}{71500}}
\newcommand{\ltscmwitness}{\algline{LTS+CM}{\textbf{Yes}}{30m}{\mbfseries 100.0}{15.5}{102.8}{9}}

\newcommand{\ltscmstpF}{\algline{LTS+CM (orig)}{\textbf{Yes}}{1h30m}{100.0}{211.2}{5667.4}{236}}
\newcommand{\phsstpF}{\algline{PHS*}{\textbf{Yes}}{\emph{days}}{100.0}{224.0}{2867.2}{2800}}
\newcommand{\wastpF}{\algline{WA*,w=1.5}{\textbf{Yes}}{\emph{days}}{100.0}{\mbfseries 129.9}{1989.8}{1600}}

\newcommand{\ltscmRCC}{\algline{LTS+CM}{\textbf{Yes}}{2d04h00m}{\mbfseries 100.0}{81.7}{498.0}{16}}

\newcommand{\allenRCB}{\algline{GBFS(A+M)}{Yes}{9m}{100.0}{378.0}{171300.0}{155700}}
\newcommand{\allenRCC}{\algline{GBFS(A+M)}{Yes}{9m}{\mbfseries 100.0}{378.0}{171300.0}{155700}}

\newcommand{\tueroLTSTSP}{\algline{LevinTS$(\pi^{\textsc{sg}})$}{Yes}{4h33m}{100.0}{\mbfseries 40.9}{570.0}{\NA}}
\newcommand{\tueroPHSTSP}{\algline{PHS$^*(\pi^{\textsc{sg}})$}{Yes}{1h15m}{100.0}{41.7}{\mbfseries 41.9}{\NA}}

\newcommand{\lhblstpS}{LHBL(50,B=1) & No & \mbfseries 100.0 & \std{$\pm$0.0} & {\mbfseries $^\dagger$601.0} & & {\NA} & & 380 & \std{$\pm$0} & 6d00h00m}
\newcommand{\lhblRC}{LHBL(50,B=100)  & No & \mbfseries 100.0 & \std{$\pm$0.0} & {$^\dagger$800\,000.0} & & {\NA} & & 3780 & \std{$\pm$210} & 10d00h00m}
\newcommand{\lhblsRC}{LHBL$_{\text{S}}$(50,B=1) & No & \mbfseries 100.0 & \std{$\pm$0.0} & {$^\dagger$2\,819.0} & & {\NA} & & 620 & \std{$\pm$100} & 10d00h00m}
\newcommand{\lhblLOS}{LHBL(50,B=100) & No & 91.7 & \std{$\pm$11.1} & {$^\dagger3\,900\,000.0$} & & {\NA} & & 12530 & \std{$\pm$7200} & 3d00h00m}

\providecommand{\std}[1]{{\scriptsize\textcolor{gray}{#1}}}
\newcommand{\tableStandard}{%
\begingroup
\sisetup{detect-all=true,group-minimum-digits=3,table-align-text-before=false,table-number-alignment=right,table-text-alignment=right}
\centering
\newcolumntype{H}{>{\setbox0=\hbox\bgroup}c<{\egroup}@{}}
\begin{tabular}{@{}HlHS[table-format=3.2]@{\ }lS[table-format=6.1]@{\ }lS[table-format=3.1]@{\ }lS[table-format=6.0]@{\ }lr@{}}
\toprule
\textbf{Domain} & \textbf{Algorithm} & \textbf{Bootstrap?} & \multicolumn{2}{c}{\textbf{\%solved}} & \multicolumn{2}{c}{\textbf{Expansions}} & \multicolumn{2}{c}{\textbf{Length}} & \multicolumn{2}{c}{\textbf{Test (ms)}} & \textbf{Train} \\
\midrule
\multicolumn{12}{c}{\cellcolor{gray!30}\textbf{Boxoban} (50k)} \\
\midrule
& \phsboxoban\\
& \waboxoban\\
& \tueroLTSboxoban\\
& \tueroPHSboxoban\\
& \ltscmboxoban\\
& \LTSa{} & \textbf{Yes} & 100.0 & \std{$\pm$0.0} & 2200.0 & \std{$\pm$150} & 44.4 & \std{$\pm$0.3} & 39 & \std{$\pm$3} & 5m \\
& \rootlts{} (ours) & \textbf{Yes} & 100.0 & \std{$\pm$0.0} & \mbfseries 522.0 & \std{$\pm$66} & 39.9 & \std{$\pm$0.1} & \mbfseries 7 & \std{$\pm$1} & 6m \\
\midrule
\multicolumn{12}{c}{\cellcolor{gray!30}\textbf{Boxoban Hard} (450k)} \\
\midrule
& \exposeboxobanhard\\
& \tueroLTSboxobanhard\\
& \tueroPHSboxobanhard\\
& \ltscmboxobanhard\\
& \LTSa{} & \textbf{Yes} & 99.93 & \std{$\pm$0.05} & 20560.0 & \std{$\pm$870} & 74.6 & \std{$\pm$0.2} & 439 & \std{$\pm$19} & 34m \\
& \rootlts{} (ours) & \textbf{Yes} & \mbfseries 100.0 & \std{$\pm$0.0} & \mbfseries 1951.0 & \std{$\pm$65} & 71.7 & \std{$\pm$0.2} & \mbfseries 26 & \std{$\pm$1} & 38m \\
\midrule
\multicolumn{12}{c}{\cellcolor{gray!30}\textbf{The Witness} (50k)} \\
\midrule
& \phswitness\\
& \wawitness\\
& \ltscmwitness\\
& \LTSa{} & \textbf{Yes} & \mbfseries 100.0 & \std{$\pm$0.0} & 152.0 & \std{$\pm$19} & 15.4 & \std{$\pm$0.0} & 4 & \std{$\pm$0} & 7m \\
& \rootlts{} (ours) & \textbf{Yes} & \mbfseries 100.0 & \std{$\pm$0.0} & \mbfseries 67.8 & \std{$\pm$1.7} & 15.0 & \std{$\pm$0.0} & \mbfseries 2 & \std{$\pm$0} & 8m \\
\midrule
\multicolumn{12}{c}{\cellcolor{gray!30}\textbf{STP $5{\times}5$} (50k)} \\
\midrule
& \phsstpF\\
& \wastpF\\
& \ltscmstpF\\
& \LTSa{} (orig) & \textbf{Yes} & 100.0 & \std{$\pm$0.0} & 2262.0 & \std{$\pm$49} & 177.0 & \std{$\pm$3.0} & 25 & \std{$\pm$1} & 8m \\
& \rootlts{} (orig, ours) & \textbf{Yes} & 100.0 & \std{$\pm$0.0} & 1290.0 & \std{$\pm$130} & 205.7 & \std{$\pm$5.9} & 12 & \std{$\pm$1} & 7m \\
& \LTSa{} & \textbf{Yes} & 100.0 & \std{$\pm$0.0} & 1585.0 & \std{$\pm$93} & 214.0 & \std{$\pm$23} & 9 & \std{$\pm$1} & 3m \\
& \rootlts{} (ours) & \textbf{Yes} & 100.0 & \std{$\pm$0.0} & \mbfseries 458.0 & \std{$\pm$16} & 191.7 & \std{$\pm$2.2} & \mbfseries 2 & \std{$\pm$0} & 2m \\
\midrule
\multicolumn{12}{c}{\cellcolor{gray!30}\textbf{STP $6{\times}6$} (100k)} \\
\midrule
& \lhblstpS\\
& \LTSa{} & \textbf{Yes} & 88.9 & \std{$\pm$7.5} & \NAp &  & \NAp &  & \NAp &  & 16m \\
& \rootlts{} (ours) & \textbf{Yes} & \mbfseries 100.0 & \std{$\pm$0.0} & {$^{\dagger}$}1540.0 & \std{$\pm$180} & 445.0 & \std{$\pm$22} & \mbfseries 11 & \std{$\pm$2} & 7m \\
\midrule
\multicolumn{12}{c}{\cellcolor{gray!30}\textbf{STP $7{\times}7$} (400k)} \\
\midrule
& \LTSa{} & \textbf{Yes} & 9.7 & \std{$\pm$6.2} & \NAp &  & \NAp &  & \NAp &  & 1h13m \\
& \rootlts{} (ours) & \textbf{Yes} & \mbfseries 100.0 & \std{$\pm$0.0} & 8200.0 & \std{$\pm$\num{7700}} & 772.0 & \std{$\pm$36} & 90 & \std{$\pm$100} & 53m \\
\midrule
\multicolumn{12}{c}{\cellcolor{gray!30}\textbf{Rubik's Cube} (100k)} \\
\midrule
& \allenRCC\\
& \lhblRC\\
& \lhblsRC\\
& \ltscmRCC\\
& \LTSa{} & \textbf{Yes} & 6.12 & \std{$\pm$0.62} & \NAp &  & \NAp &  & \NAp &  & 37m \\
& \rootlts{} (ours) & \textbf{Yes} & \mbfseries 100.0 & \std{$\pm$0.0} & {{$^{\dagger}$}\mbfseries{\num{168.0}}} & \std{$\pm$26} & \mbfseries 71.9 & \std{$\pm$6.7} & \mbfseries 3 & \std{$\pm$1} & 8m \\
\midrule
\multicolumn{12}{c}{\cellcolor{gray!30}\textbf{Lights Out $7{\times}7$} (100k)} \\
\midrule
& \lhblLOS\\
& \LTSa{} & \textbf{Yes} & \mbfseries 100.0 & \std{$\pm$0.0} & {$^{\dagger}$}219.0 & \std{$\pm$12} & 110.1 & \std{$\pm$5.6} & 4 & \std{$\pm$0} & 13m \\
& \rootlts{} (ours) & \textbf{Yes} & \mbfseries 100.0 & \std{$\pm$0.0} & {{$^{\dagger}$}\mbfseries{\num{161.0}}} & \std{$\pm$17} & \mbfseries 66.0 & \std{$\pm$4.2} & \mbfseries 3 & \std{$\pm$0} & 15m \\
\bottomrule
\end{tabular}
\endgroup
}

\newcommand{\tableDataEfficiency}{%
\begingroup
\sisetup{detect-all=true,group-minimum-digits=3,table-align-text-before=false,table-number-alignment=right,table-text-alignment=right}
\centering
\newcolumntype{H}{>{\setbox0=\hbox\bgroup}c<{\egroup}@{}}
\begin{tabular}{@{}HlHS[table-format=3.2]@{\ }lS[table-format=4.1]@{\ }lS[table-format=3.1]@{\ }lS[table-format=3.0]@{\ }lr@{}}
\toprule
\textbf{Domain} & \textbf{Algorithm} & \textbf{Bootstrap?} & \multicolumn{2}{c}{\textbf{\%solved}} & \multicolumn{2}{c}{\textbf{Expansions}} & \multicolumn{2}{c}{\textbf{Length}} & \multicolumn{2}{c}{\textbf{Test (ms)}} & \textbf{Train} \\
\midrule
\multicolumn{12}{c}{\cellcolor{gray!30}\textbf{Boxoban} (3k)} \\
\midrule
& \LTSa{} & \textbf{Yes} & 99.98 & \std{$\pm$0.04} & 8620.0 & \std{$\pm$780} & 42.2 & \std{$\pm$0.2} & 165 & \std{$\pm$18} & 32s \\
& \rootlts{} & \textbf{Yes} & \mbfseries 100.0 & \std{$\pm$0.0} & \mbfseries 1900.0 & \std{$\pm$140} & \mbfseries 39.0 & \std{$\pm$0.2} & \mbfseries 25 & \std{$\pm$2} & 46s \\
\midrule
\multicolumn{12}{c}{\cellcolor{gray!30}\textbf{STP $5{\times}5$} (3k)} \\
\midrule
& \LTSa{} & \textbf{Yes} & 0.60 & \std{$\pm$0.48} & \NAp &  & \NAp &  & \NAp &  & 59s \\
& \rootlts{} & \textbf{Yes} & \mbfseries 100.0 & \std{$\pm$0.0} & 1349.0 & \std{$\pm$81} & 256.4 & \std{$\pm$5.9} & 8 & \std{$\pm$1} & 45s \\
\midrule
\multicolumn{12}{c}{\cellcolor{gray!30}\textbf{Rubik's Cube} (3k)} \\
\midrule
& \LTSa{} & \textbf{Yes} & 0.0 & \std{$\pm$0.0} & \NAp &  & \NAp &  & \NAp &  & 2m \\
& \rootlts{} & \textbf{Yes} & \mbfseries 100.0 & \std{$\pm$0.0} & 780.0 & \std{$\pm$300} & 105.6 & \std{$\pm$7.8} & 16 & \std{$\pm$8} & 1m \\
\bottomrule
\end{tabular}
\endgroup
}

\newcommand{\tableLengthGen}{%
\begingroup
\sisetup{detect-all=true,group-minimum-digits=3,table-align-text-before=false,table-number-alignment=right,table-text-alignment=right}
\centering
\newcolumntype{H}{>{\setbox0=\hbox\bgroup}c<{\egroup}@{}}
\begin{tabular}{@{}HlHS[table-format=3.2]@{\ }lS[table-format=5.1]@{\ }lS[table-format=3.1]@{\ }lS[table-format=4.0]@{\ }lr@{}}
\toprule
\textbf{Domain} & \textbf{Algorithm} & \textbf{Bootstrap?} & \multicolumn{2}{c}{\textbf{\%solved}} & \multicolumn{2}{c}{\textbf{Expansions}} & \multicolumn{2}{c}{\textbf{Length}} & \multicolumn{2}{c}{\textbf{Test (ms)}} & \textbf{Train} \\
\midrule
\multicolumn{12}{c}{\cellcolor{gray!30}\textbf{STP $5{\times}5$ --- L40} (50k, $\le$40 scrambles)} \\
\midrule
& \LTSa{} & \textbf{Yes} & 12.7 & \std{$\pm$3.2} & \NAp &  & \NAp &  & \NAp &  & 1m \\
& \rootlts{} (ours) & \textbf{Yes} & \mbfseries 100.0 & \std{$\pm$0.0} & 4730.0 & \std{$\pm$430} & 272.4 & \std{$\pm$6.0} & 38 & \std{$\pm$4} & 1m \\
\midrule
\multicolumn{12}{c}{\cellcolor{gray!30}\textbf{Rubik's Cube --- L10} (100k, $\le$10 scrambles)} \\
\midrule
& \LTSa{} & \textbf{Yes} & 3.14 & \std{$\pm$0.67} & \NAp &  & \NAp &  & \NAp &  & 2m \\
& \rootlts{} (ours) & \textbf{Yes} & \mbfseries 100.0 & \std{$\pm$0.0} & 10800.0 & \std{$\pm$\num{1000}} & 42.5 & \std{$\pm$1.7} & 274 & \std{$\pm$33} & 2m \\
\midrule
\multicolumn{12}{c}{\cellcolor{gray!30}\textbf{Rubik's Revenge --- L25} (1M, $\le$25 scrambles)} \\
\midrule
& \LTSa{} & \textbf{Yes} & 0.0 & \std{$\pm$0.0} & \NAp & & \NAp & & \NAp & & 1d05h01m \\
& \rootlts{} (ours) & \textbf{Yes} & \mbfseries 100.0 & \std{$\pm$0.0} & 1540.0 & \std{$\pm$600} & 210.0 & \std{$\pm$15} & 220 & \std{$\pm$110} & 20h14m \\
\bottomrule
\end{tabular}
\endgroup
}

\newcommand{\tablePolo}{%
\begingroup
\sisetup{detect-all=true,group-minimum-digits=3,table-align-text-before=false,table-number-alignment=right,table-text-alignment=right}
\centering
\newcolumntype{H}{>{\setbox0=\hbox\bgroup}c<{\egroup}@{}}
\begin{tabular}{@{}HllHS[table-format=3.1]@{\ }lS[table-format=4.1]@{\ }lS[table-format=3.1]@{\ }lS[table-format=3.0]@{\ }lr@{}}
\toprule
\textbf{Domain} & \textbf{Algorithm} & \textbf{Pruning} & \textbf{Bootstrap?} & \multicolumn{2}{c}{\textbf{\%solved}} & \multicolumn{2}{c}{\textbf{Expansions}} & \multicolumn{2}{c}{\textbf{Length}} & \multicolumn{2}{c}{\textbf{Test (ms)}} & \textbf{Train} \\
\midrule
\multicolumn{13}{c}{\cellcolor{gray!30}\textbf{POLO-19 ($5{\times}5$ Window)} (100k)} \\
\midrule
& \LTSa{} & None & \textbf{Yes} & 52.0 & \std{$\pm$20} & \NAp &  & \NAp &  & \NAp &  & 1h00m \\
& \rootlts{} & None & \textbf{Yes} & 60.0 & \std{$\pm$44} & \NAp &  & \NAp &  & \NAp &  & 1h22m \\
& \LTSa{} & Local & \textbf{Yes} & 16.5 & \std{$\pm$8.1} & \NAp &  & \NAp &  & \NAp &  & 55m \\
& \rootlts{} & Local & \textbf{Yes} & 43.0 & \std{$\pm$23} & \NAp &  & \NAp &  & \NAp &  & 1h07m \\
& \rootlts{} & Soft & \textbf{Yes} & \mbfseries 100.0 & \std{$\pm$0.0} & 8100.0 & \std{$\pm$\num{2500}} & 335.0 & \std{$\pm$50} & 330 & \std{$\pm$130} & 1h21m \\
\bottomrule
\end{tabular}
\endgroup
}

\newcommand{\tableTSP}{%
\begingroup
\sisetup{detect-all=true,group-minimum-digits=3,table-align-text-before=false,table-number-alignment=right,table-text-alignment=right}
\centering
\newcolumntype{H}{>{\setbox0=\hbox\bgroup}c<{\egroup}@{}}
\begin{tabular}{@{}HlHS[table-format=3.1]@{\ }lS[table-format=3.1]@{\ }lS[table-format=2.1]@{\ }lS[table-format=2.0]@{\ }lr@{}}
\toprule
\textbf{Domain} & \textbf{Algorithm} & \textbf{Bootstrap?} & \multicolumn{2}{c}{\textbf{\%solved}} & \multicolumn{2}{c}{\textbf{Expansions}} & \multicolumn{2}{c}{\textbf{Length}} & \multicolumn{2}{c}{\textbf{Test (ms)}} & \textbf{Train} \\
\midrule
\multicolumn{12}{c}{\cellcolor{gray!30}\textbf{Grid TSP} (20k)} \\
\midrule
& \tueroLTSTSP\\
& \tueroPHSTSP\\
& \LTSa{} & \textbf{Yes} & 100.0 & \std{$\pm$0.0} & 74.8 & \std{$\pm$7.6} & 53.0 & \std{$\pm$1.4} & 1 & \std{$\pm$0} & 2m \\
& \rootlts{} (ours) & \textbf{Yes} & 100.0 & \std{$\pm$0.0} & 79.4 & \std{$\pm$5.2} & 45.4 & \std{$\pm$0.9} & 1 & \std{$\pm$0} & 4m \\
\bottomrule
\end{tabular}
\endgroup
}

\newcommand{\tableHyperparams}{%
\begingroup
\centering
\begin{tabular}{@{}lcc@{}}
\toprule
\textbf{Hyperparameter} & \rootlts{} & \LTSa{} \\
\midrule
Policy learning rate $\eta_\pi$ & $2/M$ & $8/M$ \\
Rerooter learning rate $\eta_w$ & $1/M$ & --- \\
Depth parameter $\beta^w_{\text{depth}}$ (init, Adam LR) & $2$ ($\eta = 0.03$) & --- \\
\midrule
Training visit slack (after first solution) & \multicolumn{2}{c}{$2\times$} \\
Test visit slack (after first solution) & \multicolumn{2}{c}{$1\times$} \\
Optimizer & \multicolumn{2}{c}{AdamW ($\beta_1 = 0.7$, $\beta_2 = 0.9$, $\epsilon = 10^{-8}$)} \\
Weight decay (policy / rerooter) & \multicolumn{2}{c}{$0.01\,\eta_\pi$ / $0$} \\
Uniform action mixing $\varepsilon_{\text{mix}}$ & \multicolumn{2}{c}{$10^{-3}$} \\
Parameter clipping $|\beta|$ & \multicolumn{2}{c}{$\le \ln 10^4$} \\
\bottomrule
\end{tabular}
\endgroup
}

\newcommand{\tableDomains}{%
\begingroup
\centering
\small
\setlength{\tabcolsep}{2.8pt}
\begin{tabular}{@{}lrrrrccrrrr@{}}
\toprule
 & & & \multicolumn{2}{c}{\textbf{Problems}} & \multicolumn{2}{c}{\textbf{Source / Gen.}} & & & \multicolumn{2}{c}{\textbf{Budget}} \\
\cmidrule(lr){4-5} \cmidrule(lr){6-7} \cmidrule(lr){10-11}
\textbf{Domain} & $A$ & $M$ & \textbf{Train} & \textbf{Test} & \textbf{Train} & \textbf{Test} & \textbf{Boot.} & \textbf{Batch} & \textbf{Train} & \textbf{Test} \\
\midrule
\multicolumn{11}{@{}l}{\emph{Standard benchmarks}} \\
Boxoban Hard & 4 & 110 & 450k & 3\,332 & \multicolumn{2}{c}{\citep{boxobanlevels}} & 1 & 1k & 20k & 3M \\
Boxoban & 4 & 110 & 50k & 1k & \multicolumn{2}{c}{\citep{boxobanlevels}} & 3 & 1k & 20k & 3M \\
The Witness & 4 & 126 & 50k & 1k & \multicolumn{2}{c}{\citep{orseau2021policy}} & 3 & 1k & 20k & 300k \\
STP $5{\times}5$ (orig) & 4 & 102 & 50k & 1k & [3..1k] & unif. & 3 & 1k & 20k & 300k \\
STP $5{\times}5$ & 4 & 62 & 50k & 1k & [3..1k] & unif. & 3 & 1k & 20k & 300k \\
STP $6{\times}6$ & 4 & 73 & 100k & 1k & [3..1.5k] & unif. & 3 & 1k & 20k & 300k \\
STP $7{\times}7$ & 4 & 86 & 400k & 1k & [3..2k] & unif. & 3 & 1k & 20k & 3M \\
Rubik's Cube & 12 & 191 & 100k & 1k & [5..40] & [900..1k] & 3 & 1k & 20k & 300k \\
Lights Out $7{\times}7$ & 49 & 25 & 100k & 1k & [2..40] & unif. & 3 & 1k & 20k & 300k \\
\midrule
\multicolumn{11}{@{}l}{\emph{Data efficiency (\texttt{@3k})}} \\
Boxoban \texttt{@3k} & 4 & 110 & 3k & 1k & \multicolumn{2}{c}{\citep{boxobanlevels}} & 3 & 250 & 20k & 3M \\
STP $5{\times}5$ \texttt{@3k} & 4 & 62 & 3k & 1k & [3..1k] & unif. & 6 & 250 & 20k & 300k \\
Rubik's Cube \texttt{@3k} & 12 & 191 & 3k & 1k & [5..40] & [900..1k] & 6 & 250 & 20k & 300k \\
\midrule
\multicolumn{11}{@{}l}{\emph{Length generalization}} \\
STP $5{\times}5$ L40 & 4 & 62 & 50k & 1k & [3..40] & unif. & 3 & 1k & 20k & 300k \\
Rubik's Cube L10 & 12 & 191 & 100k & 1k & [5..10] & [900..1k] & 1 & 1k & 20k & 300k \\
Rubik's Revenge L25 & 24 & 1\,541 & 1M & 1k & [5..25] & [900..1k] & 3 & 1k & 20k & 300k \\
\midrule
\multicolumn{11}{@{}l}{\emph{Partial observability ($5{\times}5$ local window)}} \\
POLO-19 & 25 & 10 & 100k & 1k & [5..500] & unif. & 3 & 1k & 20k & 300k \\
\midrule
\multicolumn{11}{@{}l}{\emph{Bootstrapping difficulty}} \\
Grid TSP & 4 & 26 & 20k & 100 & \multicolumn{2}{c}{\citep{tuero2025subgoal}} & 3 & 250 & 500k & 300k \\
\bottomrule
\end{tabular}
\endgroup
}

The domains and datasets are detailed in \cref{apdx:domains}.
Test sets contain at least 1000 problems of either truly random instances (Sliding Tile Puzzle, Lights Out), or are generated
from 900--1\,000 scrambles (Rubik's Cube/Revenge), or taken from previous works (Sokoban, Witness)~\citep{boxobanlevels,orseau2021policy}.
For Sokoban, Witness, Sliding Tile Puzzle (STP) $5\tm5$ (orig) and Rubik's Cube, we use the context models of LTS+CM.
The first three are 2D grid domains, and their context models are based on the generic `relative tiling' operator \citep{orseau2023ltscm}.
We reuse this operator for Lights Out.
For Rubik's Revenge, we reuse the context model of Rubik's Cube, where the active contexts are the set of all pairs of cubies (the moving pieces).
The original context model of LTS+CM for STP scales poorly to $7\tm7$, so we improve it to scale better.
See \cref{apdx:context_models} for more details.

We set the slack to $\slack=2$ for all experiments.
To isolate the contribution of the rerooter, we compare against LTS+CM, which we adapt to our mini-batch online learning setup with AdamW~\citep{loshchilov2018decoupled} 
with cross-entropy loss over solution trajectories, and call it \LTSa{} (also with slack $\slack=2$ for fairness).
\LTSa{} generally learns faster than LTS+CM, and both are equivalent at test time for the same learnt model parameters.
Each experiment is repeated 5 times by shuffling the training set, otherwise the algorithms are deterministic.

Every experiment is run on a single EPYC 7B13 (64 cores, 240GB RAM) server without GPU;
each test problem is solved on a single CPU core.
We use a constant search budget of 20k node visits for training on all domains (except Grid TSP: 500k), and 300k for testing (except Sokoban and STP $7\tm7$: 3M).
Per-domain dataset sizes, scramble ranges, search budgets, and numbers of bootstrap iterations (always identical for \LTSa{} and \rootlts{}) are listed in \cref{tab:domains} (p. \pageref{tab:domains}).
See \cref{apdx:more_results} for additional experimental details.

We organize our experiments into four groups of benchmarks:
\begin{itemize}
    \item Standard generalization benchmarks and comparison with published results in \cref{sec:standard};
    \item Length generalization results, including our most challenging domain, Rubik's Revenge (Rubik's Cube $4\tm4\tm4$) in \cref{sec:length_generalization};
    \item Data efficiency results on small datasets of only $3\,000$ instances in \cref{sec:data_efficiency};
    \item A partial observability problem in \cref{sec:partial_obs}.
\end{itemize}

\subsection{Standard Benchmarks and Prior Art}\label{sec:standard}

{
\begin{figure}
\centering
  \resizebox{0.8\textwidth}{!}{\tableStandard}
  \captionof{table}[Comparison between \rootlts{} and \LTSa{} and other bootstrap algorithms of the literature]{Comparison between \rootlts{} and other bootstrap algorithms of the literature on a few domains.
    See \cref{apdx:more_results} for more results.
    We report the average and standard deviation over 5 random seeds for \LTSa{} and \rootlts{}.
    Note that most prior works report only a selected seed among several.
    Numbers are reported from the cited papers below. Timings are not directly comparable due to differences in hardware and software.
    PHS*, WA*: \citep{orseau2021policy};
    LevinTS$(\pi^{\textsc{sg}})$, PHS$^*(\pi^{\textsc{sg}})$: \citep{tuero2025subgoal};
    LTS+CM: \citep{orseau2023ltscm};
    ExPoSe: \citep{mittal2022expose}.   
    GBFS(A+M): \citep{allen2021focused_macros} (expansions do not account for the length of the macro actions), Train and Test (ms) reproduced on our machine.
    ``\NA'' means ``not available'' (not reported in the corresponding paper), while ``--''  means the number is uninformative (solve rate is less than 90\%).
    Entries prefixed with ${}^{\dagger}$ report node generations (= node visits for \rootlts{} and \LTSa{}) for direct comparison with LHBL~\citep{hadar2026beyond}, which evaluates on 200 test instances on GPU and does not report solution lengths. }
  \label{tab:standard}
\end{figure}
}

Our main metrics are the percentage of problems solved (\%solved) and expansions, 
but we also report test solution length, average test time per problem, and wall-clock training time.
Note that comparison with prior work is not entirely straightforward, due to differences in objectives, training procedures, software and hardware (some use clusters or multiple GPUs).
Hence, timings especially must be read with a pinch of salt.

\paragraph{\rootlts{} vs.\ \LTSa{} (Effect of the Rerooter).}
The cleanest comparison in \cref{tab:standard} is against \LTSa{}, which uses the exact same context models, online AdamW loop, and budgets.
Across the benchmark suite, two regimes emerge (see training curves in \cref{apdx:training_curves}):
\begin{itemize}
    \item \emph{Scaling to harder combinatorial domains:} On STP $6\tm6$, \LTSa{} still performs decently but struggles to reach 100\% training solve rate within 3 bootstrap iterations (see \cref{apdx:training_curves} p.~\pageref{apdx:training_curves}), while \rootlts{} solves all training problems within the first bootstrap iteration.
    The divide grows further when scaling to STP $7\tm7$, and Rubik's Cube, where \LTSa{} bootstraps even slower;
    on Rubik's Cube, \LTSa{} takes over 15 bootstrap iterations (not shown on the figures), while \rootlts{} bootstraps to perfect solve rate within half a bootstrap iteration.
    This clearly demonstrates the efficiency of the learnt rerooter, compared to learning the policy alone.
    
    \item \emph{Expansion speedups where both bootstrap:} Even when the policy alone is sufficient to bootstrap to perfect test solve rate,
    the rerooter can still help significantly on expansions (while sometimes even reducing the solution length):
    compared to \LTSa{}, \rootlts{} cuts test expansions by a factor of 4 on Boxoban, a factor of 10 on Boxoban Hard, a factor of 2 on The Witness, and a factor of 3 on STP $5\tm5$.
\end{itemize}

Direct comparisons (in particular of timings) in \cref{tab:standard}  must be read cautiously due to differences in hardware, implementations, and reporting protocols (prior works often report a selected seed, whereas we report 5-seed averages). Nevertheless, the test times of LTS+CM, \LTSa{} and \rootlts{} are on a single CPU core (at ${\sim}$2.5GHz) with no GPU, and training was done on a single 64-CPU server, while some previous work \citep{tuero2025subgoal,hadar2026beyond} used GPUs to train the neural network. \citet{orseau2021policy} used a CPU cluster to train the neural networks.

\paragraph{Policy- and Subgoal-Guided Bootstrap Search.}
LTS+CM~\citep{orseau2023ltscm} uses the same context models as \LTSa{} and \rootlts{}, but with full-batch optimization.
PHS*~\citep{orseau2021policy} combines a neural policy with a learnt cost-to-go heuristic.
LevinTS$(\pi^{\textsc{sg}})$ and PHS*$(\pi^{\textsc{sg}})$~\citep{tuero2025subgoal} augment neural LTS and PHS* with subgoals discovered by clustering search nodes, which helps exploration at a substantial computational overhead.%
\footnote{Boxoban results are from GitHub: \url{https://github.com/tuero/sgps-sokoban}.}
ExPoSe~\citep{mittal2022expose} pre-trains a neural policy and value network on A* solutions over all 1.35M Boxoban levels and adapts its parameters online during search.
Across every shared domain,
compared to the best previous bootstrap method,
\rootlts{}, while training orders of magnitude faster, requires the fewest test-time expansions:
almost 3 times fewer expansions on Boxoban (vs PHS*$(\pi^{\textsc{sg}})$),
6 times fewer expansions on Boxoban Hard (vs LTS+CM),
and 4 times fewer expansions on STP $5\tm5$ (vs WA*).
On Rubik's Cube, \rootlts{} trains on 100k random problems (generated with a random walk of length at most 40) in 8 minutes and expands on the fully random test set about 3 times fewer nodes than LTS+CM, which required $50\tm$ more problems fed as a growing curriculum over more than 2 days.

\paragraph{Heuristic-Guided Search.}
In the strict bootstrap setting, neural WA*~\citep{orseau2021policy} learns a distance-to-go heuristic ($w{=}1.5$). It finds shorter solutions on Boxoban and STP $5\tm5$, but expands $4$--$8\tm$ more nodes than \rootlts, and struggles on The Witness (18\,000 vs.\ 70 expansions), possibly because in this domain it is easier for a policy to choose a local action than it is to estimate an accurate distance to the goal.

\paragraph{Limited-Horizon Bellman-based Learning (LHBL).}
We also include LHBL~\citep{hadar2026beyond} (AAAI 2026) as a recent RL-with-heuristic-search baseline on STP~$6\tm6$, Rubik's Cube, and Lights Out~$7\tm7$.
LHBL extends DeepCubeA~\citep{agostinelli2019rubik} by replacing single-step Bellman updates on backward-scrambled states with multi-step Bellman backups over a forward limited-horizon search tree of 50 expansions (and a single-step-backup variant $\text{LHBL}_{\mathrm{S}}$).
Because training states are produced by forward search from each sampled root rather than directly from the reverse generator, LHBL requires $50\tm$ fewer backward-generated states than DeepCubeA and supersedes it in the satisficing regime.
In principle, LHBL could be used in our forward-only setting from a dataset of unsolved problems.
However, the authors stress that the backward generator allows for tuning the training distance to the goal adequately, and thus LHBL still makes stronger assumptions than our bootstrap setting.
Moreover, LHBL still requires billions of training states over 3--12 days on an RTX~4090 GPU.
In \cref{tab:standard}, LHBL reports node generations (marked ${}^{\dagger}$; solution lengths are not reported) over 200 DeepCubeA test instances---our test instances are of equivalent difficulty on Lights Out $7\tm7$ and Rubik's Cube.%
\footnote{DeepCubeA's STP $6\tm6$ test set, generated by random walks (mean Manhattan distance 92.5), is easier than ours, which samples uniformly random solvable permutations (mean Manhattan distance 134.9).}
We report the best performing LHBL configuration, where B is the expansion batch size.
On Rubik's Cube, the single-step Bellman update $\text{LHBL}_{\mathrm{S}}$ clearly outperforms the multistep LHBL.
For apples-to-apples comparison, we likewise report total node visits (${}^{\dagger}$) for \rootlts{} (and \LTSa{} on Lights Out~$7\tm7$).
Despite training in at most 15 minutes on CPU without a backward generator, \rootlts{} solves 100\% of all 1\,000 test instances, outperforming LHBL on Rubik's Cube ($16\tm$ fewer generated nodes and $200\tm$ faster than $\text{LHBL}_{\mathrm{S}}$, despite using only a single CPU at test time) and Lights Out~$7\tm7$ ($100\%$ vs.\ $91.7\%$ solved, over $10\,000\tm$ fewer generated nodes), while on STP~$6\tm6$ LHBL achieves fewer generated nodes (600 vs.\ 1\,500) at ${\sim}35\tm$ higher wall-clock solve time and more than $1\,000\tm$ longer training time.%

\paragraph{Macro-Action Discovery.}
GBFS(A+M)~\citep{allen2021focused_macros} discovers low-side-effect macro-actions within a small 1M-step search budget and plans with Greedy Best-First Search.
While it trains quickly on Rubik's Cube (9m) without supervision, it produces more than 5 times longer solutions (${\sim}$380 vs.\ ${\sim}$70) and $1\,000\tm$ more expansions than \rootlts{} (171\,300, not counting primitive steps inside macro-actions, vs.\ ${\sim}$170).

\begin{remark}[Shorter solutions at test time]
Although this paper targets fast bootstrapping and low search effort rather than minimal solution length, solutions can be shortened \emph{at test time} for a fixed trained model by increasing either $\betadepth$ (penalizing deep rerooting) or the test slack $\slack_{\text{test}}$ (monotonically shortening solutions at the cost of a linear factor $\slack_{\text{test}}$ in expansions; see \cref{apdx:slack_betadepth_test}).   
For example, on Rubik's Cube, increasing $\betadepth$ and the slack $\slack_{\text{test}}$ reduces average test length from ${\sim}70$ to ${\sim}$48 quarter-turn moves (QTM).
\end{remark}

\subsection{Length Generalization and Rubik's Revenge}\label{sec:length_generalization}

In many planning and reasoning domains, training data consists mostly of short or easy instances---and even on uniform datasets, early bootstrap iterations only solve the shallowest problems---whereas test instances require substantially longer solutions.
A search-and-learning algorithm that can compose short learnt skills into long trajectories should therefore generalize far beyond the horizon seen during training.

To test this length-generalization ability under a strong train--test distribution shift, we train on shallow random walks and evaluate on fully scrambled test sets (\cref{tab:lengthgen}):
STP~$5\tm5$--L40 uses 50k training problems from walks of length at most 40 (vs.\ 1000 in \cref{tab:standard}),
Rubik's Cube--L10 uses 100k problems from walks of length 5 to 10 (vs.\ 5 to 40),
and Rubik's Revenge--L25 uses 1M problems from walks of length 5--25.
Random walks are unsanitized, so consecutive moves may cancel.

Generalizing to fully mixed states from such shallow training data is highly non-trivial, and indeed, with only a policy, \LTSa{} solves less than 13\% of the test set on any of the three domains.
For Rubik's Cube, the mixing time exceeds 26 half-turns~\citep{qu2024rubikscubescramblingrequires} (and thus likely $>30$ quarter-turns), yet training on problems generated by random walks of length at most 10 suffices for \rootlts{} to solve 100\% of random test cubes in just 2 minutes of bootstrapping.
Similarly, on STP~$5\tm5$, even the short solutions found by WA* (\cref{tab:standard}) average over $120$ steps, yet \rootlts{} solves 100\% of random test puzzles from training walks at most $40$ steps long, while \LTSa{} solves less than 13\% of the test set.

\begin{wrapfigure}[20]{R}{0.35\textwidth}
    \centering
    \includegraphics[width=0.7\linewidth, trim=0 10 134 0, clip]{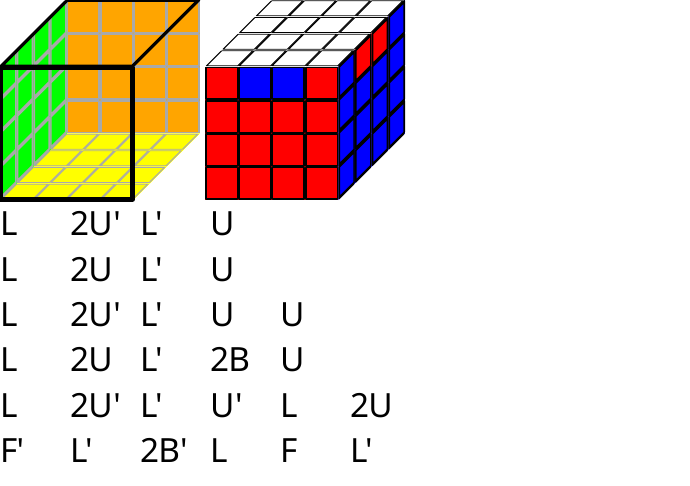}
    \caption{A `parity' problem and a solution found by \rootlts{} (SiGN notation).
    Two pairs of edge cubies are swapped. Solving the cube requires a long sequence of actions that makes the cube look more scrambled than in its current position. Note the $5\tm$-repeated pattern \texttt{L 2U(') L'}.}
    \label{fig:parity_problem}
\end{wrapfigure}
\paragraph{Rubik's Revenge.}
To our knowledge, \rootlts{} is the first algorithm to successfully bootstrap on Rubik's Revenge (the $4\tm4\tm4$ Rubik's Cube).
Compared to the $3\tm3\tm3$ Rubik's Cube, Rubik's Revenge is vastly harder to bootstrap on:
the state space is more than quadratically larger ($7.4\cdot 10^{45}$ vs.\ $4.3\cdot 10^{19}$), the branching factor doubles (24 vs.\ 12), and the number of moving pieces (`cubies') nearly triples (56 vs.\ 20).
Moreover, unlike Rubik's Cube, some cubies are visually ambiguous and certain configurations exhibit \emph{parity errors} requiring long, specific sequences of more than 20 moves to resolve~--- see \cref{fig:parity_problem}, in SiGN notation.%
\footnote{\url{https://www.speedsolving.com/wiki/index.php?title=SiGN_notation}}
On the training set, \LTSa{} plateaus at 50\% solve rate after 3 bootstrap iterations (and barely reaches 53\% even after 8 bootstrap iterations), and solves 0\% of test cubes,
while \rootlts{} already solves all problems of the test set in ${\sim}$1\,500 expansions on average.
Some strategies discovered by \rootlts{} are shown in \cref{apdx:rubiks_revenge_algs}.
A naive cubie-by-cubie strategy places and orients each of the 56 cubies in turn, typically requiring 6--10 quarter-turn moves per cubie (336--560 moves total).
The solutions discovered by \rootlts{} (length 210) fall well below this range while remaining well above the information-theoretic lower bound ($\log_{24}(7.4\cdot 10^{45}) \approx 33$ moves), indicating that \rootlts{} learns a genuine multi-piece subtask decomposition---as confirmed by \cref{fig:rr_solved_cubies} in \cref{apdx:rubiks_revenge_algs}, which shows a steady decrease in the number of misplaced cubies along test solutions.

Overall, this strong length generalization arises from the combination of two ingredients:
a simple, compositional context model (local tilings or pairwise cubie relations) whose features remain meaningful far from the goal,
and the rerooter's subtask decomposition, which chains short learnt transitions into long test solutions without incurring the exponential depth penalty of a flat policy.

\begin{table}[tb!]
    \centering
    \tableLengthGen
    \caption{Length generalization test results. `L$N$' means the training problems are generated with a random walk of at most $N$ steps (scrambles).}
    \label{tab:lengthgen}
\end{table}

\subsection{Data Efficiency: Sokoban, STP \texorpdfstring{$5\tm5$}{5x5}, and Rubik's Cube}\label{sec:data_efficiency}

To assess the data efficiency of the algorithms, we trained both \LTSa{} and \rootlts{} on severely reduced training sets 
of only 3\,000 problems selected randomly from the larger training sets on Sokoban, STP $5\tm5$ and Rubik's Cube.
The results are reported in \cref{tab:dataeff}.
On Sokoban, after being trained for less than one minute, \rootlts{} is almost 5 times more efficient on the test set than \LTSa,
and as efficient as LTS+CM trained on the whole 50k dataset.
On STP $5\tm5$, \LTSa{} fails to solve even 1\% of the test set,
while after one minute of bootstrapping \rootlts{} solves the whole test set just as fast as \LTSa{} trained on the whole training set (see \cref{tab:standard}).
On Rubik's Cube, \LTSa{} fails to solve any test problem, while \rootlts{} solves 100\% already after just 1 minute of bootstrapping.

\begin{table}[htpb!]
    \centering
    \tableDataEfficiency
    \caption{Data efficiency test results.}
    \label{tab:dataeff}
\end{table}

\subsection{Partial Observability: Soft Pruning by Rerooter Dampening}\label{sec:partial_obs}

\newcommand{\partS}{\hat{\mathcal{S}}} %

In all domains considered above, the full state is observable, allowing standard transposition-table pruning whenever a state has already been visited (reducing tree search to graph search).
In partially observable domains, however, full-state pruning is impossible, and hard pruning based only on \emph{partial} observations risks incompleteness by discarding branches that differ in unobserved parts of the state.

Here we show that \rootlts{} naturally supports a form of \emph{soft pruning}: dampening rerooting weights on duplicate partial states limits redundant exploration while preserving search completeness.
Let $\mathcal{S}$ be the full state space, $\partS$ the partial observation space, and $\hat s_t\in\partS$ the partial state observed at node $n_t$.
We define the \emph{multiplicity} $q_t(\hat s)$ as the number of times partial state $\hat s$ has been visited up to search step $t$:
\begin{align*}
    q_t(\hat s) &= |\{j \leq t: \hat s_j = \hat s\}|\,.
\end{align*}

\paragraph{Soft Pruning by Dampening Rerooting Weights.}
Recall that $v_t \in [0,1]$.
We define the dampened pre-robust weight $v'_t = v_t / q_t(\hat s_t)$ and apply robustness on top, $w = \rob(v')$:
the first visit to $\hat s$ keeps its full weight $v_{t_1}$, the second receives $v_{t_2}/2$, and so on.
Let $\partS_T$ be the set of distinct partial states visited up to step $T$.
Then the cumulative weight $v'_{\leq T}$ satisfies
\begin{align*}
    v'_{\leq T}
    &= \sum_{t\leq T} \frac{v_t}{q_t(\hat s_t)}
    = \sum_{\hat s \in \partS_T} \sum_{\substack{j \leq T, \\ \hat s_j = \hat s}} \frac{v_j}{q_j(\hat s)}
    \leq \sum_{\hat s \in \partS_T} \sum_{j= 1}^{q_T(\hat s)} \frac1j \\
    &\leq \sum_{\hat s \in \partS_T} (1+\ln q_T(\hat s))
    \leq |\partS_T|\left(1+\ln \frac{T}{|\partS_T|}\right)\,,
\end{align*}
where the last step uses Jensen's inequality.
This is an extreme worst-case bound (setting every $v_j = 1$); in practice, the learnt rerooter assigns $v_j \ll 1$ to unpromising partial states, keeping $v'_{\leq T}$ much smaller still.
Substituting into \cref{cor:robust_bound}, the factor $v'_{\leq T_i} / v'_{T_i}$ for any subtask node $n_{T_i}$ is bounded by
\begin{align*}
    \frac{v'_{\leq T_i}}{v'_{T_i}} \leq \left(1+\ln \frac{T_i}{|\partS_{T_i}|}\right)\,|\partS_{T_i}|\, \frac{q_{T_i}(\hat s_{T_i})}{v_{T_i}}\,.
\end{align*}
Soft pruning integrates directly into the loss with no extra parameters:
along the solution path, $v'_t$ enters the all-ancestors softmax weights while $\partial(-\ln v'_t)/\partial \ln u_t = -(1-v_t)$ is unchanged (since $q_t(\hat s_t)$ is constant with respect to the model parameters);
in the negative tree term, replacing $\ln u_j$ by $\ln u'_j = \ln u_j - \ln q_j(\hat s_j)$ scales down negative-gradient pressure on duplicate partial states by $1/q_j(\hat s_j)$.%
\footnote{By contrast, hard-zeroing duplicate rerooting weights $v'_t = v_t\indicator{q_t=1}$ would remove the $\ln(T/|\partS_T|)$ factor, but does not 
work well with the all-ancestors subtask decomposition of the loss function, which assumes that all weights are non-zero.}

We compare three pruning strategies:
\begin{itemize}
    \item \textbf{No pruning ($v'=v$):} $v_{\leq T}$ can grow as $\Omega(T)$ even when $|\partS| \ll T$, inflating the bound in \cref{thm:rootlts_subtask_bound}. 
    \item \textbf{Local (hard) pruning:} $v_{\leq T} \leq |\partS_T|$, but pruning duplicate partial states can make the search incomplete, possibly preventing finding any solution at all.
    \item \textbf{Soft pruning ($v'_t = v_t / q_t(\hat s_t)$):} $v'_{\leq T} \leq |\partS_T|(1+\ln(T/|\partS_T|))$, preserving completeness and keeping every node available for subtask decomposition at the cost of a linear multiplicity factor $q_{T_i}$.
\end{itemize}

\begin{wrapfigure}[15]{R}{0.3\textwidth}
    \centering
    \includegraphics[width=0.85\linewidth]{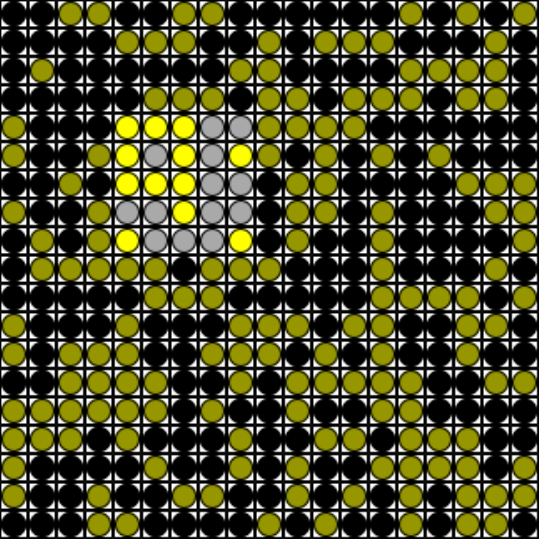}
    \caption{Partially Observable Lights Out $19\tm19$. The agent only sees a window of $5\tm5$ (highlighted) around the last switched light.}
    \label{fig:polo19_inline}
\end{wrapfigure}
\paragraph{Partially Observable Lights Out $19\tm19$ (POLO-19).}
In standard Lights Out, an action is to flip the state (on/off) of a chosen light bulb, which also flips the state of its four orthogonal neighbours; the goal is to turn off all lights (see \cref{apdx:lightsout}).
We construct a partially observable variant on a board of size $19\tm19$ (POLO-19, see \cref{fig:polo19_inline}) in which the agent starts at $(0,0)$, tracks only its current grid coordinates $(r_0, c_0)$ (the last pressed switch), and observes and acts exclusively within the $5\tm5$ window centered at $(r_0, c_0)$ ($25$ actions).
The full state space%
\footnote{Lights Out $19\tm19$ has rank deficiency 16~\citep{Oeis:A159257}, making its solvable state space of size $2^{19^2-16}\approx 10^{104}$ (times $19^2$ with agent position).}
has size ${\approx}10^{104}$, whereas the partial observation space $\hat s = (r_0, c_0, \text{5}\tm\text{5 window})$ has only $|\partS| \approx 19^2 \cdot 2^{25} \approx 10^{10}$ configurations---a minuscule fraction of $\mathcal{S}$.
The context model uses 10 mutex sets: the 9 overlapping $3\tm3$ tiles covering the $5\tm5$ visible window (with out-of-bounds cells padded) plus the last action (the coordinates of the pressed light relative to the previous position);
the position $(r_0, c_0)$ is withheld from the context model to keep the learnt policy and rerooter translation-invariant, and is used solely in the partial-state key $\hat s$ for local or soft pruning.

\paragraph{Results.}
\cref{tab:polo19} compares all three pruning strategies on 1\,000 uniformly random solvable POLO-19 instances.
Without pruning, \LTSa{} solves only ${\sim}50\%$ of test instances, and \rootlts{} ${\sim}60\%$ (with high variance).
Adding hard local pruning severely hurts both \LTSa{} and \rootlts, which confirms that the search can become incomplete and lose solutions.
By contrast, \rootlts{} with soft pruning combines duplicate suppression with completeness, solving 100.0\% of all test instances across all five seeds.

\begin{table}[tb!]
    \centering
    \tablePolo
    \caption{POLO-19 test results (5 seeds).
    Local pruning discards any branch whose partial state $\hat s = (r_0, c_0, 5\tm5\text{ window})$ has already been visited.
    Soft pruning dampens the rerooting weight via $v'_t = v_t / q_t(\hat s_t)$, preserving completeness.}
    \label{tab:polo19}
\end{table}

\begin{remark}[Soft pruning in fully observable domains]
Replacing hard transposition-table pruning with soft pruning on fully observable domains such as Rubik's Cube (\texttt{@3k} and L10) still bootstraps to 99.9{--}100\% test solve rate with comparable search effort in preliminary experiments.
The main difference with hard pruning is that soft pruning has no effect on the very first bootstrapping batch, since the rerooter is uninformed.
But once rerooting becomes helpful, dampening duplicates is enough to prevent redundant exploration without ever \mbox{(hard-)pruning} a branch. 
\end{remark}

\section{Related Work}\label{sec:related_work}

\paragraph{Planning.}
Most classical planners, including those based on landmark heuristics~\citep{hoffmann2004orderedlandmarks} or pattern databases~\citep{culberson1998pattern,edelkamp:ecp-01}, rely on a rich logical representation of the environment, such as PDDL~\citep{Ghallab1998pddl}. This representation allows classical planners to derive structural properties of the state space, such as necessary subgoals, before the search begins. In contrast, our setting assumes only a forward simulator and a set of problems of varied difficulty. The algorithm must infer the environment's structure solely through learning. 

\paragraph{Non-Bootstrap Algorithms.}
Outside the bootstrap settings, recent work has shown how to learn to solve problems by generating solution trajectories for training.
DeepCubeA~\citep{agostinelli2019rubik} learns to find near-optimal solutions to random Rubik's Cube instances, using approximate value iteration with an automatic curriculum.
LHBL~\citep{hadar2026beyond} improves upon DeepCubeA by performing limited-horizon Bellman backups. It still requires a backward simulator to generate initial states.
Designing a backward simulator is trivial on reversible domains like STP, Lights Out and Rubik's Cube (forward=backward),
but can be non-trivial in non-reversible domains like Sokoban (see \citealp{agostinelli2019rubik}),
or even just as hard as solving problems in domains like The Witness where the final state contains the solution path (DeepCubeA was not tested on The Witness).
However, LHBL is less reliant on the backward simulator than DeepCubeA and could, in principle, be adapted to our bootstrap setting where shuffled sets of initial states are available. 
Training LHBL requires billions of training states.
\citet{takano2023self,Chervov2025NeurIPSRubiks} use a more straightforward approach of supervised training on whole solution trajectories,
enabling significantly more efficient use of GPUs.
\citet{Chervov2025NeurIPSRubiks} demonstrated that their supervised learning approach scales to the $4\tm4\tm4$ Rubik's Cube,
and (at least) partially to the $5\tm5\tm5$. 
By contrast, we consider the more difficult discovery setting,
where the agent cannot have access to the solutions to difficult problems without developing the competence to find them first.
This imposes a strong reliance on \emph{search during training}.

\paragraph{Subgoals, Options and Macros.}
Search algorithms have been augmented with learnt subgoal generators for high-level planning,
but this can lead to incomplete algorithms~\citep{czechowski2021subgoal,kujanpaa2023hierarchical} due to imperfect subgoal construction and scalability issues in complex environments~\citep{kujanpaa2023hybrid}, and can have substantial computational overhead~\citep{tuero2025subgoal}.
In Reinforcement Learning, the \emph{options} framework~\citep{sutton1999options} can help address long-horizon problems by introducing \emph{temporal abstractions}~--- policies that execute for multiple steps until a termination condition is met.
Similar approaches have been applied to search algorithms using macro-actions~\citep{korf1985macro,allen2021focused_macros}.
By augmenting the low-level action space, these high-level abstractions allow the agent to bridge long horizons and compose behaviours.
However, options are notoriously difficult to learn and are still the subject of intensive research:
the macro-action space must be heavily constrained to limit the branching factor,
learnt options tend to be redundant or collapse to single steps~\citep{arumugam2025enhancinghierarchicalreinforcementlearning}, and long-horizon options are hard to compose~\citep{nayyar2025autonomous}.
By contrast, the high-level rerooting abstraction of \rootlts{} bypasses these pitfalls:
it does not require a terminating condition, nor an explicit inference of subgoals,
the action space remains the low-level one,
and LTS instances are automatically composed by aggregating them into a single cost function.

\paragraph{\rootlts{} with Slenderness $\slend$ \citep{orseau2025exponential}.}
In earlier work~\citep{orseau2025exponential} we presented the theory of the first \rootlts{} algorithm, which is based on \emph{slenderness} instead of depth to define the cost function.
It comes with stronger theoretical guarantees, where the upper bound on the search time
matches the lower bound on a large class of `clue-like' environments.
In the current paper we focus on the depth-based version, which has a few advantages: it is easier to understand, easier to analyze, slightly easier to implement, 
and in practice it is also more aggressive when learning the policy.
The main drawback is that the upper bound is loose by a factor of $d(n_T)$ compared to $\slend(n_T)\leq 1+d(n_T)$:
when the path probability is decreasing exponentially with the depth, $\slend(n_T) = O(1) \ll d(n_T)$.

\paragraph{Structure-Induced Rerooting~\citep{tuero2026structureinduced}.}
\citet{tuero2026structureinduced} published the first algorithm that uses \rootlts{} (with slenderness, based on \citealp{orseau2025exponential}, see above) in an experimental setup. The rerooter is defined based on i) a learnt heuristic distance to the goal, or ii) counts based on a clustering algorithm, or iii) a mixture of both, with the purpose of showing strong bootstrap capability even in the absence of any found solution.
Their work is thus complementary to the present work.
Due to the additivity of rerooters (proven and demonstrated in the same paper), a learnt rerooter could also be added to the mixture, providing further signal for fast bootstrapping.

\section{Conclusion}\label{sec:conclusion}

We introduced \rootlts{}, a tree search algorithm that performs time sharing over virtual Levin Tree Search instances rooted at every visited node.
On the theory side, \rootlts{} competes with the best subtask decomposition in hindsight (\cref{thm:rootlts_subtask_bound}), yielding exponential speedups over LTS.
A simple robustness normalization guarantees worst-case performance within a logarithmic factor of LTS even under arbitrary rerooting weights (\cref{cor:robust_bound}),
and \rootlts{} can emulate (in principle) any best-first search ordering within a logarithmic factor (\cref{thm:bfs_emul}).
To make the framework practical in the discovery/bootstrap setting, we derived a convex surrogate loss for jointly learning the policy and the rerooter.

Empirically, using lightweight context models on a single CPU server, \rootlts{} achieves consistent gains over \LTSa{} and prior bootstrap and GPU-trained methods across diverse combinatorial domains.
Notably, it learns to solve Rubik's Cube from only 3\,000 unsolved problems in 1 minute, generalizes to fully scrambled puzzles from shallow training walks ($\leq 10$ moves on Rubik's Cube, $\leq 40$ on STP~$5\tm5$), solves 100\% of partially observable POLO-19 instances via soft pruning, and---to our knowledge---is the first algorithm to bootstrap from scratch on Rubik's Revenge ($4\tm4\tm4$).           
Because \rootlts{} is model-agnostic, promising directions for future work include richer convex context models (\eg via parameter sharing or automated/LLM-assisted context design), neural policies and rerooters, cost-to-go heuristics, or classical landmark heuristics~\citep{hoffmann2004orderedlandmarks}.

\paragraph{Limitations.}
First, our theoretical bounds (\cref{thm:rootlts_subtask_bound,thm:bfs_emul}) are exploitation and expressivity guarantees for \emph{given} policies and rerooters, and do not guarantee that learning will find the optimal rerooter.
In particular, our convex loss (\cref{eq:log_loss}) is derived from an all-ancestors subtask decomposition rather than the non-convex minimum over decompositions in \cref{thm:rootlts_subtask_bound}. Learning the optimal rerooter even from fixed solution trajectories remains an open problem.

Second, on the algorithmic side, \rootlts{} prioritizes fast bootstrapping and low search effort over minimal solution length, though solutions can be substantially shortened \emph{at test time} without retraining by adjusting $\betadepth$ and $\slack_{\text{test}}$ (\cref{apdx:slack_betadepth_test}).
During training, the visit slack $\slack$ adds a constant-factor overhead on solved instances.
This overhead is minor compared to the time taken by unsolved instances, and often pays for itself by finding shorter trajectories that enable faster subsequent bootstrapping (\cref{apdx:slack}).

Third, the performance of both the policy and the rerooter depends on the features exposed by the chosen context model; while simple operators such as relative tilings and `all-pairs' contexts are already general enough to work well across multiple domains (\cref{apdx:context_models}), automating or further extending context-model expressivity remains an important direction.

Finally, our formulation assumes a deterministic forward simulator, which covers a wide range of combinatorial and reasoning tasks.
Extending \rootlts{} to stochastic transitions---for example by fixing random seeds during search and training across seeds for robustness---is left for future work.

\subsection*{Acknowledgements}
We would like to thank the following people for their valuable help on this project:
Jake Tuero, %
Mark Rowland, %
Matthew Flatt, %
Sam Tobin-Hochstadt, %
Tor Lattimore, %
Alan Malek, %
Alex Ayoub, %
Andr\'as Gy\"orgy,
Csaba Szepesv\'ari,
Eser Ayg\"un, %
Ankit Anand, %
Gagan Jain, %
Alex Hofer, %
Abbas Mehrabian, %
Ivo Danihelka. %

\bibliographystyle{plainnat}
\bibliography{biblio}

\appendix
\crefalias{section}{appendix}
\crefalias{subsection}{appendix}
\crefalias{subsubsection}{appendix}

\section*{Use of AI}

AI was used to fix bugs in the codebase, orchestrate experiments, and help with the prose.
All ideas, theoretical results and proofs, and $>90\%$ of the original implementation of the codebase are by human authors.

\section{\texorpdfstring{\rootlts}{RootLTS} Theory}\label{apdx:rootlts}

\begin{remark}
    The current paper is a fully revised version of the theory-only preprint \citep{orseau2025exponential}.
    The latter defines a version of \rootlts{} that uses the quantity $\sop$ instead of $\dop$, which yields
    tighter theoretical guarantees but at the expense of simplicity.
    A lower bound is also provided for the class of `clue' environments, and it is shown that the upper bound of \rootlts{} with $\sop$
    matches this lower bound within a constant factor --- by contrast, \rootlts{} with $\dop$ matches it within a factor of $d(n_T)$.
    More details on robustness are also provided.
    In preliminary comparisons, we have also observed that the $\sop$ variant is more conservative, often leading to $1.5\tm$ slower bootstrapping
    (and also to $1.5\tm$ shorter solutions).
\end{remark}

To prove \cref{thm:rootlts_subtask_bound}, we need a couple of intermediate results.
First, we restate the LTS upper bound for our generalization of $\dop$ rooted elsewhere in the tree.
Then we provide a simple bound for \rootlts{} that does not use subtask decomposition,
before proving the main theorem.

For all $n_k \prec n$, recall that
$n_k$ corresponds to the node visited at step $k$ of the best-first search enumeration (for an underlying cost function), and
that $n$ is a descendant of $n_k$.
Also,
\begin{align}
\dopa{n}{n_k} &= \frac{d(n)-d(n_k)}{\pol(n|n_k)}\,, \notag\\%
\crltsa{n}{n_k} &= \frac1{w_k}\dopa{n}{n_k}\,, \label{eq:crlts_root}\\
\crlts(n) &= \min_{n_1\preceq n_k\prec n} \crltsa{n}{n_k}\,.\label{eq:crlts}
\end{align}
Moreover, for a rooted cost function $c$ (either $\dop$ or $\crlts$), if $n_k\not\prec n$ then $c\costargs{n}{n_k} = \infty$.
\begin{remark}
In particular, $c(n_k \prec n_k)=\infty$.
This means that $\crlts(n_1)=\infty$, but this is not a problem:
i) in \cref{alg:bfs_slack}, $n_1$ is initially the only node in the queue, so its cost is irrelevant,
ii) in the analysis below, we treat $n_1$ as a separate case.
\end{remark}

\subsection{LTS Rooted Bound}\label{apdx:lts_rooted_bound}

First, for completeness we restate the main property of $\dop$ \citep[Theorem 3]{orseau2018single}, adapted to an arbitrary root.
\begin{theorem}[$\dop$ upper bound, from Theorem 3, \citet{orseau2018single}]\label{thm:dop}
Let $n_k$ be a node.
For every cost bound $C \geq 0$,
the set of descendants of $n_k$ with $\dop$ cost rooted in $n_k$ at most $C$, excluding $n_k$, is bounded in size by $C$:
\begin{align}
    |\{n: \dopa{n}{n_k}\leq C\}|\ \leq\ C\,.
\end{align}
\end{theorem}
\begin{proof}
Define $\nodeset_C = \{n: \dopa{n}{n_k}\leq C\}$. Then
\begin{subequations}
\begin{align}
|\nodeset_C|
&\leq \sum_{n\in\text{leaves}(\nodeset_C)} [d(n)-d(n_k)] \\ 
&\leq \sum_{n\in\text{leaves}(\nodeset_C)} \pol(n|n_k) C \\
&\leq C
\end{align}
\end{subequations}
\begin{eqitems}
\item because every leaf of $\nodeset_C$ has at most $d(n)-d(n_k)$ ancestors (including $n$) up to $n_k$,
\item because $\dopa{n}{n_k} \leq C$ so by definition of $\dop$ we have $d(n)-d(n_k) \leq \pol(n|n_k)C$,
\item because the probability mass $\pol(n_k)$ is partitioned among all its descendants,
and thus $\sum_{n\in\text{leaves}(\nodeset_C)}\pol(n|n_k) \leq 1$.
\qedhere
\end{eqitems}
\end{proof}

From \cref{thm:dop}, taking $n_k=n_1$ (global root) and $C=\dopa{n^*}{n_1}$ for a solution node $n^*$ retrieves the original bound:
when visiting $n^*$, no node of cost more than $\dopa{n^*}{n_1}$ has been visited, therefore
the number of nodes visited by LTS upon visiting $n^*$ is bounded by
\begin{align*}
    |\{n_1\}\cup \{n: \dopa{n}{n_1}\leq \dopa{n^*}{ n_1}\}|\  \leq\  1+\dopa{n^*}{ n_1}\,.
\end{align*}

\subsection{\texorpdfstring{\rootlts}{RootLTS} Simple Bound}

\begin{lemma}[\rootlts{} cost bound]\label{lem:rootlts_cost_bound}
For every finite cost bound $C\geq 0$, at step $T$ of the \rootlts{} search, the number of visited nodes of cost at most 
$C$ (which excludes the root $n_1$) is bounded by
\begin{align}
    |\{n_t: t\leq T,\ \crlts(n_t) \leq C\}|\ \leq\ w_{<T} C\,.
\end{align}
\end{lemma}
\begin{proof}
We have
\begin{subequations}
\begin{align}
    |\{n_t: t\leq T,\ \crlts(n_t) \leq C\}|
    &=|\{n_t: 1 < t\leq T,\ \min_{n_1\preceq n_k\prec n_t} \crltsa{n_t}{n_k} \leq C\}|\\
    &=\left|\bigcup_{n_k: k<T} \{n_t: t\leq T,\ n_1 \preceq n_k \prec n_t,\ \crltsa{n_t}{n_k} \leq C\}\right|\notag\\
    &=\left|\bigcup_{k<T} \{n_t: t\leq T,\ \crltsa{n_t}{n_k} \leq C\}\right|\notag\\
    &\leq \sum_{k<T} |\{n_t: t\leq T,\ \crltsa{n_t}{n_k} \leq C\}|\\
    &= \sum_{k<T} |\{n_t: t\leq T,\ \frac1{w_k}\dopa{n_t}{n_k} \leq C\}|\\
    &= \sum_{k<T} |\{n_t: t\leq T,\ \dopa{n_t}{n_k} \leq w_kC\}|\notag\\
    &\leq \sum_{k<T} |\{n:  \dopa{n}{n_k} \leq w_kC\}|\\
    &\leq \sum_{n_k: k<T}w_kC \ =\ w_{<T}C\,,
\end{align}
\end{subequations}
with
\begin{eqitems*}
    \item by \cref{eq:crlts},
    \item using a union bound,
    \item by \cref{eq:crlts_root},
    \item by relaxing the condition on $t$,
    \item by \cref{thm:dop}.
    \qedhere
\end{eqitems*}
\end{proof}

\begin{theorem}[\rootlts{} visit bound]\label{thm:rootlts_simple_bound}
The number $T$ of nodes visited by \rootlts{} upon visiting the node $n_T$ is such that
\begin{align*}
    T &\leq \ 1+w_{<T}\max_{n_1\prec n\preceq n_T}\ \crlts(n)\,.
\end{align*}
Equivalently,
\begin{align*}
    T &\leq \ 1+\max_{n_1\prec n\preceq n_T}\ \min_{n_k\prec n}\ \frac{w_{<T}}{w_k}\ \dopa{n}{n_k}\,.
\end{align*}
\end{theorem}
~\\
\begin{proof}
\newcommand{\nmax}{n_{\max}}
By the definition of best-first search (see \cref{sec:notation}), the root $n_1$ is visited at step 1 independently of its cost,
since it is the only node in the queue.
Now let us consider what happens \emph{after} $n_1$ has been visited.
By contrast to $\dop$, the cost $\crlts$ is not monotone increasing from parent to child,
so we cannot take directly $C=\crlts(n_T)$ in \cref{lem:rootlts_cost_bound}.
Instead, let $C =\max_{n_1 \prec n\preceq n_T} \crlts(n)$ be the maximum cost on the path from the root $n_1$ to $n_T$,
and let $\nmax$ be the deepest ancestor of $n_T$ with cost $C$.
First, upon visiting $\nmax$, due to the enumeration order of BFS, no node of cost larger than $C$ has been visited.
If $\nmax \prec n_T$, then after visiting $\nmax$ 
the child of $\nmax$ on the path to $n_T$ must be visited before any node of cost larger than $C$.
By induction, $n_T$ is visited before any node of cost larger than $C$ is visited.
Therefore, by \cref{lem:rootlts_cost_bound},
\begin{align*}
    T\ =\ |\{n_1\}| + |\{n_t: 1 < t \leq T, \crlts(n_t)\leq C\}|
    \ \leq\  1+ w_{<T}C\,.
\end{align*}
The result follows by definition of $C$.
\renewcommand{\nmax}{\undefined}
\end{proof}

\subsection{Subtask Decomposition Bound}\label{apdx:rootlts:subtask_bound}

\begin{restate}{\ref{thm:rootlts_subtask_bound}}[p. \pageref{thm:rootlts_subtask_bound}, \rootlts{} subtask bound]
The number $T$ of nodes visited by \rootlts{} upon visiting the node $n_T$ is such that,
for all subtask decompositions $n_1=n_{T_1}\prec n_{T_2}\prec\dots \prec n_{T_m} = n_T$  of $n_T$,
\begin{align*}
    T &\leq \ 1+ w_{<T}\max_{i< m } \crltsa{n_{T_{i+1}}}{ n_{T_i}}\,.
\end{align*}
Equivalently,
\begin{align*}
    T &\leq \ 1+ \max_{i< m } \frac{w_{<T}}{w_{T_i}}\dopa{n_{T_{i+1}}}{ n_{T_i}}\,.    
\end{align*}
\end{restate}
\vspace{1em}
\begin{proof}
\newcommand{\nmax}{n_{\max}}
Let $\nmax \in \argmax_{n_1 \prec n\preceq n_T} \crlts(n)$.
Consider an arbitrary subtask decomposition $n_1= n_{T_1}\prec n_{T_2}\prec\dots \prec n_{T_m} = n_T$ of $n_T$.
Let $j$ be such that $1 \leq j < m$ and $n_{T_j}\prec \nmax \preceq n_{T_{j+1}}$.
Then 
\begin{align*}
\max_{n_1 \prec n\preceq n_T}\crlts(n) 
  \ \overset{(a)}{\leq}\  \crltsa{\nmax}{ n_{T_j}}
  \ \overset{(b)}{\leq}\  \crltsa{n_{T_{j+1}}}{ n_{T_j}}
  \ \leq\  \max_{i< m} \crltsa{n_{T_{i+1}}}{ n_{T_i}}\,,
\end{align*}
with
$(a)$  \cref{eq:crlts},
$(b)$ because $\nmax \preceq n_{T_{j+1}}$ and $\dopa{\cdot }{ n_{T_j}}$ is monotone increasing from parent to child,
and therefore $\crltsa{\cdot}{n_{T_j}}$ is also monotone from parent to child.
The result then follows  from \cref{thm:rootlts_simple_bound}.
\renewcommand{\nmax}{\undefined}
\end{proof}

\subsection{Robust Subtask Decomposition Bound}\label{apdx:rootlts:robust_subtask_bound}

\begin{proof}[Proof of \cref{cor:robust_bound}]
The case $T=1$ is trivial. Now assume that $T \geq 2$.
Using $1-1/x \leq \ln x$, we obtain 
$w_t = 1 - \frac{v_{<t}}{v_{\leq t}} \leq \ln \frac{v_{\leq t}}{v_{<t}}$ for all $t\geq 2$.
Then by telescoping we have
\begin{align*}
    w_{<T} \ =\  w_1 +  \sum_{2 \leq t < T} w_t\ \leq\ w_1 + \sum_{2 \leq t < T} \ln \frac{v_{\leq t}}{v_{<t}} \ =\ 1+\ln \frac{v_{<T}}{v_1}\,.
\end{align*}
Plugging 
$\frac{w_{<T}}{w_{T_i}} \leq (1+\ln(v_{<T} / v_1))\frac{v_{\leq T_i}}{v_{T_i}}$
into \cref{thm:rootlts_subtask_bound} gives the first result.

For the second result,
since $v_t \in [0,1]\,\forall t$, we can bound the cumulative weight by $v_{<T} \leq T$.
And since  $v_1 \geq T^{-O(1)}$ (which includes $v_1 = \Omega(1/T)$)
then $\ln (v_{<T} / v_1) = O(\ln T)$.

Finally, the bound is of the form $T \leq b+a\ln T$.
Using $\ln T = \ln (T/a) + \ln a$ and $\ln x \leq x/e$ we obtain 
\begin{align*}
    T &\leq b+ T/e + a \ln a\,, &\text{that is, } &&
    T &\leq \frac{e}{e-1}(b+ a\ln a) 
\end{align*}
(The $e/(e-1)< 1.6$ constant factor can be tightened to an asymptotic factor of 1.)
That is, $T = \tilde O(b+a)$ as required.
\end{proof}

\subsection{Application of the Theory: Noisy Digicodes}\label{apdx:noise}

Let us make the digicode example of  \cref{ex:digicodes_simple} more interesting, by assuming that beeps may be faulty, either by not being triggered when they should (false negative), or by being triggered when they should not (false positive).
Using \cref{thm:rootlts_subtask_bound}, we show that the speedups are still exponential compared to LTS, even in the presence of a large amount of false positives, or even when only one beep is heard instead of $N$ on the solution path.

We still assume that $w_1=1$, and $w_t=1$ if a beep is heard at step $t$, and $w_t=0$ otherwise.

The solution node $n_T$ is still visited at step $T$.

\paragraph{False Positives.}
Assume that, for each of the $N$ digicodes, a number $X\geq 2$ of codes make a beep sound (but only exactly one of these is the correct code).
If we apply \cref{thm:rootlts_subtask_bound} naively, we might loosely bound $w_{<T}$ with the total number of nodes where a beep is heard.
But this would give $w_{<T} = \Omega(10^{3N})$ because for each of the $10^{3(N-1)}$ first digicode sequences, there are $X$ codes of the last digicode
that make a beep---and thus would not lead to an exponential speedup.
However, we can filter almost all such nodes by using the maximum cost visited during the search (see \cref{eq:cost_rootlts}).
Indeed, we can calculate that $\max_{n\preceq n_T}\crlts(n) = 3000$, and thus any node with cost larger than this is \emph{not} visited during the search (by the property of best-first search ordering of the nodes).
This applies in particular to any node $n$ which has any end-of-digicode ancestor without a beep, since $n$ necessarily has cost strictly larger than $3000$.
Therefore, we can restrict the number of heard beeps to all sequences containing a beep at the end of each digicode in the sequence.
This gives a total of at most $X+X^2+X^3+\dots+X^N \leq X^{N+1}/(X-1)$ beeps heard during the whole search.
Therefore, $w_{<T} \leq 1+X^{N+1}/(X-1)$, and \cref{thm:rootlts_subtask_bound} gives the bound
$T-1 \leq (1+X^{N+1}/(X-1))\cdot 3000$.
Compared to the LTS bound of $3N\cdot10^{3N}$, this gives a speedup of 
\begin{align*}
    \text{speedup}_{\text{false positives}} = \frac{3N\cdot 10^{3N}}{(1+X^{N+1}/(X-1))\cdot 3000}
    = \Omega\left(\frac{N}{X}\left(\frac{1000}{X}\right)^{N-1}\right)
\end{align*}
which is still exponential in $N$ as long as $X < 1000$.
For example, even if half of the codes are false positives for each digicode ($X=500$),
the speedup is still of the order of $2^N$.

\paragraph{False Negatives.}
Now assume instead that some beeps do not sound when they should (false negatives).
We show that we can still expect an exponential speedup compared to the LTS bound, even in the extreme case where only \emph{one} beep out of $N$ is heard.
If the one true beep on the solution trajectory is heard at the end of digicode $i$ (in $\{1,\dots, N\}$) at node $n_{\tau}$,
then for \cref{thm:rootlts_subtask_bound} we choose the subtask decomposition $\{n_1, n_\tau, n_T\}$
which gives
\begin{align*}
    T-1 \leq w_{<T}\max\left\{\, \dop(n_1\prec n_\tau),\ \dop(n_\tau\prec n_T)\,\right\} = 2\max\{3i10^{3i}, 3(N-i)10^{3(N-i)}\}
\end{align*}
and $w_{<T} \leq 2$ since only $w_\tau=1$ and $w_1=1$. 
We can further upper bound the linear term and re-express the exponent:
\begin{align*}
    T-1 \leq 6N\cdot10^{3(N/2+|N/2-i|)}
\end{align*}
This gives a speedup compared to the LTS bound of
\begin{align*}
    \text{speedup}_{N-1\text{ false negatives}} \geq \frac{3N\cdot{10^{3N}}}{6N\cdot10^{3(N/2+|N/2-i|)}}
    = \frac12 10^{3(N/2 - |N/2-i|)}
\end{align*}
Hence, for all $i\in[\alpha N, N - \alpha N]$ for any $\alpha \in (0, 1/2]$, the speedup is $\Omega(1000^{\alpha N})$.

Moreover, assuming the positive event $i$ is uniformly distributed among the digicodes, this gives an expected speedup of 
\begin{align*}
    \expect[\text{speedup}_{N-1\text{ false negatives}}] 
    &\geq \frac1N \sum_{i=1}^N \frac12 10^{3(N/2 - |N/2-i|)}  \\
    &\geq \frac1{2N}10^{3(N/2 - |N/2 - \floor{N/2}|)} \\
    &\geq \frac1{2N} 10^{3(N/2 - 1/2)} \,.
\end{align*}
Hence the speedup is still exponential in $N$ even under a heavy rate of false negatives.

\subsection{Expressivity: Simulating Arbitrary Best-First Search with \texorpdfstring{\rootlts}{RootLTS}}\label{apdx:bfs_expressivity}

\begin{restate}{\ref{thm:bfs_emul}}[p. \pageref{thm:bfs_emul}, BFS Emulation]
\thmbfsemul
\end{restate}

\begin{proof}
For any node $n$ with children $\mathcal{C}(n)$, define the normalizer:
\begin{align*}
    Z(n) = \sum_{n' \in \mathcal{C}(n)} \frac{1}{t_{\text{BFS}}(n')}\,.
\end{align*}
We define the transition policy $\pi(\cdot \mid n)$ and the rerooting weight $w(n)$ at node $n$ as:
\begin{align*}
    \pi(n' \mid n) = \frac{1}{t_{\text{BFS}}(n') Z(n)} \quad \text{for } n' \in \mathcal{C}(n), \qquad \text{and} \qquad w(n) = Z(n)\,.
\end{align*}
By construction, $\sum_{n' \in \mathcal{C}(n)} \pi(n' \mid n) = 1$, so $\pi$ is a proper probability distribution over actions.
If $n$ has no children or $Z(n)=0$ (using $1/\infty=0$), we set $w(n) = 0$ and the policy is arbitrary.

Evaluating the rooted cost of child $n'$ with respect to its immediate parent $n = \text{par}(n')$ under \cref{eq:cost_rootlts}, we have $d(n') - d(n) = 1$ and:
\begin{align*}
    \crlts(n \prec n') = \frac{1}{w(n)} \frac{d(n') - d(n)}{\pi(n' \mid n)} = \frac{1}{Z(n)} \cdot \frac{1}{\frac{1}{t_{\text{BFS}}(n') Z(n)}} = t_{\text{BFS}}(n')\,.
\end{align*}
It follows that 
\begin{align*}
    \crlts(n') = \min_{n_k \prec n'} \crlts(n_k \prec n') \leq \crlts(\text{par}(n') \prec n') = t_{\text{BFS}}(n')\,.
\end{align*}
Now consider the cumulative weight $w_{<T}$ after $T$ node visits of $\rootlts$:
\begin{align*}
    w_{<T} = \sum_{t < T} w(n_t) = \sum_{t < T} \sum_{n' \in \mathcal{C}(n_t)} \frac{1}{t_{\text{BFS}}(n')}    \,.
\end{align*}
Expanding at most $T$ nodes generates at most $bT$ distinct children, each assigned a unique integer rank $t_{\text{BFS}}(n') \geq 1$. Therefore:
\begin{align*}
    w_{<T} \leq \sum_{k=1}^{bT} \frac{1}{k} \leq 1 + \ln(bT)\,.
\end{align*}
Applying \cref{thm:rootlts_subtask_bound} (and including all ancestors of $n_T$ in the subtask decomposition), the number $T$ of visited nodes upon visiting $n_T$ is bounded by:
\begin{align*}
    T &\leq 1+ w_{<T}\max_{n_1\prec n\preceq n_T} \frac{1}{w(\parent(n))}\dopa{n}{\parent(n)}\\
    &= 1+ w_{<T}\max_{n_1\prec n\preceq n_T} t_{\text{BFS}}(n)\\
    &\leq 1 + \left(1 + \ln(bT)\right) t_{\text{BFS}}(n_T)\,,
\end{align*}
where the last inequality is because $t_{\text{BFS}}(n) < t_{\text{BFS}}(n_T)$ for every ancestor $n$ of $n_T$, and substituting $w_{<T}$.
Solving $T \leq 1 + (1 + \ln(bT)) t_{\text{BFS}}(n_T)$ yields $T = \tilde{O}(t_{\text{BFS}}(n_T))$, completing the proof.
\end{proof}

\section{Calculating \texorpdfstring{$\crlts$}{the RootLTS Cost Function} Efficiently}\label{apdx:rootlts:efficient}

In this section we show how to efficiently calculate the \rootlts{} cost function $\crlts$,
reducing the naive $O(d(n))$ steps at node $n$ of \cref{alg:rootlts} to $O(1)$ in most cases~--- and remaining $O(d(n))$ in the worst case.
At each node $n$, we maintain the set of ancestors whose rooted cost functions may be necessary to calculate the costs of the descendants of $n$,
and we discard the other ancestors.
In our experiments, the average number of ancestors that need to be maintained per node is rarely more than 4, even for STP $7\tm 7$
where the solution length can exceed 1000.

\begin{lemma}\label{lem:crlts_insert_discard}
    Let $n_k\prec n_t$.
    If $\pol(n_k)/w_k  \geq \pol(n_t)/w_t$ 
    then $\crltsa{n}{n_k} \geq \crltsa{n}{n_t}$ for every descendant $n$ of $n_t$ (excluded).
\end{lemma}
\begin{proof}
From \cref{eq:crlts_root}, for every $n_k \prec n_t\prec n$,
\begin{align*}
    \crltsa{n}{n_k} &~=~ \frac{d(n) - d(n_k)}{w_k\pol(n|n_k)} ~=~ \frac{d(n) - d(n_k)}{w_k}\frac{\pol(n_k)}{\pol(n)} \\
    &~\geq~ \frac{d(n) - d(n_t)}{w_k}\frac{\pol(n_k)}{\pol(n)}
    ~\geq~ \frac{d(n) - d(n_t)}{w_t}\frac{\pol(n_t)}{\pol(n)}
    ~=~ \crltsa{n}{n_t}\,,
\end{align*}
where the first inequality follows from $n_k \prec n_t$ and so $d(n_k) < d(n_t)$,
and the second inequality is by assumption on $\pol/w$.
\end{proof}
This means that,
upon visiting the node $n_t$, any subroot $n_k$ with larger $\pol/w$ ratio than for $n_t$
can be discarded when calculating the costs of every descendant $n$ of $n_t$.
This observation gives us our first cost-filtering algorithm, see \code{cost_insert_subroot} in \cref{alg:cost_fast}.

\begin{remark}[$O(1)$ complexity for binary rerooting weights]
    If rerooting weights can only take the values 0 and 1 (and $w_1 = 1$),
    then only a single cost function subroot needs to be maintained per node:
    Indeed, at step $t$, if $w_t=0$ then $\crltsa{\cdot}{n_t} = \infty$ (taking the limit to $0^+$),
    and if $w_t = 1$ then $\crltsa{n}{n_t} < \crltsa{n}{n_k}$ for every ancestor $n_k$ of $n_t$.
\end{remark}

We can deduce an even more general filtering function that we apply when calculating the cost of the node.
It uses the following result.

\begin{lemma}\label{lem:crlts_calc_discard}
    Let $n_a, n_b$ be two ancestors of a node $n$. 
    If $\pol(n_a)/w_a  \geq \pol(n_b)/w_b$ and 
    $\crltsa{n}{n_a} \geq \crltsa{n}{n_b}$,
    then also $\crltsa{n'}{n_a} \geq \crltsa{n'}{n_b}$ for every descendant $n'$ of $n$.
\end{lemma}
In other words, under these conditions, discarding $n_a$ from the set of ancestors when calculating the costs of $\crlts(n')$ does not change the cost.
\begin{proof}
\newcommand{\ccmp}{f} %
Define, for every node $n$ and for any two (unordered) ancestors $n_a$ and $n_b$ of $n$,
\begin{align*}
    \ccmp(n_a, n_b, n) = \pol(n)\left[\crltsa{n}{n_a} - \crltsa{n}{n_b}\right]\,.
\end{align*}
Then 
\begin{align*}
    f(n_a, n_b, n)\ \geq\ 0 \quad\quad\text{is equivalent to}\quad\quad \crltsa{n}{n_a}\ \geq\ \crltsa{n}{n_b}\,.
\end{align*}
Following the definition of $\crlts$, we have 
\begin{align*}
    \ccmp(n_a, n_b, n) &= \pol(n)\left[\frac{d(n)-d(n_a)}{w_a}\frac{\pol(n_a)}{\pol(n)} - \frac{d(n)-d(n_b)}{w_b}\frac{\pol(n_b)}{\pol(n)}\right] \\
    &= d(n)\left[\frac{\pol(n_a)}{w_a} - \frac{\pol(n_b)}{w_b}\right] - \left[\frac{d(n_a)\pol(n_a)}{w_a} - \frac{d(n_b)\pol(n_b)}{w_b}\right]
\end{align*}
Since $d(n') \geq d(n)$ for every descendant $n'$ of $n$,
if $\ccmp(n_a, n_b, n) \geq 0$ and $\pol(n_a)/w_a- \pol(n_b)/w_b \geq 0$,
then necessarily $\ccmp(n_a,n_b,n')$ is also nonnegative and thus $\crltsa{n'}{n_a}\geq \crltsa{n'}{n_b}$.
\end{proof}

From \cref{lem:crlts_calc_discard} we can deduce an efficient filtering algorithm.
If $S$ is the list of filtered ancestors of $n$ sorted by \emph{decreasing} $\pol/w$,
we can calculate the cost of $n$ while discarding ancestors
that are dominated according to \cref{lem:crlts_calc_discard}.
See \cref{alg:cost_fast}.

\begin{algorithm}[tb]
\caption{Efficient calculation of the cost function $\crlts$ by maintaining and filtering a list of ancestors at each node.
See \cref{lem:crlts_insert_discard} and \cref{lem:crlts_calc_discard}.}
\label{alg:cost_fast}
\begin{lstlisting}
# S: List of a subset of the ancestors of $\lcc{n_t}$, ordered by decreasing $\lcc{\pol/w}$.
# To be called upon visiting the node $\lcc{n_t}$.
# Returns the new (still sorted) list of ancestor subroots, 
# discarding all ancestors with larger $\lcc{\pol/w}$ than for $\lcc{n_t}$.
# The result of this function will then be passed to $\lcc{\crlts}$_fast below
def cost_insert_subroot($S$, $n_t$):
  if $w_t=0$: return $S$
  return [$n_t$] + [$n_k$ for $n_k$ in $S$ if $\pol(n_k)/ w_k <  \pol(n_t) / w_t$]

# S: List of a subset of the ancestors of $\lcc{n}$, ordered by decreasing $\lcc{\pol/w}$.
# To be called when calculating the cost of the children of the currently visited node 
# ($\lcc{n_t}$ in the function above), before pushing them into the priority queue.
# Returns: the $\lcc{\crlts}$ cost of $\lcc{n}$ and the new list of nodes for the children of $\lcc{n}$.
# This algorithm takes $\lcc{O(|S|)}$ steps (despite the double loop, since any element can 
# only be discarded once).
def $\crlts$_fast($S$, $n$):
  $S'$ = []
  for $n_a$ in $S$:
    # $\lcc{S'}$ is always sorted by increasing cost and by decreasing $\lcc{\pol/w}$.
    # Discard all the last elements whose cost is too large.
    while $S' \neq$ [] and $\crltsa{n}{S'\text{[-1]}} \geq \crltsa{n}{n_a}$: $S'$.pop()
    $S'$.append($n_a$)

  return $\crltsa{n}{S'\text{[0]}}$, $S'$ 
\end{lstlisting}
\end{algorithm}

\paragraph{Numerical Stability.}
The path probabilities $\pol(n)$ often decrease exponentially fast with the depth of $n$, quickly dropping below fixed numerical precision.
To avoid these issues, they should be maintained in log-space.
We strongly advise doing the same for the rerooting weights and the costs.
Specifically, for a node $n$ and ancestor $n_k$, the log-cost can be computed stably as:
\begin{align*}
    \ln \crltsa{n}{n_k} = \ln(d(n) - d(n_k)) - \ln w_k + \ln \pol(n_k) - \ln \pol(n)\,.
\end{align*}
To calculate the path log-probability of a child $n'$ of $n$,
we can then use $\ln \pol(n') = \ln\pol(n) + \ln\pol(n'|n)$~--- note that these are negative values.
The product mixing (a softmax) of \cref{eq:prodmix} and \cref{eq:rerooter} should also use standard offsetting by the maximum value,
or use a readily available implementation.
Similarly, the addition of $\epsmix$ in the policy~\cref{eq:policy} should be performed using a stable log-sum-exp operation (\eg \code{logaddexp} in NumPy or \code{lg+} in Racket)~--- but recall that we take $\epsmix=0$ during optimization.

\paragraph{Slight Improvement with Slack.}
In \cref{alg:bfs_slack}, once a first solution is found at depth $d_1$, 
all nodes of depth at least $d_1$ can be safely pruned for efficiency.
Once a second solution is found at depth $d_2$, we can also prune all nodes of depth at least $d_2$ and so on.
Moreover, the \code{solutions} set can be advantageously replaced with just the current minimum-depth solution.

\section{Gradients for Context Models}\label{apdx:CM_gradients}

We provide the gradients of the per-problem loss \cref{eq:log_loss} and batch loss \cref{eq:batch_loss}.
Let $n_T$ be a solution node visited at step $T$ and returned by \rootlts$(\pol, w)$ (using the `behaviour' policy $\pol$ and rerooter $w$) after $E(n_T)$ expansions (including slack).

\paragraph{Policy.}
Recall \cref{eq:prodmix}.
Let $a_t$ be the action taken at node $n_t \prec n_T$ leading to its child $n_{t'}$ on the solution path toward $n_T$,
so $\pol'_t = \pol(n_{t'}|n_t) = \prodmix(n_t, a_t;\beta)$ (with $\epsmix = 0$ during optimization).
Then for all contexts $c\in \ctxset(n_t)$ and all actions $a$:
\begin{align}
    \frac{\partial (-\ln \pol'_t)}{\partial\beta^\pol_{c, a}} = \prodmix(n_t, a;\beta) - \indicator{a = a_t}\,,
\end{align}
and the partial derivative with respect to $\beta^\pol_{c', a}$ for any $c' \notin \ctxset(n_t)$ is $0$.

\paragraph{Rerooter.}
At the root ($t = 1$), $u_1 = v_1 = 1$ are constants independent of the parameters.
For all $t > 1$, from \cref{eq:rerooter}:
\begin{align*}
    \frac{\partial \ln u_t}{\partial \beta^w_c} &= \indicator{c \in \ctxset(n_t)}\,, &
    \frac{\partial \ln u_t}{\partial \betadepth} &= -\ln d(n_t)\,, &
    \frac{\partial \ln v_t}{\partial \ln u_t} &= 1-v_t\,.
\end{align*}
Define the two per-problem normalizers (computed during the first search pass):
\begin{align*}
    U &= u_{<T} = \sum_{t < T} u_t\,, &
    Y &= \sum_{n_j \prec n_T} [v_j \pol'_j]^{-1/\ln A}\,, &
    y_t &= \frac{[v_t \pol'_t]^{-1/\ln A}}{Y}\,,
\end{align*}
where the behaviour policy (with $\epsmix > 0$) is used inside $Y$ and $y_t$ to avoid division by zero.
The gradients of $\ln \loss(n_T)$ are then:
\begin{align}\label{eq:gradients_apdx}
    \frac{\partial \ln \loss(n_T) }{\partial \beta^w_c} &= 
    \sum_{1 < t < T} \frac{u_t}{U}\, \indicator{c \in\ctxset(n_t)} - \sum_{n_1 \prec n_t \prec n_T} y_t (1-v_t)\,\indicator{c\in\ctxset(n_t)}\,, \\[0.6em]
    \frac{\partial \ln \loss(n_T) }{\partial \betadepth} &=
    -\sum_{1 < t < T} \frac{u_t}{U} \ln d(n_t) + \sum_{n_1 \prec n_t \prec n_T} y_t (1-v_t)\ln d(n_t)\,, \\[0.6em]
    \frac{\partial \ln \loss(n_T) }{\partial \beta^\pol_{c,a}} &= 
    \sum_{n_1 \preceq n_t \prec n_T} y_t \bigl(\prodmix(n_t, a;\beta) - \indicator{a = a_t}\bigr)\,\indicator{c\in\ctxset(n_t)}\,.
\end{align}
For a batch $S$ of solved problems (\cref{eq:batch_loss}), each problem $n_T \in S$ contributes its gradient weighted by
$E(n_T) / \bar E$, where $\bar E = \frac{1}{|S|}\sum_{n'\in S} E(n')$.
See \cref{alg:collect_gradients}.

\begin{algorithm}
\caption{Gradient collection callback at step $t$ of \code{rootLTS} (see \cref{apdx:CM_gradients}, called from \cref{alg:bootstrap}).
Gradients are collected only for \emph{known} (previously collected) contexts;
information to calculate $U$ and $Y$ is assumed collected during the first pass.}
\label{alg:collect_gradients}
\begin{lstlisting}
# $\lcc{n_t}$: current node during the search, visited at step $\lcc{t}$
# $\lcc{n_T}$: solution node, visited at step $\lcc{T}$
# $\lcc{\beta}$: parameter matrix (plus scalar $\lcc{\betadepth}$)
# $\lcc{G}$: gradient accumulator (same structure as $\lcc{\beta}$)
# $\lcc{\tau = E(n_T) / \bar E}$: Per-problem gradient weight
def collect_gradients($n_t, n_T, \beta, G, \tau$):
  if $t < T$:
    # LSE normalizers (should be calculated during the first pass):
    $U = \sum_{j<T} u_j$
    $Y = \sum_{n_j \prec n_T} [v_j \pol'_j]^{-1/\ln A}$
   
    Calculate $u_t, v_t$ as in (*\cref{eq:rerooter}*)  # ($\lcc{u_1 = v_1 = 1}$ at root $\lcc{t=1}$)
    if $n_t \prec n_T$:  # on solution path
      let $a_t$ be the action at $n_t$ on the path to $n_T$
      $\pol'_t = \prodmix(n_t, a_t;\beta)(1-\epsmix) + \epsmix/|\children(n_t)|$  # behaviour policy, (*\lcc{\cref{eq:prodmix,eq:policy}}*)
      $y_t = [v_t \pol'_t]^{-1/\ln A} / Y$
    # Scalar depth parameter $\lcc{\betadepth}$ gradient (for $\lcc{t > 1}$)
    if $t > 1$:
      $G^{\betadepth}$ += $-\tau \tm (u_t / U) \ln d(n_t)$
      if $n_t \prec n_T$:  # on solution path
        $G^{\betadepth}$ += $\tau \tm y_t (1 - v_t) \ln d(n_t)$
    for $c \in \ctxset(n_t)$:  # active contexts at $\lcc{n_t}$
      if $\beta$ has an entry for context $c$:
        # Policy gradient (solution path only)
        if $n_t \prec n_T$:
          for $a$ = 1 to $|\children(n_t)|$:
            $G^\pol_{c, a}$ += $\tau \tm y_t \tm (\prodmix(n_t, a;\beta) - \indicator{a = a_t})$
        # Rerooter gradient (for $\lcc{t > 1}$; see (*\lcc{\cref{eq:gradients_apdx}}*))
        if $t > 1$:
          $G^w_c$ += $\tau \tm u_t / U$  # negative example (whole tree)
          if $n_t \prec n_T$:
            $G^w_c$ += $-\tau \tm y_t (1 - v_t)$  # positive example (solution path)
\end{lstlisting}
\end{algorithm}

\section{Bootstrap Search-and-Learn Loop}\label{apdx:bootstrap}

We use a simple bootstrap loop with a fixed budget and a fixed number of bootstrap iterations.
See \cref{alg:bootstrap}.
Processing a batch of problems is done in 3 stages:
\begin{itemize}
\item attempt to solve all problems in the batch and collect solutions,
\item extend the context model parameter matrix $\beta$ with new contexts collected on the solution paths,
\item collect the gradients and perform an optimization pass.
\end{itemize}

\begin{algorithm}
\caption{Pseudocode for the bootstrap search-and-learn loop for \rootlts{} with slack (see \cref{alg:bfs_slack}).
For simplicity and memory efficiency, the gradient collection is performed as an additional call to \code{rootLTS}~--- alternative implementations are possible, in particular for models with a fixed number of parameters such as neural networks.
Context collection can also be implemented as \emph{replaying} a solution trajectory $n_1\preceq n \prec n_T$
so as to avoid the memory cost of keeping track of all new contexts during the first call to \code{rootLTS}.}
\label{alg:bootstrap}
\begin{lstlisting}
# problem_batch: A list of problems to solve (root nodes)
# $\lcc{\beta}$: parameters for the policy and the rerooter
# budget: The computational budget for solving each problem
# $\lcc{\slack}$: visit slack factor
# is_soln: is a node a solution
def bootstrap_rootLTS($\beta$, is_soln, problems, budget, n_iter, batch_size, $\slack=1$):
  for bootstrap_iter in range(n_iter):
    for problem_batch in make_batches(problems, batch_size):
      process_batch($\beta$, is_soln, problem_batch, budget, $\slack$)


def process_batch($\beta$, is_soln, problem_batch, budget, $\slack$):
  # Solve the batch of problems, collect solutions
  solutions = {}
  $\pol$ = make_$\pol(\beta, \epsmix)$        # See (*\lcc{\cref{eq:policy}}*)
  $v$ = make_$v$($\beta$, bias=ln(budget)) # See (*\lcc{\cref{eq:rerooter}}*) 
  for $n_1$ in problem_batch:  # pick a root node  
    $w = \rob(v)$  # Robust rerooting weights. See (*\lcc{\cref{eq:rob}}*)
    $n_T$ = rootLTS($\pol$, $w$, is_soln, $n_1$, budget, $\slack$)
    if $n_T$:
      solutions[$n_1$] = $n_T$ # Also collect $\lcc{T}$ alongside $\lcc{n_T}$

  if not solutions: return

  # Collect new contexts, extend parameter matrix $\lcc{\beta}$, 
  # and associate new row indices with their corresponding contexts. 
  for $n_1, n_T$ in solutions: (*\label{line:collect_contexts}*)
    for $n$ such that $n_1 \preceq n\prec n_T$:
      for ctx, row_dict in zip($\ctxset(n)$, row_dicts):  # $\lcc{\ctxset(n)}$ is assumed ordered
        if ctx not in row_dict:
          row_dict[ctx] = n_rows($\beta$) # See (*\lcc{\cref{sec:implementation_details}}*) 
          $\beta$.extend_by_one_row()  # init to 0

  # Collect the gradients
  $G$ = [0, ...]  # Reset the gradients
  # Average expansions (collected during first pass)
  $\bar E$ = sum($E(n_T)$ for $n_1, n_T$ in solutions)  / len(solutions)
  # Only for solved problems
  for $n_1, n_T$ in solutions:
    # perform exactly the same search again, but collect the gradients at the same time
    rootLTS($\pol$, $\rob(v)$, is_soln, $n_1$, budget, $\slack$) 
      with callback: collect_gradients($n_t$, $n_T$, $\beta$, $G$, $E(n_T)/ \bar E$)  # See (*\lcc{\cref{alg:collect_gradients}}*)
        on (*\cref{bfs:callback}*) of BFS ((*\cref{alg:bfs_slack}*))

  # Optimization pass with Adam. Note that policy and rerooter may have different learning rates.
  adam_update($\beta$, $G$)
\end{lstlisting}
\end{algorithm}

\paragraph{Sparse Contexts.}
For efficiency, the parameter matrix $\beta$ contains rows only for contexts that have been previously collected on found solution paths
(see 
\cref{line:collect_contexts}
of \cref{alg:bootstrap}).
For the product mixing rule \cref{eq:prodmix}, this is equivalent to setting all parameters of unknown contexts to 0 (\ie the uniform distribution).

\section{Domains}\label{apdx:domains}

\begin{figure}
    \centering
    \begin{subfigure}[b]{0.2\textwidth}
        \centering\includegraphics[width=\textwidth]{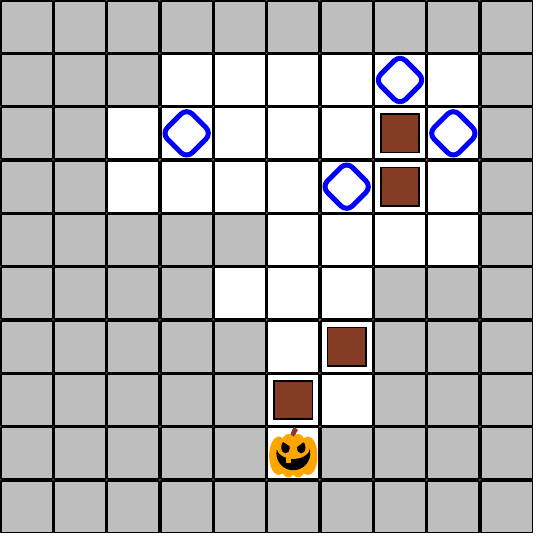}\caption*{Sokoban}
    \end{subfigure}
    \hfill
    \begin{subfigure}[b]{0.2\textwidth}
        \centering\includegraphics[width=\textwidth]{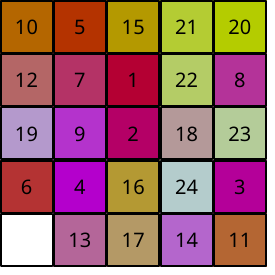}\caption*{STP $5\tm5$}
    \end{subfigure}
    \hfill
    \begin{subfigure}[b]{0.2\textwidth}
        \centering\includegraphics[width=\textwidth]{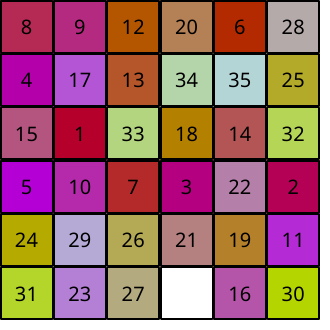}\caption*{STP $6\tm6$}
    \end{subfigure}
    \hfill
    \begin{subfigure}[b]{0.2\textwidth}
        \centering\includegraphics[width=\textwidth]{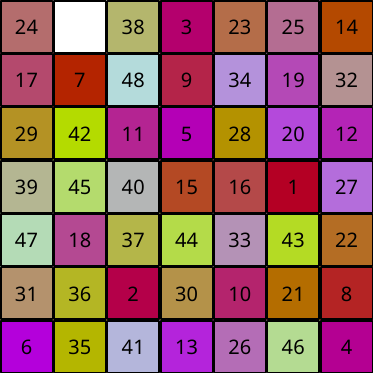}\caption*{STP $7\tm7$}
    \end{subfigure}
    \\[4ex]
    \begin{subfigure}[b]{0.2\textwidth}
        \centering\includegraphics[width=\textwidth]{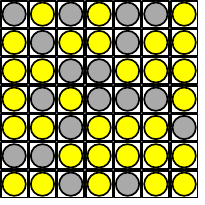}\caption*{Lights Out $7\tm7$}
    \end{subfigure}
    \hfill
    \begin{subfigure}[b]{0.2\textwidth}
        \centering\includegraphics[width=\textwidth]{img/domains/polo19.pdf}\caption*{POLO-19}
    \end{subfigure}
    \hfill
    \begin{subfigure}[b]{0.2\textwidth}
        \centering\includegraphics[width=\textwidth]{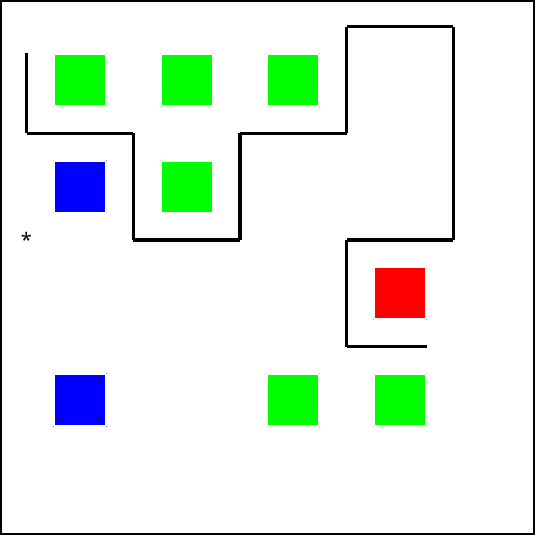}\caption*{Witness}
    \end{subfigure}
    \hfill
    \begin{subfigure}[b]{0.2\textwidth}
        \centering\includegraphics[width=\textwidth]{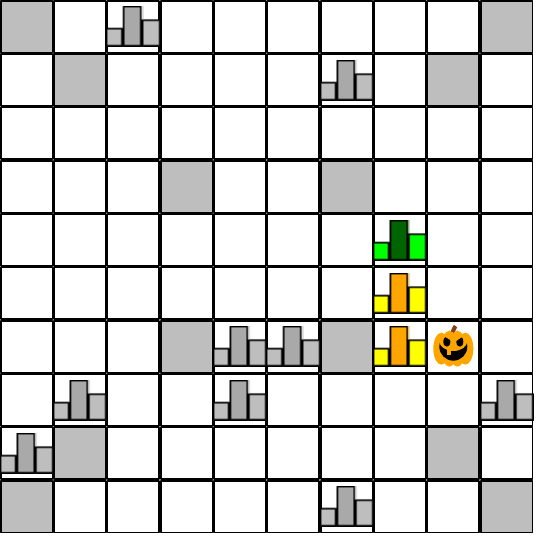}\caption*{(Grid) Traveling Salesman Problem}
    \end{subfigure}
    \\[4ex]
    \hfill
    \begin{subfigure}[b]{0.35\textwidth}
        \centering\includegraphics[width=\textwidth]{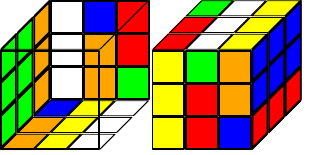}\caption*{Rubik's Cube}
    \end{subfigure}
    \hfill
    \begin{subfigure}[b]{0.35\textwidth}
        \centering\includegraphics[width=\textwidth]{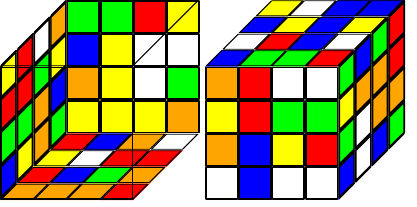}\caption*{Rubik's Revenge}
    \end{subfigure}
    \hfill\hspace{0pt}
    \caption{Examples of each domain.}
    \label{fig:domains}
\end{figure}

In this section we detail the domains of the paper.
An example for each domain is given in \cref{fig:domains}.
For datasets that are generated with a random walk, we use a `pure' random walk over the entire action set, without filtering out self-canceling pairs, and without using any other domain-specific knowledge.
Also note that all actions are always valid in any state, but may result in the same state as the parent.

\subsection{Sokoban (Boxoban)}

Sokoban is a non-reversible domain where the player must push boxes on goal spots. Deadlocks (like pushing a box in a corner) make the game particularly challenging, and it is PSPACE complete in general~\citep{Culberson1999}.
We consider two Boxoban settings ($10\tm10$, 4 boxes)~\citep{boxobanlevels}.
In \emph{Boxoban}, we train on the 50k problem set (the first 50k of the 900k `unfiltered' problems), and test on the standard 1000 `unfiltered' test set.
In \emph{Boxoban Hard}, we train on the 450k `medium' problem set, and test on the 3332 `hard' problems.

Some algorithms of the literature (in particular outside the bootstrap setting) are often trained on more problems,
\eg ExPoSe~\citep{mittal2022expose} was trained on all of unfiltered and medium (1.35M problems).

The action space is the set of all four directional actions.

\subsection{Witness}

The Witness%
\footnote{\url{https://github.com/levilelis/h-levin/tree/master/problems/witness}}
is a color-partitioning problem on a $4\tm4$ grid that is NP-hard in general~\citep{abel2020witness}.
The agent controls the tip of a `growing snake' and must draw a continuous line on the edges of the cells
from a start position to a finish position, making sure that colors are partitioned in different
rooms.
The same color can be in different rooms.
The snake cannot cross over itself.
The Witness dataset was introduced by \citet{orseau2021policy}. 
Despite being  a seemingly simple problem, it appears that WA* struggles on this domain.
In this domain, and by contrast to Sokoban or STP, a solution state cannot be generated directly from an initial state without finding a solution trajectory (\ie without solving the problem), because the solution trajectory is contained in the solution state. 

The action space is the set of all four directional actions.

\subsection{Sliding Tile Puzzle}

The Sliding Tile Puzzle $N\tm N$ is a classic sorting puzzle benchmark for A* and WA* algorithms,
for which finding the shortest solutions within an additive constant is NP-hard in general~\citep{ratner1986puzzle}.

When the rules of the game are known, finding a solution of \emph{any} length is not particularly challenging for humans.
The difficulty for our bootstrap evaluation is that the learners
do not have prior information about the rules (sorting the tiles), nor about the meaning of the tile numbers and their ordering.
The state space is also very large, as it scales as $(N^2)!/2$ for $N\in\{5, 6, 7\}$,
 that is, approximately $10^{25}, 10^{41}$ and $10^{62}$.

For $N=\{5, 6, 7\}$, we generate training sets of \{50k, 100k, 400k\} problems
by shuffling at most $\{1000, 1500, 2000\}$ times.
The test sets contain 1000 truly random problems.
We generate the test sets using random placement of the tiles, with a parity check,
which can make the test sets significantly more difficult than the training sets.

The action space is the set of all four directional actions:
Moving a tile into the blank space is equivalent to swapping the position of this tile with the blank,
which can be seen as `moving' the blank.

\subsection{Lights Out}\label{apdx:lightsout}

Lights Out $N\tm N$ is an $N\tm N$ board of light bulbs that can be either on or off.
An action corresponds to choosing one of the positions on the board, which flips the state of the 5 light bulbs
around this position (center, up, down, left, right).
The goal is to switch off all the light bulbs.
For theoretical results about this domain, see \citet{Anderson:98,Fleischer:13};
other results mentioned here are direct corollaries or have an easy proof.
Solving a Lights Out $N\tm N$ board is equivalent to solving an $N^2\tm N^2$ linear system over the boolean field $\mathbb{Z}_2$.
Alternatively, a random (solvable) board can be solved with a greedy row-by-row elimination strategy, which succeeds with probability $2^{z_{N} - N}$ where $z_N$ is the nullity of the corresponding matrix.
For $N=7$, the nullity is 0 while for $N=19$, the nullity is 16.
That is, row-by-row succeeds with probability $1/128$ for $N=7$ and with probability $1/8$ for $N=19$.

Despite this, the fully observable Lights Out $19\tm 19$ is in some aspects still significantly more challenging to bootstrap on than for $N=7$:
the all-board action space is much larger (361 vs 49), 
the number of possible states is immensely larger ($7\cdot 10^{103}$ vs $6\cdot 10^{14}$),
and minimal solutions are almost 6 times longer on average (141 vs 24.5).
Partial observability of POLO-19 (see \cref{sec:partial_obs}) increases the difficulty.

\paragraph{Lights Out $7\tm7$.}
The action space is each of the 49 positions of the board.
The context model (see \cref{alg:lights_out_local_ctx}) is a relative tiling over the $7\tm7$ board with tiles of size $3\tm3$.
The training set is generated by playing at most 40 random actions from the all-lights-off state, and the number of training problems is 100k.
The test set contains 1000 problems, where each of the 49 lights is pressed with 50\% chance (which ensures that every initial configuration is solvable).

Non-bootstrap algorithms have used Lights Out $7\tm7$ for benchmarking~\citep{agostinelli2019rubik,takano2023self}, showing they obtain very short solutions~--- sometimes optimally efficiently~\citep{takano2023self}.
However, as a side note, any solution for Lights Out $7\tm7$ can be trivially made length-optimal by keeping the \emph{set} of actions
with odd multiplicity.
Hence, for this board size, it matters more to (learn to) solve fast than to find short solutions.
While this reduction procedure can also be used to reduce solutions found for $19\tm19$, this does not guarantee the length-optimality
of the resulting solution.
We do \emph{not} reduce solutions in the results we report.

\paragraph{POLO-19.} See \cref{sec:partial_obs}.
The agent can easily learn to `move around' by choosing an action away from its current position (which flips some light bulbs) and then immediately play again at its new position to undo the previous flips.

\subsection{Rubik's Cube and Rubik's Revenge}

Rubik's Cube is a reversible domain that can be particularly challenging as it often requires displacing many `cubies' close to the goal.
Rubik's Revenge (Rubik's Cube $4\tm4\tm4$) is substantially harder: there are $7.4\cdot10^{45}$ states, the branching factor is 24,
and some states that are seemingly very close to the goal may require more than 25 moves to solve.
For Rubik's \{Cube, Revenge\}, we generate training sets of \{100k, 1M\} problems by scrambling the cube between 5 and \{40, 25\} times.
For the test sets, the cubes are scrambled between 900 and 1000 times, which is widely considered more than enough to generate properly scrambled cubes.

For Rubik's Cube, the 12 actions are the set of all 6 face rotations, clockwise and counterclockwise.
For Rubik's Revenge, there are 24 actions (6 faces and 6 slices, clockwise and counterclockwise).
This is called the quarter-turn metric (QTM).

While many people today know how to solve the Rubik's Cube by looking up so-called `algorithms',
\emph{learning} to solve it from scratch without prior knowledge (not even of symmetries, group theory, reversibility, etc.) is a different
kind of challenge altogether.
Additionally learning to find short solutions is even more challenging.
DeepCubeA~\citep{agostinelli2019rubik} was the first machine-learning system to learn a strategy that can find short solutions
with WA*, using a curriculum and dynamic programming updates based on generated solution trajectories.
Recent works \citep{takano2023self,Chervov2025NeurIPSRubiks} have made significant improvements in terms of efficiency by making better use of GPUs 
and using fully supervised learning on given solution trajectories (without following a curriculum).
Using beam search at test time, these algorithms can find very short solutions quickly~--- assuming access to a GPU.
While the assumptions (reversibility, supervised training) made in these works allow for efficient training,
they also limit their applicability.

By contrast, in the bootstrap setting, we do not assume knowledge of symmetries or reversibility, and train only from a dataset of \emph{unsolved} problems.
That is, in this setting, to access a solution to a hard problem, the agent must work its way up, which is an inherently non-stationary problem.

\subsection{(Grid) Traveling Salesman Problem}\label{apdx:tsp}

The grid version of the Traveling Salesman Problem (TSP) 
\citep{tuero2025subgoal}
is a grid-world variant of the classic shortest-path TSP problem, which is NP-hard~\citep{garey1979computers}.
The action space is the set of all four directional actions.
We use the `hard' training set from \citet{tuero2025subgoal}.
Each (train or test) problem requires the salesman to travel through 12 cities on a $10\tm10$ grid with `walls' and go back to the first visited city.
The difficulty for this grid variant resides not just in the lack of knowing the rules of the game, but also the difficulty of the dataset due to the lack of curriculum (\eg fewer cities).

The training set contains 20\,000 problems, and the test set contains 100 problems.

\section{Context Models}\label{apdx:context_models}

\nocite{schmidhuber1997inductive}

Context models (CM) come from the compression literature (\eg \citealp{rissanen1983universal,willems1995ctw}). %
Models based on CMs with geometric mixing  (\eg \citealp{mattern2013geomix,matthew2005adaptive})
are at the time of writing still the latest winners%
\footnote{\url{https://github.com/kaitz/fx-cmix}}
of the ongoing Hutter compression prize~\citep{Hutter:06hprize}, which imposes a trade-off between compression ratio, program size and efficiency.

In the context of bootstrap algorithms, context models were introduced by \citet{orseau2023ltscm} as a parameterized policy class for Levin Tree Search. 
They show with examples how CMs can both leverage the wisdom of the crowd, and achieve generalization and specialization at the same time.
Context models have distinct properties from neural networks (NN):
\begin{itemize}
    \item \textbf{Convexity:} The LTS loss function (and the log-loss) is convex for CMs for given solution trajectories, allowing for convergence guarantees that are difficult to obtain with NNs.
    Convexity for \rootlts{} is discussed in \cref{rmk:convexity}.
    \item \textbf{Incrementality:} NNs have a fixed number of parameters, while CMs are initially empty and the number of parameters
    increases (up to a ceiling) as more solutions are observed.
    \item \textbf{Sparsity and Efficiency:} All NN parameters are used at inference time, requiring GPUs for efficiency,
    while CMs are very sparse and lightweight: only a small fraction of all the parameters are used at any inference call, which is why they can run efficiently even on a single CPU core, without the overhead of GPU data transfer or heavy tensor libraries.
    \item \textbf{Simplicity:} As shown in the algorithms below, the feature extraction logic is often reducible to a few lines of standard combinatorial logic (\eg relative offsets or pairwise combinations).
\end{itemize}

On the flip side, CMs are shallow, while NNs can (in principle) construct hierarchical representations~--- but this is also precisely 
where convexity is lost.

In the following subsections, first we give some general design principles and implementation details, then we detail the context models used for each domain.

\subsection{Design Principles}\label{apdx:ctx_design}
A context model is an ensemble of independent contextual predictors (or experts), organized into $M$ \emph{mutex sets} (mutually exclusive sets). At any given node in the search tree, exactly one context is active for each mutex set.
The policy is derived from the product of the predictions of these $M$ active contexts~--- see \cref{eq:prodmix} and \cref{eq:rerooter}.
That is, independently of the total number of parameters in the context model, at every inference call only $M\tm (A+1) + 1$ parameters are used~---
$M\tm A$ parameters for the policy, where $A$ is the number of actions,
and $M+1$ parameters for the rerooter, including the scalar $\betadepth$.

The design of a single mutex set follows a trade-off between \emph{generalization} and \emph{specialization}.
Consider Sokoban, where each cell that does not contain the agent can take 5 values (empty, wall, goal, box, box on goal), 
and a cell with the agent can take 2 values (agent, agent on goal). 

A \textbf{small mutex set} that looks at the agent's cell and the cell just above thus has a cardinality of $5\tm 2$, that is, exactly one of 10 different contexts is active for this mutex set in any Sokoban state.
This implies that the data observed for training (each state on a found solution path) is partitioned among these contexts: Each context sees 1/10 of the training data on average (assuming uniform partitioning).
Since each context of each mutex set has its own set of parameters, a mutex set with small cardinality will train fast, and can help bootstrap in the early stages.
However, such a mutex set also bears little information and may not help much in the later stage of bootstrapping where a more precise policy is required.

A \textbf{larger mutex set}, by contrast, can be very specific and help learn a precise policy.
For example, a mutex set that looks at a tile of $3\tm3$ cells centered on the agent has cardinality $5^{8}\tm 2= \num{781250}$.%
\footnote{In reality the distribution is rarely uniform and many of these contexts may never be observed, that is, the \emph{effective} cardinality of the mutex set may be much smaller than its cardinality.}
Each of these contexts is more specialized and can thus help learn a more precise contextual policy.
However, the training data for this mutex set is now partitioned among (at most) \num{781250} contexts, which means that a lot more data will be required to train all these contexts
than to train the contexts of the small mutex set.

As a consequence, for Sokoban, a mutex set of size $5\tm5$ centered on the agent is likely far too specific, as its cardinality is $5^{24}\tm 2\approx 1.2\cdot 10^{17}$.
Unless the distribution of these contexts in the training data is highly non-uniform, this mutex set only brings noise to the learner.

It is possible (and useful) to combine more general and more specialized mutex sets into a context model, so as to leverage the `wisdom of the crowd.'
The product mixing and learning will figure out which are more useful (see Figure 1 in \citealp{orseau2023ltscm}).

However, increasing the number of mutex sets $M$ comes at a cost. 
First, the computational effort to calculate the product mixing scales linearly with $M$.
Second, since we set the Adam learning rates proportionally to $1/M$, a large number of mutex sets can slow down overall learning.

Observe that these design principles are based on the \emph{input representation} of the domain, and not particularly on the logic of the domain.

\subsection{Implementation Details}\label{sec:implementation_details}

A context model function (\eg \cref{alg:relative_tiling_ctxs}) returns a list of integers~--- one per active context, \ie one per mutex set.
To generate these integers uniquely from raw feature values, we use a helper function \code{ctx_code} which performs mixed-radix encoding:
\goodbreak
\begin{lstlisting}[frame=lines,numbers=none]
def ctx_code(ints, sizes):
  code = 0
  for i, s in zip(ints, sizes):
    code = code $\tm$ s + i
  return code
\end{lstlisting}
Here \code{sizes} are feature cardinalities, and each feature value \code{i} is assumed to be in $\{0,\dots, \code{s}-1\}$.
We will omit the \code{sizes} argument in the context model algorithms below  for brevity, as it can easily be derived from the domain definition.
We ensure the resulting integer, called the \emph{context code}, fits within 53 bits without collisions~--- a mutex set with more than $2^{53}$ possible contexts is likely far too specialized, see \cref{apdx:ctx_design}.

The context code is independent of the parameter matrix $\beta$.
Each context code is mapped to a row in $\beta$ only if the context is \emph{known} (observed in a training solution, see \cref{alg:bootstrap}).
Parameters $\beta_{c,\cdot}$ for unknown contexts are implicitly 0, which is also the value for new known contexts.
This separation between \code{ctx_code} and \code{row_dict} allows for \emph{extending} the parameter matrix $\beta$ with new rows
(see \cref{alg:bootstrap}) without having to sort them to fit the code order.
Moreover, only the parameter matrix and \code{row_dicts} need to be saved when checkpointing the model, since \code{ctx_code} is fixed.
This ensures that the number of parameters in memory grows with the \emph{effective} cardinality of the mutex sets, rather than with their maximum cardinality.
To perform this mapping efficiently, we maintain one dictionary \code{row_dicts[i]} for each mutex set index \code{i}:
\goodbreak
\begin{lstlisting}[frame=lines,numbers=none]
# Collect context codes (via ctx_code) for the current state
codes = sokoban_CM(sokoban_state)

# Map codes to matrix rows using the specific dictionary for each mutex set.
# Unknown contexts are skipped (implicitly 0 parameter value).
rows = [row_dict[c] for row_dict, c in zip(row_dicts, codes)
        if c in row_dict]
\end{lstlisting}
The list \code{rows} is then used to calculate the product mixing for the rerooter and for the policy (\cref{eq:prodmix,eq:rerooter}).

\subsection{Context Models for the Domains}

The context models used in this paper are largely generic and require minimal domain-specific tuning.
For grid-based domains, the same relative tiling scheme applies to Sokoban, Witness, and the Sliding Tile Puzzle.
For Rubik's variants, both use the same all-pairs model.
The only domain-specific knowledge is the choice of which features of the state to expose to the context model (\eg tile values for grids, cubie orientations for Rubik's), which is a natural encoding of the state.

All context models are augmented with one additional mutex set for the \emph{last action} (or \code{none}) leading to the current node from its parent,
except Lights Out $7\tm7$ where it bears no information, and The Witness where it is replaced with the goal position.
For Sokoban, it is the last action for non-push moves, or \code{none} otherwise.
This can help the learner avoid undoing its last action, for example.

Note that the \emph{order} of the collected contexts matters (\ie list instead of set),
and the index of a context in the list bears information. That is,
if the collected contexts are \code{[125, 233]}, the product mixing will use different parameters
than for the collected contexts \code{[233, 125]}.

\begin{table}[htbp!]
    \centering
    \tableDomains
    \caption{Table of domain specifications. 
    $A$ is the number of actions (branching factor);
    $M$ is the number of mutex sets;
    \textbf{Problems Train} is the number of problems to bootstrap on;
    \textbf{Problems Test} is the number of held out test problems;
    \textbf{Source / Gen} is the provenance of the datasets: [3..1k] means that the problems are generated with a random walk from the solution state of between 3 actions and 1000 actions, `unif' means the initial state is generated uniformly (see \cref{apdx:domains} for more details);
    \textbf{Boot.} is the number of bootstrap iterations;
    \textbf{Batch} is the number of problems per mini-batch during training;
    \textbf{Budget} is the maximum number of node visits before the visit slack factor.}
    \label{tab:domains}
    \label{tab:mutex_counts}
\end{table}

The number of mutex sets for each domain is given in \cref{tab:mutex_counts}.

\subsection{Grid-based Domains and Relative Tiling}
\citet{orseau2023ltscm} propose a generic operator for 2D grid-based domains called \emph{relative tiling}.
It extracts features from rectangular regions relative to a reference position.
The context models for Lights Out, POLO-19 and TSP each use a single $3\tm3$ relative tiling centered on the board, the last light switch and the agent (respectively),
hence spanning a $7\tm7$ window ($5\tm5$ for POLO-19).
We provide the Python-like pseudocode in \cref{alg:relative_tiling}.

\begin{algorithm}[htbp]
\caption{Relative tiling. 
Returns a list of active context codes, extracted from a grid relative to \code{(row0, col0)}.
It generates \code{(2 row_dist + 2 - row_span)}$\tm$\code{(2 col_dist + 2 - col_span)} mutex sets.
\emph{If} each cell can contain $V$ distinct values, the maximum number of contexts per mutex set (the cardinality of the mutex set) 
is $V^{\code{row_span} \tm \code{col_span}}$.
}
\label{alg:relative_tiling}
\begin{lstlisting}
# board: the state of the grid-world environment.
# row0, col0: Reference location (e.g., agent or blank tile).
# row_dist, col_dist: Range of offsets for the top-left corner of the tile.
# row_span, col_span: Size of the extracted features.
# pad_value: padding value.
# Returns list of active context codes.
def relative_tiling(board, row0, col0, row_span, col_span, row_dist, col_dist, pad_value):
  
  # Helper: Extracts a single flattened context vector for a tile at (r, c)
  def get_tile_context(r, c):
    ctx = [board[row, col] if in_bounds(board, row, col) else pad_value
           for row in range(r, r + row_span)
           for col in range(c, c + col_span)]
    return ctx_code(ctx)

  # Generate context codes for every valid tile offset
  return [get_tile_context(r, c)
          for r in range(row0 - row_dist, row0 + row_dist + 2 - row_span)
          for c in range(col0 - col_dist, col0 + col_dist + 2 - col_span)]
\end{lstlisting}
\end{algorithm}

The original LTS+CM context models for Sokoban, Witness and STP $5\tm5$,
as well as those for Lights Out and TSP all use \code{relative_tiling}~--- see \cref{alg:relative_tiling_ctxs}.

\begin{algorithm}[htbp]
\caption{Original context models for Sokoban, Witness, STP $5\tm5$ from \citet{orseau2023ltscm},
along with the context models for Lights Out and TSP.}
\label{alg:relative_tiling_ctxs}
\label{alg:lights_out_local_ctx}
\begin{lstlisting}
# All return the list of active context codes, one per mutex set.

# row0, col0: position of the agent.
def sokoban_CM(board, row0, col0):
  # Helper function for clarity
  def RT(r_span, c_span, r_dist, c_dist):
    return relative_tiling(board, row0, col0, r_span, c_span, r_dist, c_dist, pad_value=wall)

  return (RT(3, 3, 4, 4) + RT(2, 4, 2, 3) + RT(4, 2, 3, 2) +
          RT(2, 2, 2, 2) + RT(1, 2, 1, 1) + RT(2, 1, 1, 1))

# row0, col0: position of the tip of the `snake'.
# Each board cell pairs its snake-path (`dots') and color-grid values (as in LTS+CM).
def witness_CM(board, row0, col0):
  def RT(r_span, c_span, r_dist, c_dist):
    return relative_tiling(board, row0, col0, r_span, c_span, r_dist, c_dist, pad_value=pad)

  return (RT(3, 3, 4, 4) + RT(2, 2, 4, 4) +
          RT(1, 2, 1, 1) + RT(2, 1, 1, 1))

# row0, col0: position of the blank tile.
def stp5x5_CM_orig(board, row0, col0):
  def RT(r_span, c_span, r_dist, c_dist):
    return relative_tiling(board, row0, col0, r_span, c_span, r_dist, c_dist, pad_value=25)

  return (RT(2, 2, 3, 3) + RT(2, 1, 2, 2) +
          RT(1, 2, 2, 2) + RT(1, 1, 2, 2))

# `row0' and `col0' are fixed at the center (3, 3)  of the board (making it an absolute tiling).
def lights_out7x7_CM(board):
  return relative_tiling(board, 3, 3, 3, 3, 3, 3, pad_value=2)

# row0, col0: location of the last action (starts at 0,0).
# Note that the board has size 19x19, but the agent's field of view is 5x5.
def POLO19_CM(board, row0, col0):
  return relative_tiling(board, row0, col0, 3, 3, 2, 2, pad_value=2)

# row0, col0: location of the agent.
def tsp_CM(board, row0, col0):
  return relative_tiling(board, row0, col0, 3, 3, 3, 3, pad_value=wall)
\end{lstlisting}
\end{algorithm}

\subsection{Sliding Tile Puzzle \texorpdfstring{$N\tm N$}{NxN}}\label{apdx:context_models:stp}

The original STP $5\tm5$ context model (see \cref{alg:relative_tiling_ctxs}) does not scale well to STP $7\tm7$.
Indeed, \code{RT(2, 2, 3, 3)} generates 36 mutex sets, each of maximum cardinality $(7^2)! / (7^2 -4)! \approx 5\cdot10^6$ contexts
(vs about $3\cdot10^5$ for the $5\tm5$).
Following the design principles \cref{apdx:ctx_design},
this may partition the data between the contexts more than $10\tm$ more than for the $5\tm5$, slowing down learning considerably and increasing the number of parameters unnecessarily.
Following the success of the simple `all-pairs' context model for Rubik's Cube,
we propose a simpler context model for STP, not based on tiling but merely on \emph{pairing} cells:
i) pairing each cell content with the location of the blank (global unary cells),
ii) pairing cells together within a $3\tm3$ window around the blank (local pairs of cells).
With this design, both the number of mutex sets grows linearly with the size of the board ($N^2$),
and the cardinality of the mutex sets scales quadratically ($N^4$, vs $N^8$ for the $2\tm2$ tilings of `orig').
For STP $7\tm7$, each mutex set has at most $49^2$ contexts~--- which is a strong reduction from $5\cdot10^6$.
See \cref{alg:gulp}.

\begin{algorithm}[htbp]
\caption{GULP (global unary, local pairs) context model for Sliding Tile Puzzle $N\tm N$ (the new default CM).
This model does \emph{not} use \code{relative_tiling}.}
\label{alg:gulp}
\begin{lstlisting}
# Returns the list of active context codes, one per mutex set.
def stp_CM_gulp(board, row0, col0):
  # Global unary contexts:
  # Mutex sets: $\lcc{N^2}$ (one per cell).
  # Contexts: tile value + blank pos.
  codes = [ctx_code([tile, row0, col0]) for tile in board]

  # Local window for local pairs contexts:
  # Collect values in the 3x3 window around the blank.
  # Out-of-bounds positions map to the blank tile value (0).
  window = [board[r, c] if in_bounds(board, r, c) else 0
            for r in [row0 - 1, row0, row0 + 1]
            for c in [col0 - 1, col0, col0 + 1]]

  # Local pairs contexts:
  # Mutex sets: 36 (all pairs in window around the blank).
  # Contexts: pair of values.
  codes += [ctx_code(p) for p in combinations(window, 2)]

  return codes
\end{lstlisting}
\end{algorithm}

\subsection{Rubik's Cube and Rubik's Revenge}

The context model for both Rubik's Cube and Rubik's Revenge is the `all-pairs' model (\cref{alg:rubiks_ctx}),
originally introduced in LTS+CM \citep{orseau2023ltscm} for Rubik's Cube.
For Rubik's Revenge, this generates $\binom{56}{2} = 1540$ mutex sets.

Note that in Rubik's Revenge the visual ambiguity of edges and centers is reflected by cubies sharing the same cubie number.

\begin{algorithm}[htbp]
\caption{All-pairs context model for Rubik's Cube and Rubik's Revenge (same as \citealp{orseau2023ltscm}).}
\label{alg:rubiks_ctx}
\begin{lstlisting}
# state: list of cubies and their orientations in each location
#   (20 for Rubik's Cube, 56 for Rubik's Revenge).
# Returns the list of active context codes, one per mutex set.
def rubiks_CM(state):
  return [ctx_code(p) for p in combinations(state, 2)]
\end{lstlisting}
\end{algorithm}

\section{Effect of the Slack Factor\texorpdfstring{\ $\slack$}{} During Bootstrapping}\label{apdx:slack}
\begin{figure*}[tb]
    \centering
    \begin{subfigure}{0.48\linewidth}
        \includegraphics[width=\linewidth]{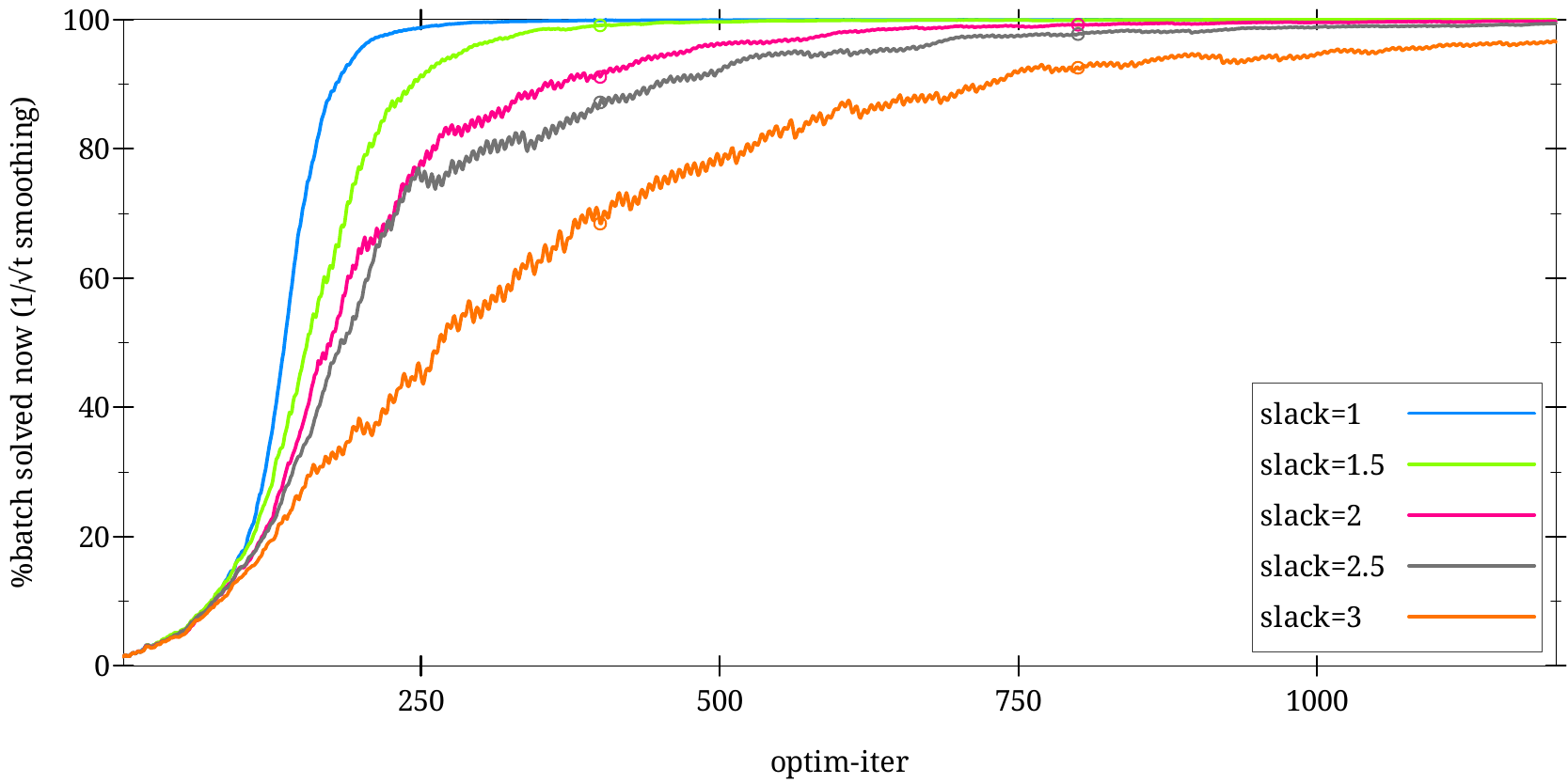}
        \caption{Solve rate per batch during bootstrapping.}
        \label{fig:stp7x7_slack_solve}
    \end{subfigure}
    \begin{subfigure}{0.48\linewidth}
        \includegraphics[width=\linewidth]{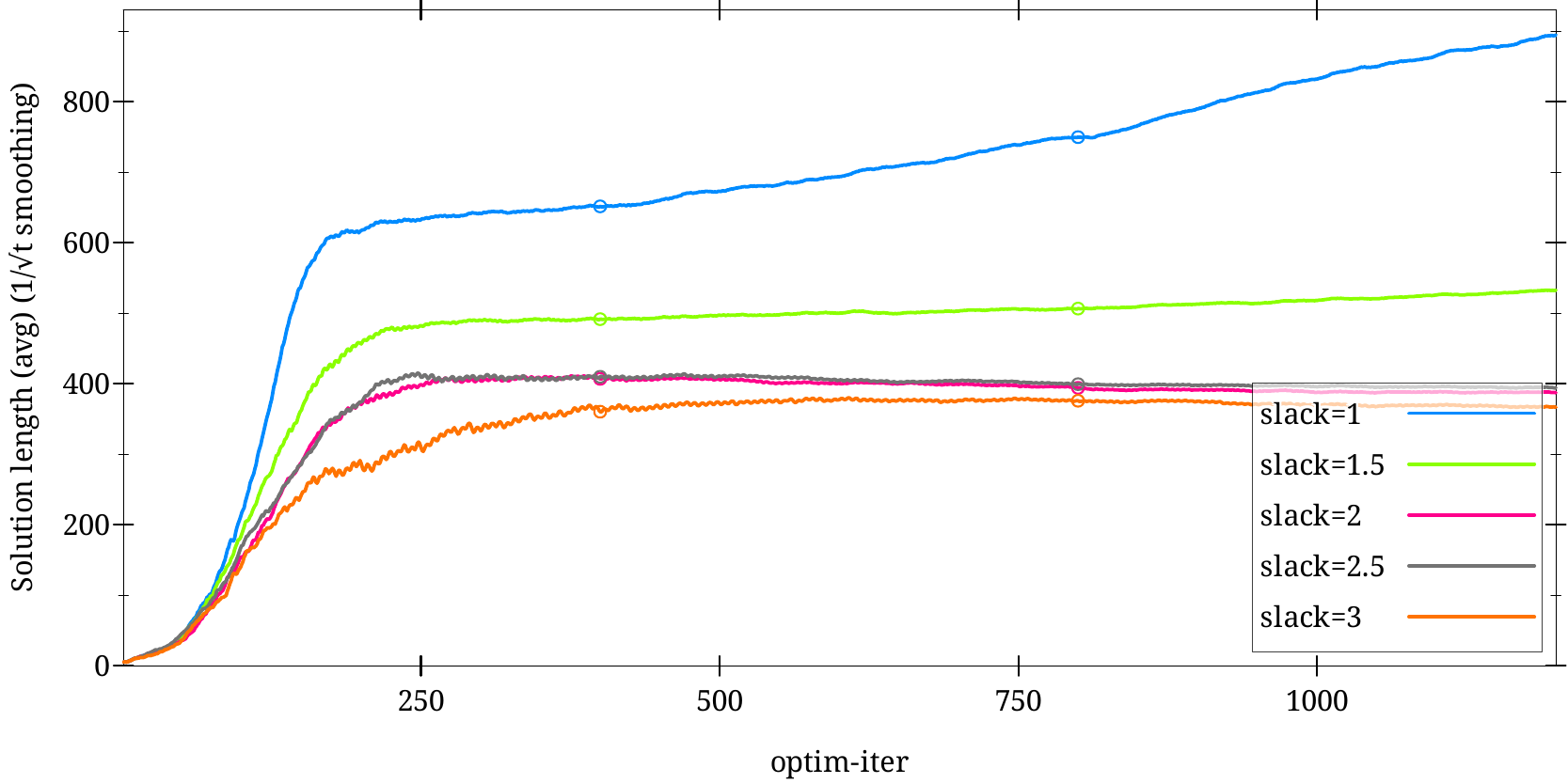}
        \caption{Average solution length per batch.}
        \label{fig:stp7x7_slack_length}
    \end{subfigure}\\[1em]
    \begin{subfigure}{0.48\linewidth}
        \includegraphics[width=\linewidth]{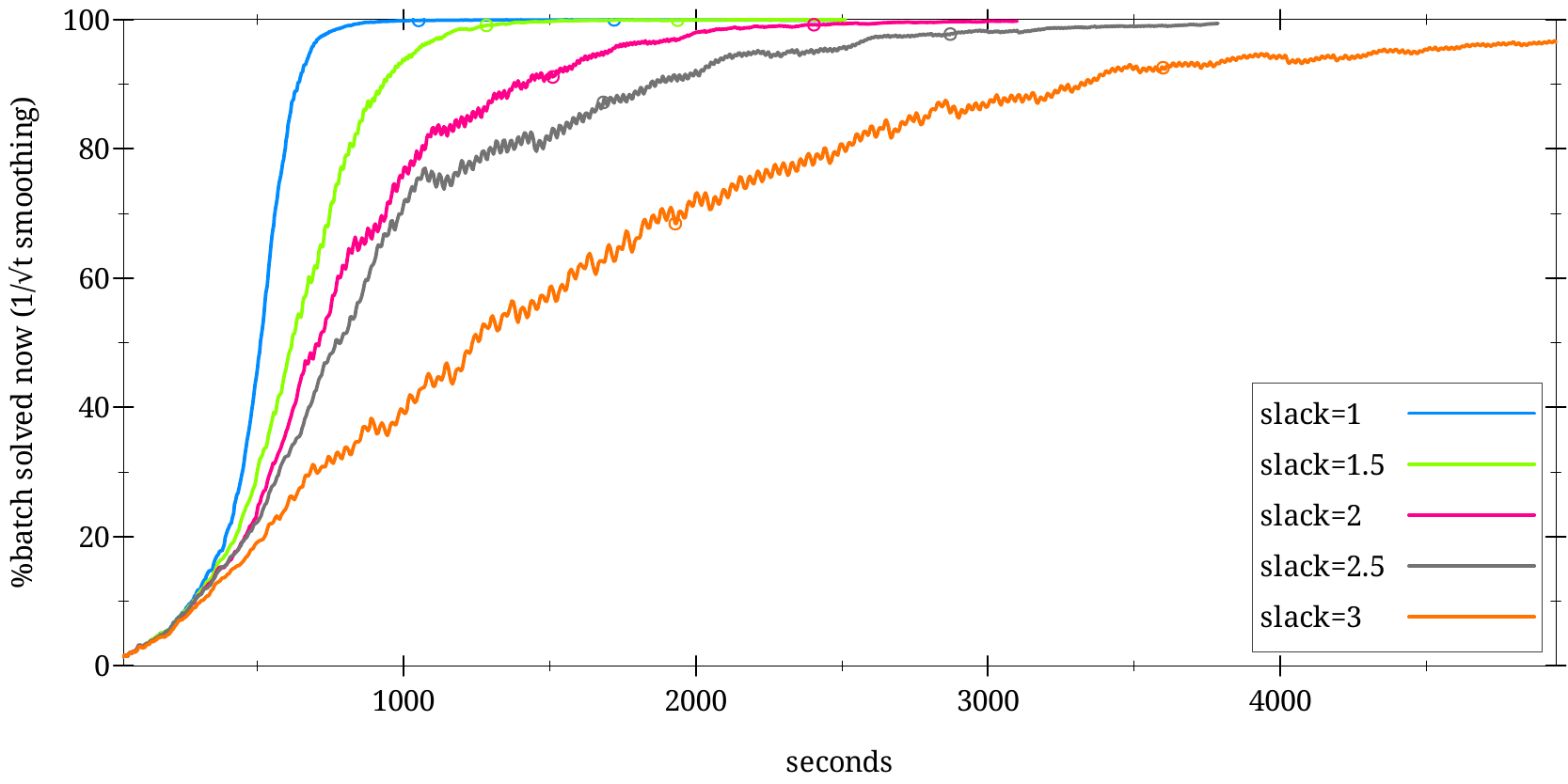}
        \caption{Solve rate over time.}
        \label{fig:stp7x7_slack_solve_time}
    \end{subfigure}
    \begin{subfigure}{0.48\linewidth}
    \centering
    \begin{tabular}{lrrrr}
    \toprule
    Slack $\slack$& Solved& Exp.            & Len.           & Exp./Len. \\
    \midrule              
    1             & 100.0\% & 6\,337            & 1\,583           & 4.00\\
    1.5           & 100.0\% & \mbfseries{3\,243}& 1\,025           & \mbfseries{3.16}\\
    2             & 100.0\% & 4\,939            &   776            & 6.36\\
    2.5           & 100.0\% & 3\,821            &   800            & 4.78\\
    3             & 99.1\%& 60\,172           & \mbfseries{751}& 80.17\\
    \bottomrule
    \end{tabular}
    \vspace{2em}
    \caption{Test results after the third bootstrap iteration.}
    \label{fig:stp7x7_slack_test}
    \end{subfigure}
    \caption{Effect of the slack factor on bootstrapping for \rootlts{} on STP $7\tm7$ (single fixed seed).}
    \label{fig:slack_sweep}
\end{figure*}

\Cref{fig:slack_sweep} shows the effect of the slack factor $\slack\in\{1, 1.5, 2, 2.5, 3\}$ 
when \rootlts{} bootstraps on STP $7\tm7$.

First, as expected,
\cref{fig:stp7x7_slack_solve_time} shows that computation time increases linearly as we increase the slack,
and \cref{fig:stp7x7_slack_length} shows that the average solution length per batch is lower for larger slack, with diminishing returns.
However, \cref{fig:stp7x7_slack_solve} reveals bootstrapping becomes more difficult as the slack increases, since the learner must constantly shorten its strategy instead of consolidating it.
Moreover, on \cref{fig:stp7x7_slack_test} we observe that the test solution length decreases also with the slack,
but the average number of expansions reaches its minimum at $\slack=1.5$.
This demonstrates that short solutions can help efficiency.
However, forcing solutions to be too short eventually increases the number of expansions, either because of capacity limitations of the parameterized context model, or because of the intrinsic complexity of the domain.

\section{Effect of Learning \texorpdfstring{$\betadepth$}{beta-depth} During Bootstrapping}\label{apdx:betadepth_ablation}

\newcommand{\tableBwdAblation}{%
\begingroup
\sisetup{detect-all=true,group-minimum-digits=3,table-align-text-before=false,table-number-alignment=right,table-text-alignment=right}
\centering
\begin{tabular}{@{}lS[table-format=4.0]S[table-format=3.1]S[table-format=3.0]S[table-format=2.1]S[table-format=3.0]S[table-format=3.1]@{}}
\toprule
 & \multicolumn{2}{c}{\textbf{STP $5{\times}5$}} & \multicolumn{2}{c}{\textbf{Boxoban}} & \multicolumn{2}{c}{\textbf{Rubik's Cube}} \\
\cmidrule(lr){2-3} \cmidrule(lr){4-5} \cmidrule(lr){6-7}
$\betadepth$ & \textbf{Exp.} & \textbf{Len.} & \textbf{Exp.} & \textbf{Len.} & \textbf{Exp.} & \textbf{Len.} \\
\midrule
0.0 & 660 & 393.2 & 629 & 43.3 & 433 & 248.9 \\
\cellcolor{gray!12}learnt (0.27) &  &  & \cellcolor{gray!12}461 & \cellcolor{gray!12}39.9 &  &  \\
\cellcolor{gray!12}learnt (0.41) & \cellcolor{gray!12}\mbfseries 455 & \cellcolor{gray!12}\mbfseries 190.2 &  &  &  &  \\
0.5 & 523 & 230.6 & \mbfseries 421 & 40.4 & 195 & 98.2 \\
1.0 & 526 & 204.9 & 430 & 39.1 & 180 & 83.1 \\
\cellcolor{gray!12}learnt (1.09) &  &  &  &  & \cellcolor{gray!12}156 & \cellcolor{gray!12}70.9 \\
1.5 & 665 & 195.5 & 470 & 38.1 & \mbfseries 150 & 79.4 \\
2.0 & 869 & 199.5 & 642 & 37.9 & 183 & 61.5 \\
2.5 & 1096 & 201.9 & 773 & 37.9 & 186 & 64.0 \\
3.0 & 1408 & 210.8 & 929 & \mbfseries 37.8 & 180 & \mbfseries 56.0 \\
\bottomrule
\end{tabular}
\endgroup
}

To isolate the effect of learning the depth-penalty scalar $\betadepth$ (\cref{eq:rerooter}), we compare fixing $\betadepth$ throughout bootstrapping 
(including $\betadepth$ fixed to 0, which effectively removes the feature) against our default of learning $\betadepth$ (initialized at 2) during bootstrapping on STP~$5\tm5$, Boxoban, and Rubik's Cube. See \cref{tab:bwd_ablation}.
\looseness=-1

Removing the depth penalty ($\betadepth = 0$, first row) substantially increases both solution lengths and expansions across all three domains.
Conversely, no single fixed value is optimal (in expansions) everywhere: STP~$5\tm5$ and Boxoban favor smaller values ($\betadepth \in [0.5, 1.0]$) and suffer $1.5$--$3\tm$ more expansions at $\betadepth \in [2, 3]$, whereas Rubik's Cube achieves its fewest expansions around $\betadepth = 1.5$ and continues to shorten solutions up to $3.0$.
Learning $\betadepth$ adapts automatically to each domain, matching the best fixed settings in expansions at short solution lengths---and even improving on every fixed value on both metrics on STP~$5\tm5$.

\begin{table}[htbp!]
    \centering
    \tableBwdAblation
    \caption{Fixed vs.\ learnt $\betadepth$ (shaded cells) during bootstrapping on STP~$5\tm5$, Boxoban, and Rubik's Cube (single fixed seed, 3 bootstrap iterations; all configurations solve 100\% of the 1\,000 test instances). 
    The learnt values of $\betadepth$ correspond to their values at the end of the last bootstrap iteration---and were initialized at 2.}
    \label{tab:bwd_ablation}
\end{table}

\section{Effect of Slack Factor \texorpdfstring{$\slack$\ }{}and \texorpdfstring{$\betadepth$}{beta-depth} at Test Time}\label{apdx:slack_betadepth_test}

\begin{figure*}[tb]
    \centering
    \begin{minipage}{\textwidth}
    \begin{subfigure}[t]{0.485\linewidth}
        \includegraphics[width=\linewidth]{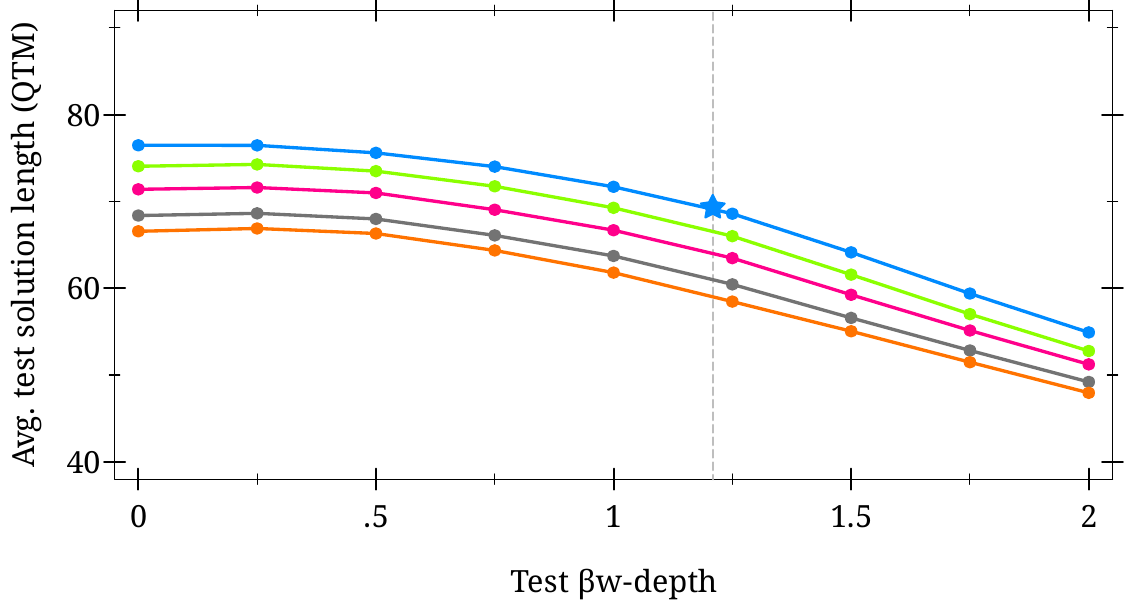}
        \caption{Test solution length vs.\ $\betadepth$.}
        \label{fig:rc_test_len_vs_bw}
    \end{subfigure}
    \hfill
    \begin{subfigure}[t]{0.485\linewidth}
        \includegraphics[width=\linewidth]{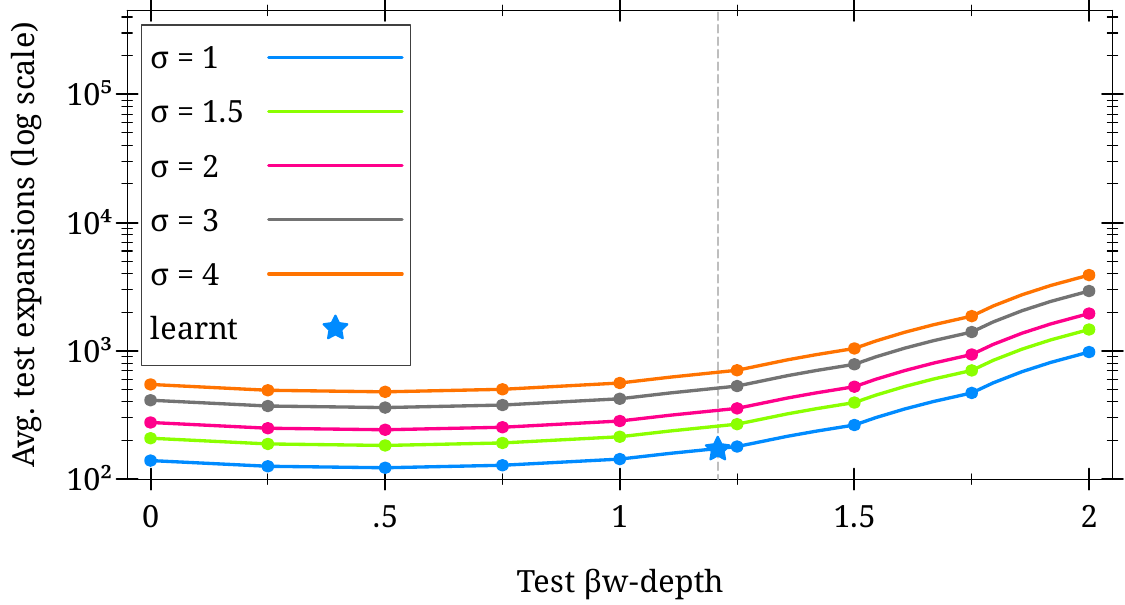}
        \caption{Test expansions vs.\ $\betadepth$ (log scale).}
        \label{fig:rc_test_exp_vs_bw}
    \end{subfigure}
    \caption{Test-time trade-off between solution length and search effort on Rubik's Cube across 5 fixed trained \rootlts{} models (1\,000 test cubes scrambled 900--1\,000 times; all 250 evaluations solve 100.0\% of the test set). Dashed vertical line: learnt $\betadepth = 1.21 \pm 0.15$.}
    \label{fig:rc_test_tradeoff}
    \end{minipage}
\end{figure*}

The trade-off between solution length and expansions can be controlled \emph{at test time} by the slack factor and, to some extent, by modifying the learnt value of $\betadepth$.
We ran a test sweep on Rubik's Cube over the slack $\slack\in[1, 4]$ and $\betadepth \in[0, 2]$.
See  \cref{fig:rc_test_tradeoff}.
Increasing the slack factor at test time $\slack_{\text{test}}$ monotonically decreases the solution length, at the cost of a factor of $\slack_{\text{test}}$ in the number of expansions (and in computation time).
The monotone decrease is guaranteed by the branch-and-bound nature of the search within the slack window.
Similarly, increasing $\betadepth$ generally decreases the solution length, but expansions follow a U-shaped curve with a minimum around $\betadepth=0.5$,
and, by contrast to the slack factor, the length improvement is not guaranteed.

\section{Rubik's Revenge Discovered Algorithms}\label{apdx:rubiks_revenge_algs}

Upon inspection, \rootlts{} appears to discover different types of strategies:
i) solve the corners first, then centers, then edges,
ii) centers first, then corners, then edges,
iii) corners, edges, centers.
See an example of the latter in \cref{fig:rr_solved_cubies}.
However, our rudimentary inspection did not allow for checking for more complex strategies.

\begin{figure}[htbp!]
    \begin{subfigure}[t]{0.3\linewidth}
        \vspace{0pt}\includegraphics[width=\linewidth]{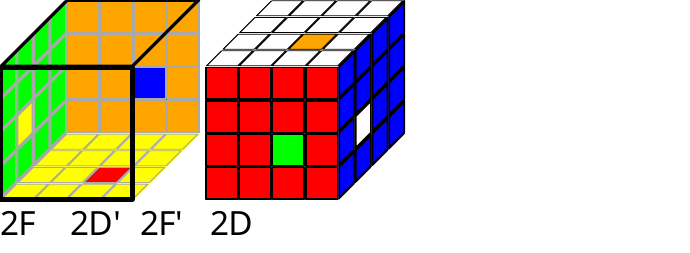}
        \subcaption{Swaps 6 centers. Very frequent pattern.}
        
    \end{subfigure}\hfill
    \begin{subfigure}[t]{0.3\linewidth}
        \vspace{0pt}\includegraphics[width=\linewidth]{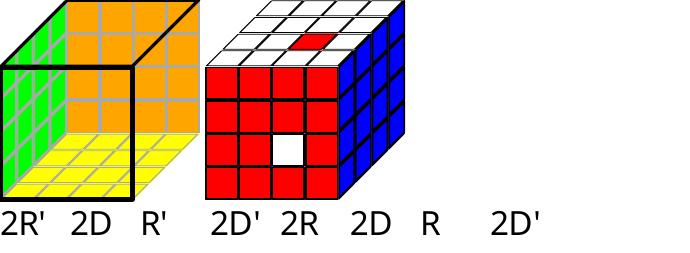}
        \subcaption{3-way center swap: white$\to$red, red$\to$red, red$\to$white. Sufficient to fix all centers.}
        \label{fig:algs:two_centers}
    \end{subfigure}\hfill
    \begin{subfigure}[t]{0.3\linewidth}
        \vspace{0pt}\includegraphics[width=\linewidth]{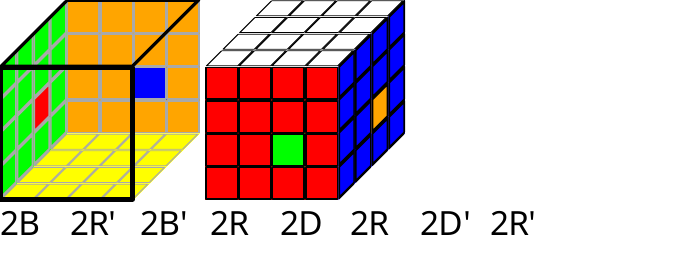}
        \subcaption{Swaps 6 centers (2 centers of the same color are also swapped).}
        
    \end{subfigure}\hfill\\[2ex]
    \begin{subfigure}[t]{0.3\linewidth}
        \vspace{0pt}\includegraphics[width=\linewidth]{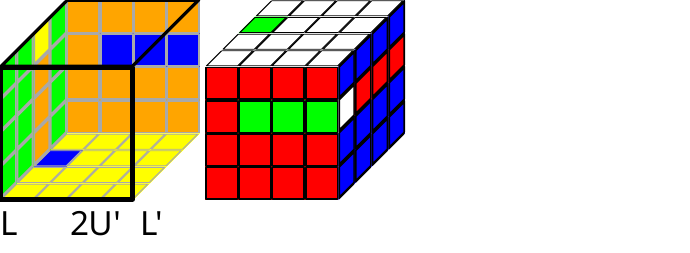}
        \subcaption{Swaps 4 edges (+centers), useful to fix edges before centers. Most frequent 3 moves.}
        \label{fig:rr_algs:L_2U3_L3}
    \end{subfigure}\hfill
    \begin{subfigure}[t]{0.3\linewidth}
        \vspace{0pt}\includegraphics[width=\linewidth]{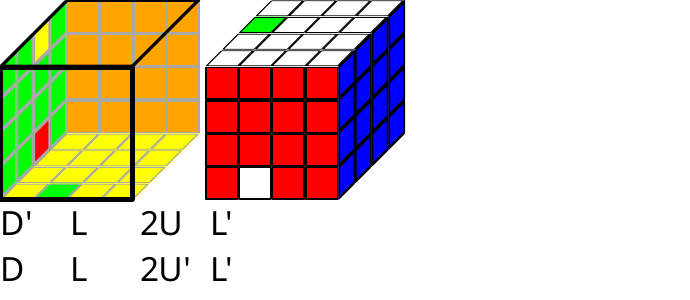}
        \subcaption{Swaps 3 edges.}
        
    \end{subfigure}\hfill
    \begin{subfigure}[t]{0.3\linewidth}
        \vspace{0pt}\includegraphics[width=\linewidth]{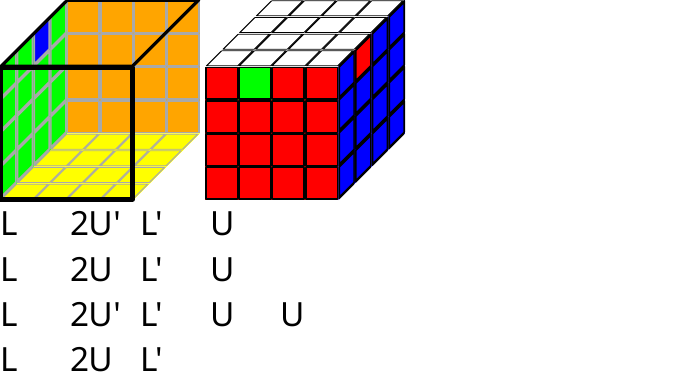}
        \subcaption{Swaps 3 edges on the same face.}
        
    \end{subfigure}\hfill\\[2ex]
    \begin{subfigure}[t]{0.3\linewidth}
        \vspace{0pt}\includegraphics[width=\linewidth]{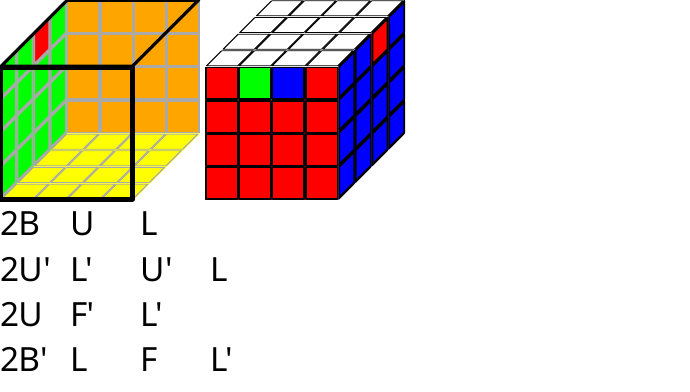}
        \subcaption{Swaps 2 pairs of edges on the same face.}
        
    \end{subfigure}\hfill
    \begin{subfigure}[t]{0.3\linewidth}
        \vspace{0pt}\includegraphics[width=\linewidth]{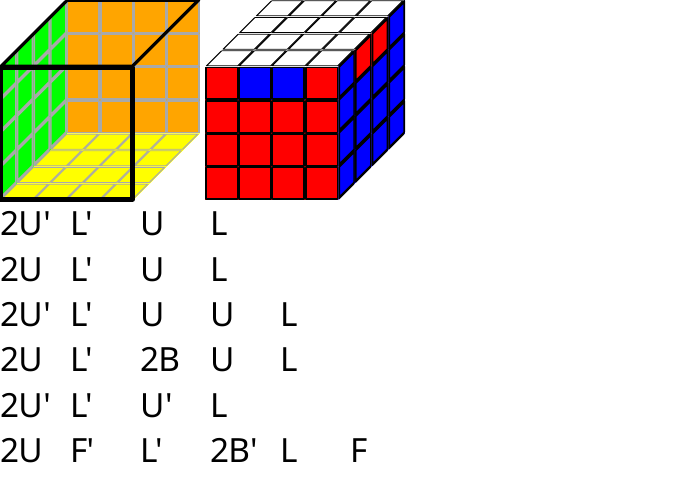}
        \subcaption{A variant of the canonical PLL parity algorithm. Heavy use of \texttt{L 2U(') L'}.}
        
    \end{subfigure}\hfill
    \begin{subfigure}[t]{0.3\linewidth}
        \vspace{0pt}\includegraphics[width=\linewidth]{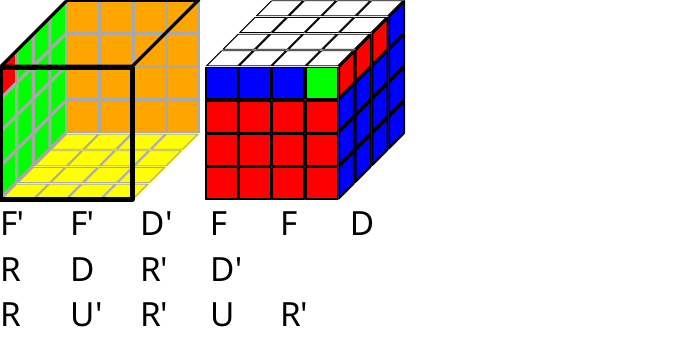}
        \subcaption{Like previous but moves the parity problem from/to the corners.}
        
    \end{subfigure}\hfill\\[2ex]
    \begin{subfigure}[t]{0.3\linewidth}
        \vspace{0pt}\includegraphics[width=\linewidth]{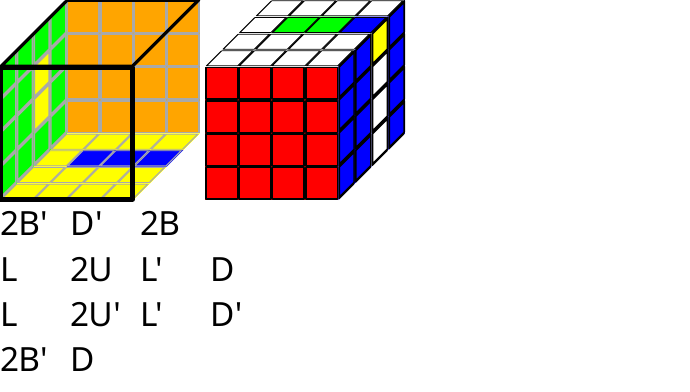}
        \subcaption{Swaps two edges at the expense of centers, all on a slice. Changes edge parity. Useful to fix edges before centers.}
        \label{fig:rr_algs:22_15_10_5}
    \end{subfigure}\hfill
    \hspace{0.3\linewidth}\hfill
    \caption{Some algorithms discovered by \rootlts{}, using SiGN notation (quarter-turn moves).
    The move \texttt{2U} denotes a turn of the second layer from the Up face (inner slice), \texttt{L'} denotes a counter-clockwise turn of the Left face, etc.
    The sequence \texttt{L 2U(') L'} is heavily reused in several algorithms.
    Most algorithms preserve edge parity (even number of inner slice turns), except (\subref{fig:rr_algs:L_2U3_L3}) and (\subref{fig:rr_algs:22_15_10_5}).
    Note that we are not making any claim of novelty.
    }
    \label{fig:rr_algs}
\end{figure}

\begin{figure}[tb!]
    \centering
    \begin{subfigure}{0.45\linewidth}
    \includegraphics[width=\linewidth]{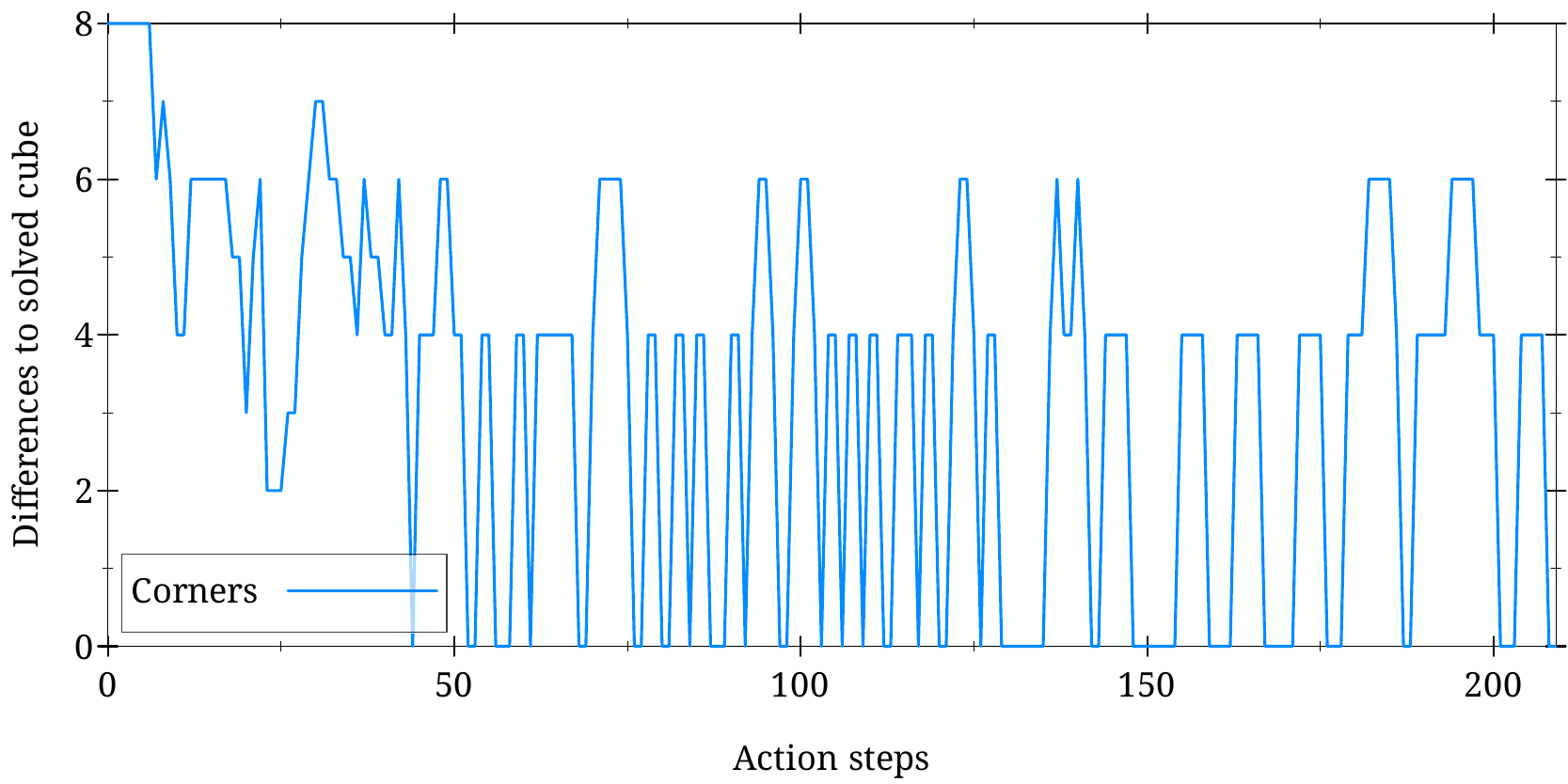}
    \end{subfigure}\hfill
    \begin{subfigure}{0.45\linewidth}
    \includegraphics[width=\linewidth]{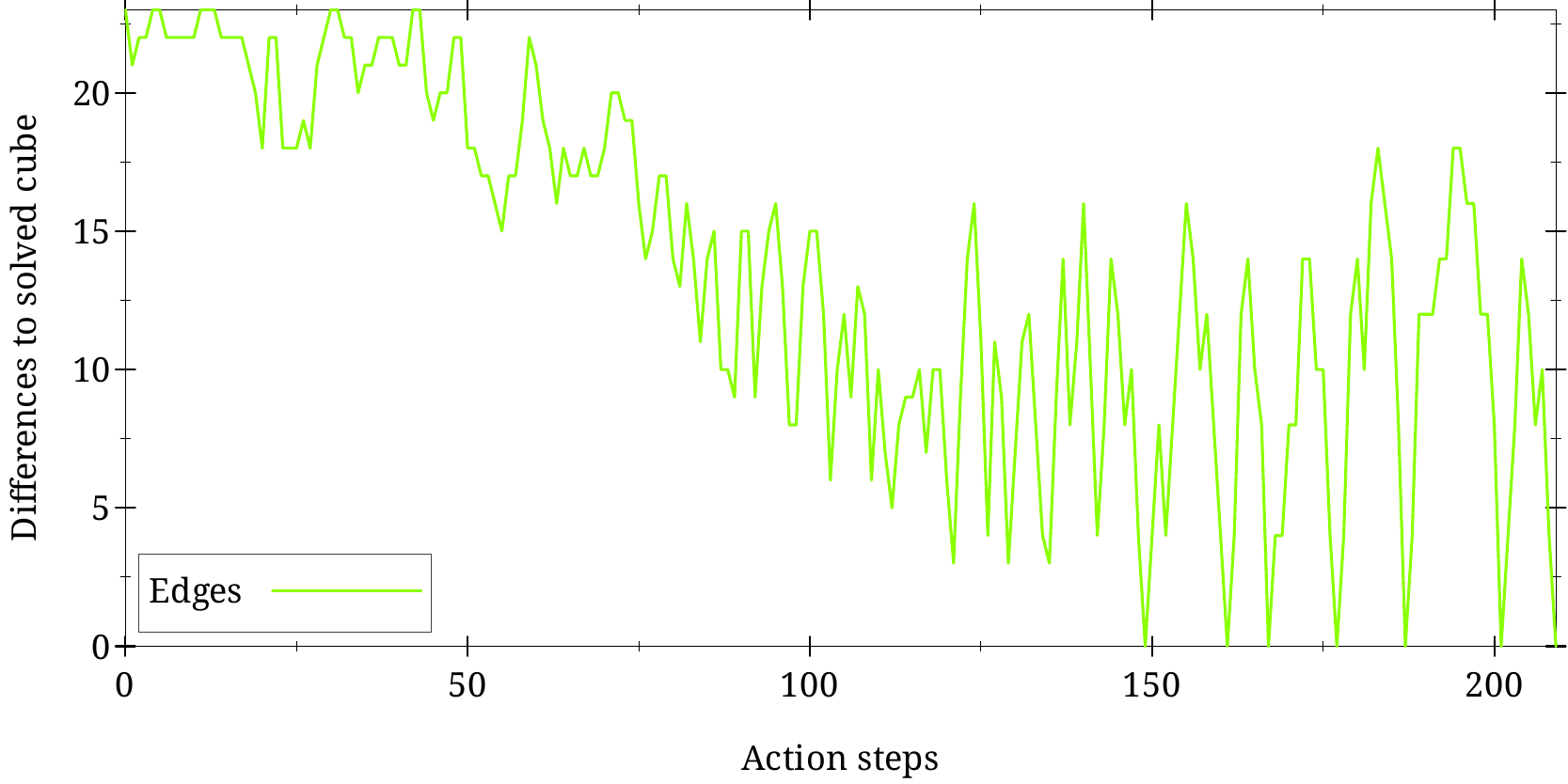}
    \end{subfigure} 
    \begin{subfigure}{0.45\linewidth}
    \includegraphics[width=\linewidth]{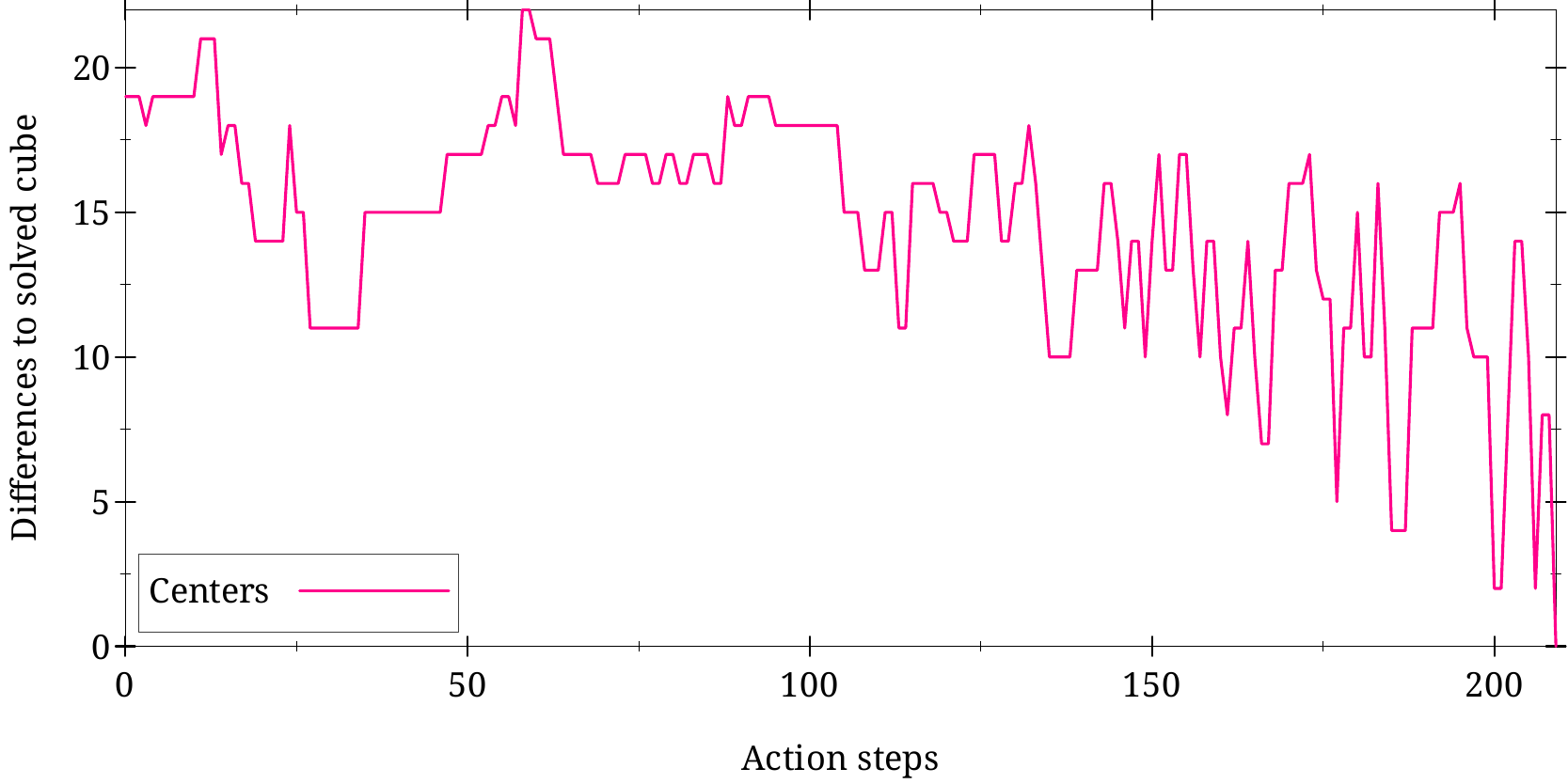}
    \end{subfigure}\hfill
    \begin{subfigure}{0.45\linewidth}
    \includegraphics[width=\linewidth]{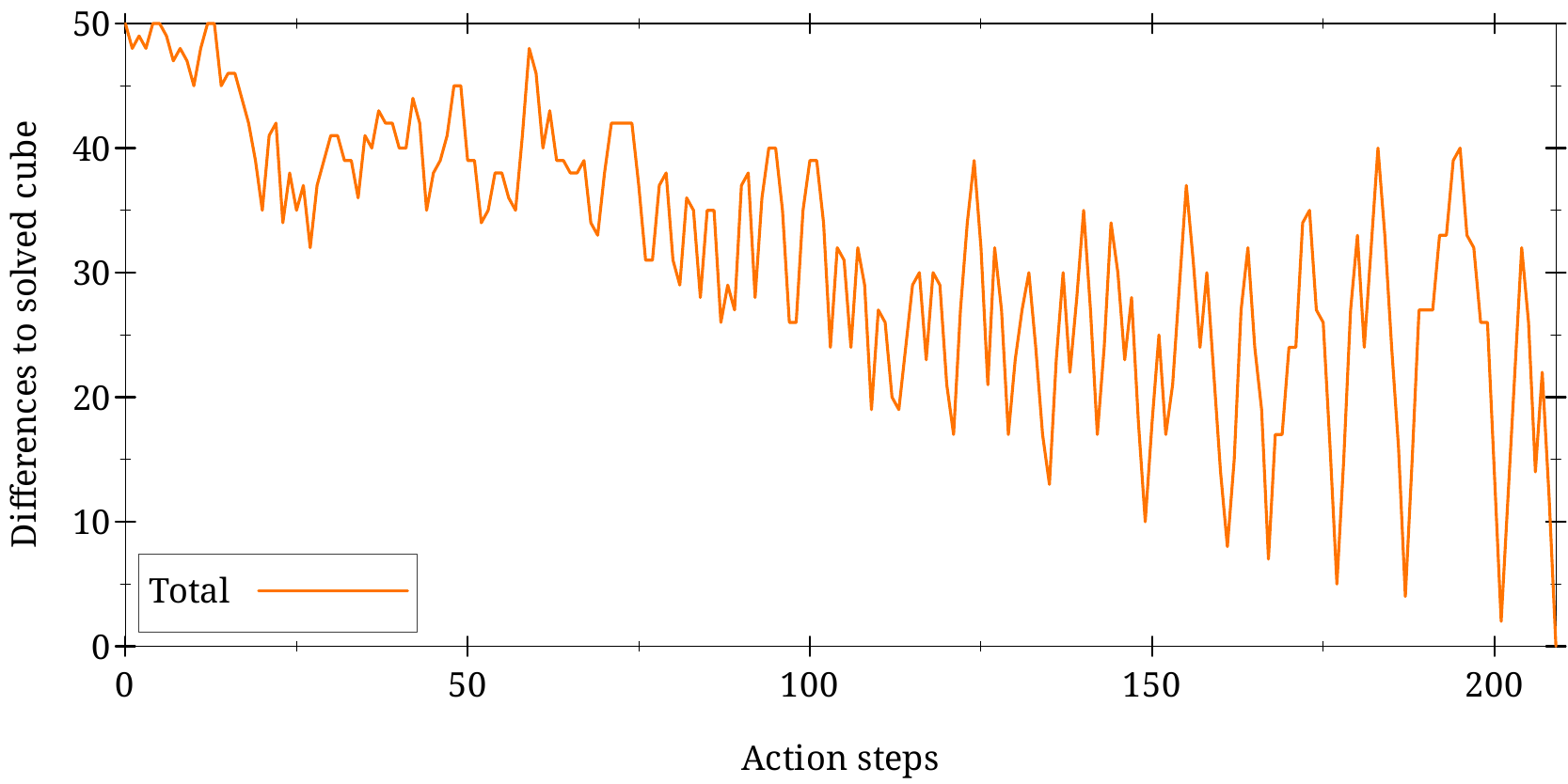}
    \end{subfigure}
    \caption{Rubik's Revenge solution for a single test problem:                                                       
    number of unsolved (wrong place or wrong orientation) cubies for corners, edges, centers, and in total.            
    This strategy solves the corners first (around step 44), then the edges (around step 149), and finally the centers.
    We clearly see the step-by-step subtask structure: the agent repeatedly applies learnt macro-actions that temporarily perturb and then restore the corners while solving edges, and subsequently perturb and restore both corners and edges while solving centers.
    The last plot shows a linear decrease of the number of unsolved cubies, even though  up to 40 cubies need to be displaced 
    just before solving the whole cube.
    See \cref{fig:rr_algs} for examples of such macro-actions discovered by \rootlts{}.}
    \label{fig:rr_solved_cubies}
\end{figure}

See \cref{fig:rr_algs} for a few so-called `algorithms' discovered by \rootlts{} (SiGN notation, quarter-turn moves).
Finishing with centers means that the learner must have found algorithms that fix the centers without disturbing (or only temporarily) the rest of the cube, such as \cref{fig:algs:two_centers}.
From a learnt context model, 
we have extracted these algorithms from the 1000 solutions on the test set, 
filtering the most common repeating subsequences by number of occurrences, length and number of modified cubies.
These algorithms exhibit a substantial amount of common subpatterns,  and show that \rootlts{} effectively learns
to decompose the problem into independent subtasks.
\looseness=-1

\section{Training Curves}\label{apdx:training_curves}

Training curves comparing \LTSa{} with \rootlts{} can be found in
\cref{fig:lts_vs_rlts}.
Notably, on some domains like  Boxoban (@50k and @450k) and POLO-19,
\LTSa{} learns well but still struggles to reach 100\% solve rate during training, while \rootlts{} reaches 100\% quickly.
\LTSa{} can eventually fully solve STP $6\tm6$, STP $7\tm7$, and Rubik's Cube perfectly with many more bootstrap iterations, but the rerooter clearly helps bootstrapping significantly faster.
We have not been able to make \LTSa{} solve random test instances of Rubik's Revenge.

\newcommand{\ltsvsrltscaption}{
Bootstrapping curves for LTS (\LTSa) and \rootlts{} on various domains.
x-axis: optimization iteration; y-axis: average solve rate (\%) per batch ($1/\sqrt{t}$ moving average).
The shaded area corresponds to the minimum and maximum values recorded for each algorithm, over 5 runs with different random shuffling on the training set.
\rootlts{} is far more data efficient than \LTSa{} on almost all of these domains,
and successfully bootstraps to solving 100\% (96\% on POLO-19) on the training set, while \LTSa{} struggles to reach even 60\% on 4 out of 12 domains.
}
\begin{figure}[htbp!]
\centering
\captionsetup[subfigure]{aboveskip=1pt,belowskip=0pt}
    \begin{subfigure}[b]{0.50\linewidth}
        \centering\includegraphics[width=\linewidth]{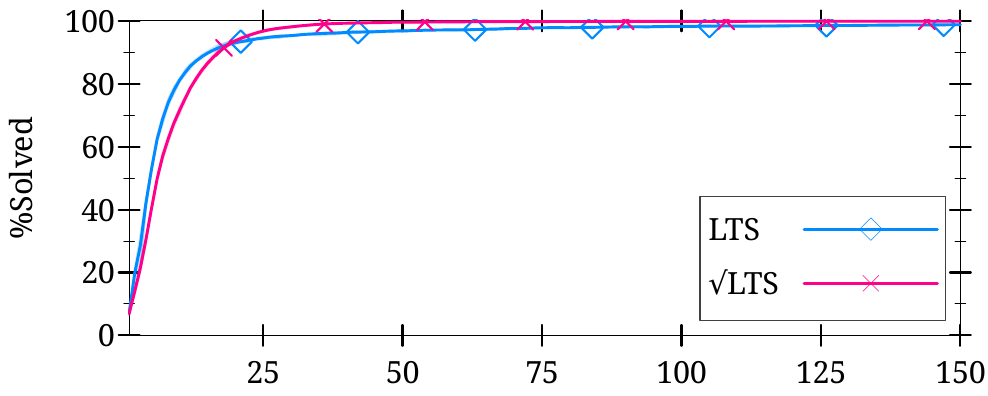}\caption*{\textbf{Boxoban @50k}}
    \end{subfigure}\hfill
    \begin{subfigure}[b]{0.476\linewidth}
        \centering\includegraphics[width=\linewidth]{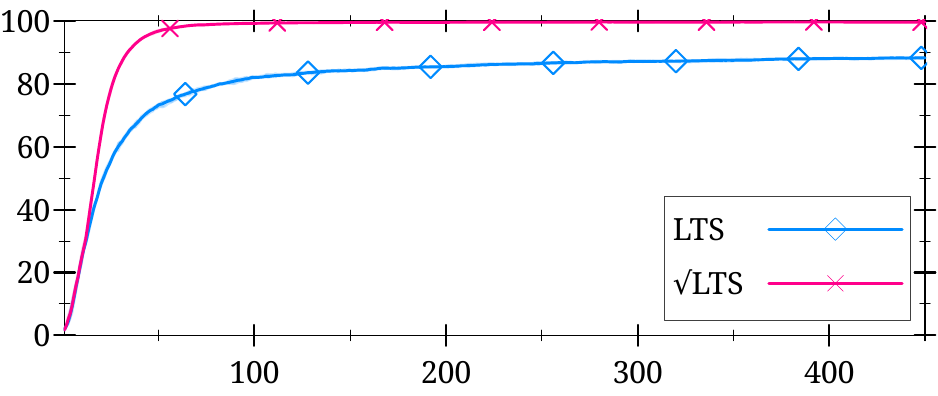}\caption*{\textbf{Boxoban @450k}}
    \end{subfigure}\\[0.6ex]
    \begin{subfigure}[b]{0.50\linewidth}
        \centering\includegraphics[width=\linewidth]{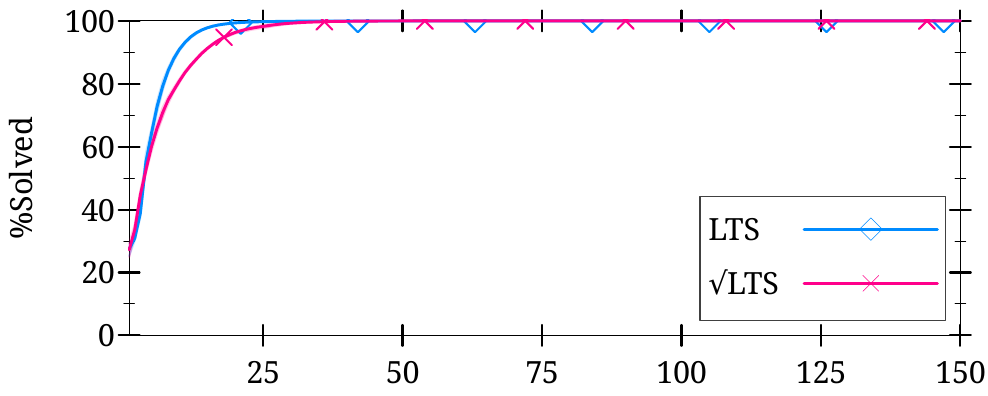}\caption*{\textbf{Witness}}
    \end{subfigure}\hfill
    \begin{subfigure}[b]{0.476\linewidth}
        \centering\includegraphics[width=\linewidth]{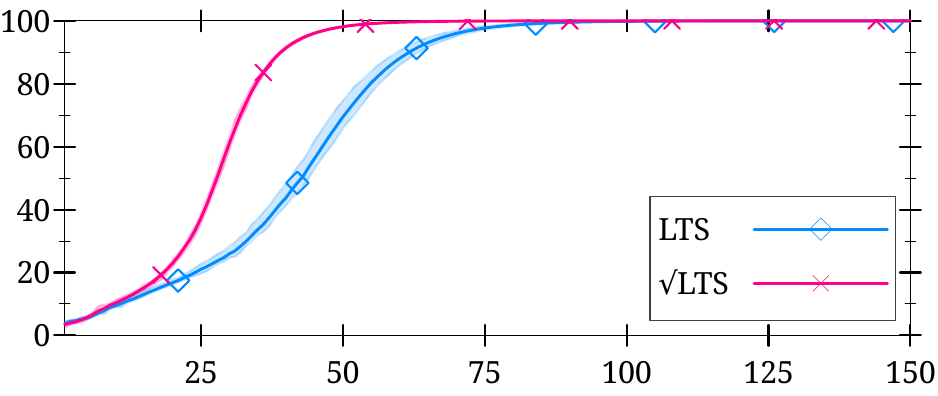}\caption*{\textbf{STP $5\tm5$ (orig)}}
    \end{subfigure}\\[0.6ex]
    \begin{subfigure}[b]{0.50\linewidth}
        \centering\includegraphics[width=\linewidth]{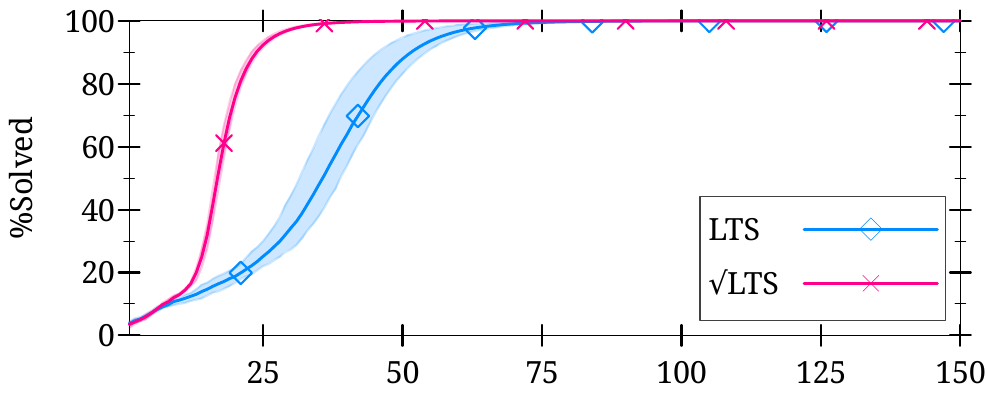}\caption*{\textbf{STP $5\tm5$}}
    \end{subfigure}\hfill
    \begin{subfigure}[b]{0.476\linewidth}
        \centering\includegraphics[width=\linewidth]{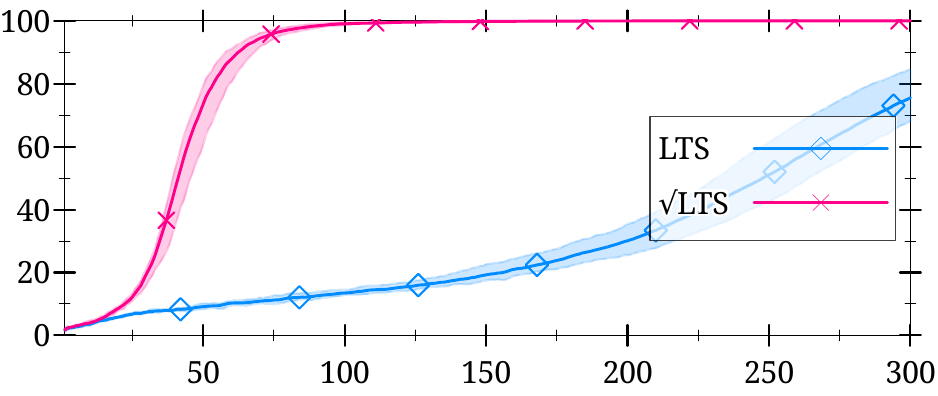}\caption*{\textbf{STP $6\tm6$}}
    \end{subfigure}\\[0.6ex]
    \begin{subfigure}[b]{0.50\linewidth}
        \centering\includegraphics[width=\linewidth]{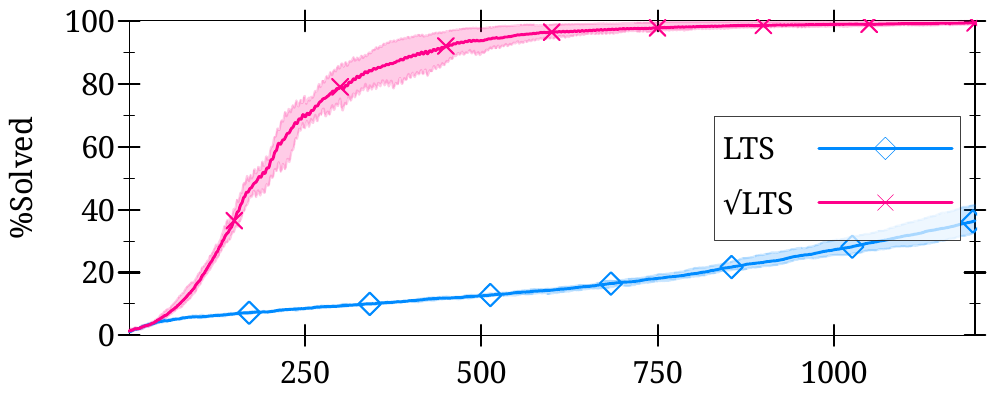}\caption*{\textbf{STP $7\tm7$}}
    \end{subfigure}\hfill
    \begin{subfigure}[b]{0.476\linewidth}
        \centering\includegraphics[width=\linewidth]{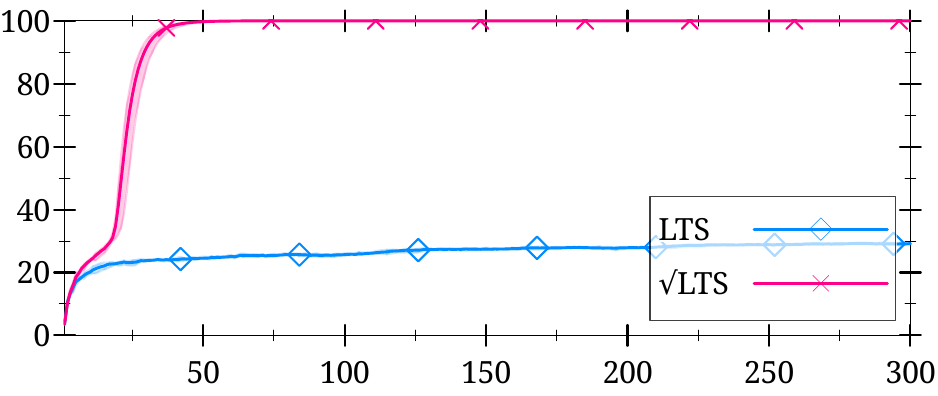}\caption*{\textbf{Rubik's Cube}}
    \end{subfigure}\\[0.6ex]
    \begin{subfigure}[b]{0.50\linewidth}
        \centering\includegraphics[width=\linewidth]{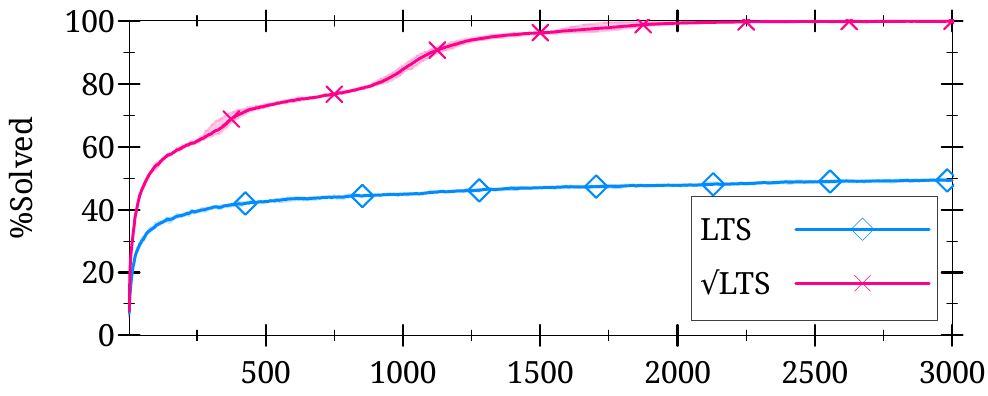}\caption*{\textbf{Rubik's Revenge}}
    \end{subfigure}\hfill
    \begin{subfigure}[b]{0.476\linewidth}
        \centering\includegraphics[width=\linewidth]{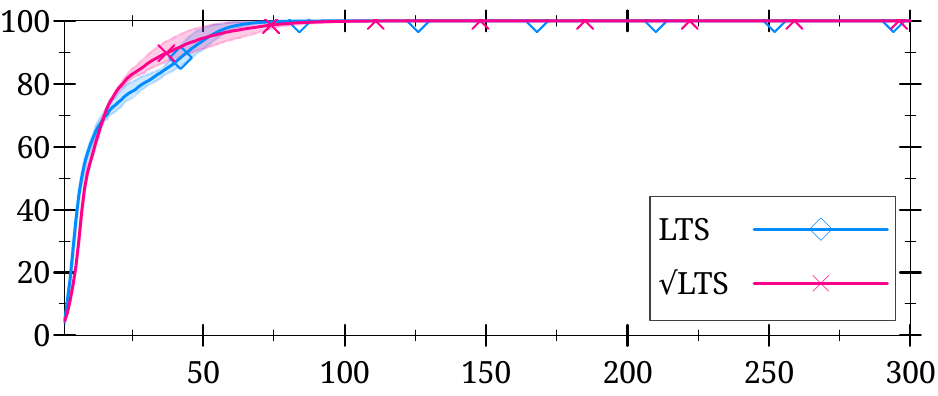}\caption*{\textbf{Lights Out $7\tm7$}}
    \end{subfigure}\\[0.6ex]
    \begin{subfigure}[b]{0.50\linewidth}
        \centering\includegraphics[width=\linewidth]{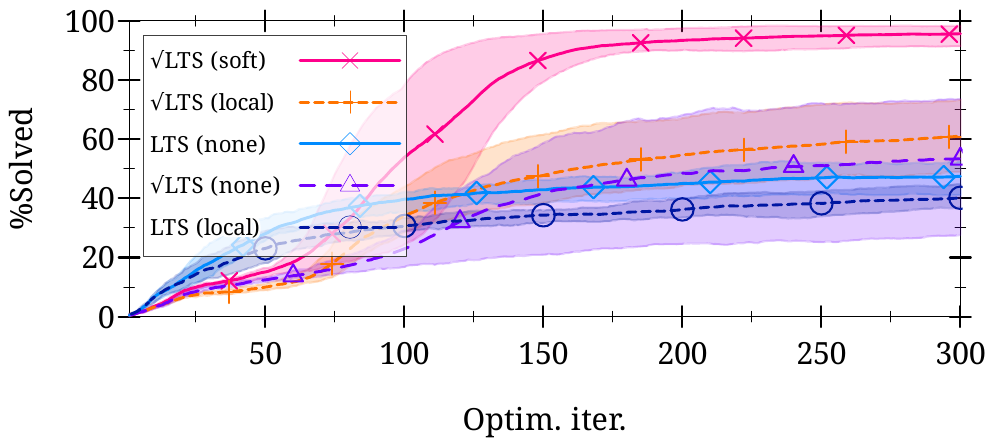}\caption*{\textbf{POLO-19}}
    \end{subfigure}\hfill
    \begin{subfigure}[b]{0.476\linewidth}
        \centering\includegraphics[width=\linewidth]{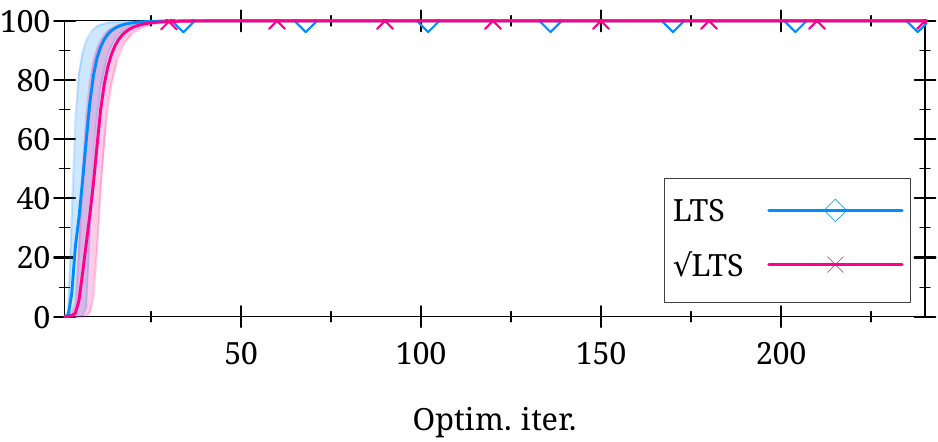}\caption*{\textbf{Grid TSP}}
    \end{subfigure}
    \caption{\ltsvsrltscaption}\label{fig:lts_vs_rlts}
\end{figure}

\section{Additional Experimental Details and Results}\label{apdx:more_results}
\newcommand{\poleta}{\eta_\pol}
\newcommand{\weta}{\eta_w}

{
\begin{table}[htbp!]
    \centering
    \tableHyperparams
    \caption{Table of hyperparameters. Results throughout the paper are reported with these fixed hyperparameters. Better results (whether \%solved, expansions or solution lengths) may be obtained by tuning them for specific domains.
    $M$ is the number of mutex sets.}
    \label{tab:hps}
\end{table}
}

\paragraph{Experimental Details.}
We used a single EPYC 7B13 (64 cores) server running on Linux with 240GB of RAM without GPU, similarly to LTS+CM~\citep{orseau2023ltscm}.
The global hyperparameters are given in \cref{tab:hps}.
The model parameters are optimized with AdamW~\citep{loshchilov2018decoupled}.
Let $M$ be the number of \emph{mutex sets} in the context model (see \cref{apdx:context_models}).
We set the policy and rerooter learning rates $\poleta=2/M$ and $\weta=1/M$, and we found that $\poleta=8/M$ is globally better for \LTSa.
The motivation for considering $O(1/M)$ learning rates is by observing that for a simple online gradient step the `amount of change' $\|\beta_{t+1}-\beta_t\|_1$ of the parameters $\beta$ is proportional to $\eta M$ for context models (see \cref{apdx:CM_gradients}).
The policy weight decay of $\poleta/100$ is applied only if the cumulative gradient in the batch is non-zero (due to updates being sparse for context models).
The rerooter weight decay is set to 0~--- we have never found it to be helpful.
The parameter matrices are
$\beta^\pi \in [-\ln 10^4, \ln 10^4]^{|\hat \ctxset_\kappa|\tm\nactions}$ and 
$\beta^w \in [-\ln 10^4, \ln 10^4]^{1+|\hat \ctxset_\kappa|}$, where $\nactions$ is the maximum number of actions of the domain, and $|\hat \ctxset_\kappa|$ is the number of learnt contexts at optimization step $\kappa$.
The number of bootstrap iterations is set to 3 for most domains (the 450k Boxoban set has so much data that a single iteration is more than enough).

\paragraph{Pruning (transposition tables).}
As is standard with best-first search algorithms, we use domain-independent pruning based on state equality,
where subsequent visits to a state are discarded.
Note that this simple pruning strategy may prevent finding a node $n^*_1$ of minimum monotonic cost $n\mapsto \max_{n'\preceq n} \crlts(n')$,
but it always keeps at least one path to an equivalent solution node $n^*_2$.
The guarantees of \cref{thm:rootlts_simple_bound,thm:rootlts_subtask_bound} can still be applied to $n^*_2$ (or whichever solution node is found first),
but may in principle not be as tight as for $n^*_1$.
A `safe' pruning strategy that ensures finding $n^*_1$ would require \emph{re-expansions}, but in practice this is usually not worth the computational overhead.

\subsection{Grid TSP}\label{apdx:results_grid_tsp}
\citet{tuero2025subgoal} define the Grid TSP domain (see \cref{apdx:tsp}) to demonstrate that their
clustering-based algorithm is able to bootstrap even in the absence of any found solutions.
The drawback of their approach is that the clustering algorithm is computationally expensive.
By contrast, our algorithms require solutions to bootstrap, but the context models are particularly lightweight.
We demonstrate this by increasing the budget to 500k node visits (by contrast to the 20k of the main text), so as to find a few initial solutions to bootstrap from.
Once these are found, in 2--3 optimization iterations, both algorithms reach 100\% solve rate on the bootstrapping set, leading to a speedup of almost a factor of 20 compared to the numbers reported by \citet{tuero2025subgoal}. See results in \cref{tab:tsp}.
{
\begin{table}[htbp!]
    \centering
        \tableTSP
    \caption{Results for Grid TSP.}
    \label{tab:tsp}
\end{table}
}

%

\section{Table of Notation}\label{apdx:table_notation}

\begin{tabular}{lp{0.7\linewidth}}
\toprule
Symbol & Description \\
\midrule
$\indicator{\text{test}}$ & 1 if test is true, 0 otherwise.\\
$\nodeset$ & Set of all nodes in the search space. \\
$n_t$ & Node visited at step $t$ of the underlying best-first search (usually \rootlts{}).\\
$\parent(n)$ & Parent of the node $n$. \\
$\children(n)$ & Set of children of $n$.\\
$n^*, \nodeset^*$ & A solution node, set of all solution nodes. \\
$\anc(n)$ & Set of ancestors of node $n$. \\
$n_a \prec n_b$ & $n_a$ is an ancestor of $n_b$. \\
$n_a \preceq n_b$ & $n_a \prec n_b$ or $n_a = n_b$.\\
$\queue$ & Priority queue for best-first search. \\
$\ctxset(n)$ & Active contexts at node $n$.\\
$\prodmix$ & Product mixing, see \cref{eq:prodmix}.\\
$\pol$ & Policy, see \cref{eq:policy}. \\
$\pol(n)$ & Path probability of reaching node $n$ from the root $n_1$ under policy $\pol$. \\
$d(n)$ & Depth of node $n$ ($d(n_1)=0$). \\
$u_t$ & Pre-sigmoid rerooting score at step $t$, see \cref{eq:rerooter}. \\
$v_t$ & Rerooting weight before robustness transformation, see \cref{eq:rerooter}. \\
$v_{\leq t}$ & Cumulative pre-robust rerooting weight up to step $t$ (included). \\
$w_t$ & Rerooting weight for node $n_t$, provided by the rerooter. \\
$w_{<T}$ & Cumulative rerooting weight up to BFS step $T$ (excluded).\\
$\betadepth$ & Learnable scalar depth-penalty parameter of the rerooter, see \cref{eq:rerooter}. \\
$B$ & Training search budget (node visits), also serving as initial rerooter bias $-\ln B$. \\
$E(n_T)$ & Number of node expansions performed upon returning a solution node $n_T$. \\
$\slack_{\text{test}}$ & Visit slack factor applied at test time (default $1$; swept in \cref{apdx:slack_betadepth_test}). \\
$\dop$ & LTS cost function.\\[2pt]
$\dopa{n_a}{n_b}$ & LTS cost function for $n_a$, rooted in $n_b$, see \cref{eq:dop_root}.\\[2pt]
$\crlts(n)$ & \rootlts{} cost function for node $n$. See \cref{eq:cost_rootlts}. \\
$\crltsa{n_a}{n_b}$ & See \cref{eq:crlts_root}.\\
$\nactions$ & Number of actions, maximum branching factor for a given domain.\\
$M$ & Number of mutex sets.\\
$\epsmix$ & See \cref{eq:policy}. \\
$\slack$ & Visit slack factor. \\
$\beta$ & Parameters of the model: $\beta^\pi$ for the policy, $\beta^w$ for the rerooter. \\
$\poleta, \weta$ & Policy and rerooter learning rates.\\
$\rob(v)$ & Robustness transformation of the rerooting weights $v$.\\
\bottomrule
\end{tabular}

\end{document}